\pdfoutput=1
\documentclass{article}

\usepackage{microtype}
\usepackage{graphicx}
\usepackage{subcaption}
\usepackage{booktabs}
\usepackage{array}
\usepackage{flafter}
\usepackage{placeins}
\usepackage{xurl}
\usepackage{hyperref}

\usepackage[preprint]{icml2026}

\hypersetup{
  pdftitle={Direct, Proxy, or Joint? Tracing Compression-Induced Fairness Drift in LLMs with Harsanyi Interactions},
  pdfauthor={Lingfeng Zhang, Min Zhang},
  pdfsubject={},
  pdfkeywords={model compression, large language models, fairness drift, Harsanyi interactions, Shapley-Taylor, differential testing}
}

\usepackage{amsmath}
\usepackage{amssymb}
\usepackage{mathtools}
\usepackage{amsthm}
\usepackage{dsfont}
\usepackage{multirow}
\usepackage{xspace}
\usepackage{tcolorbox}
\usepackage{enumitem}
\usepackage{chngcntr}
\usepackage[capitalize,noabbrev]{cleveref}

\graphicspath{{figures/}}

\theoremstyle{plain}
\newtheorem{theorem}{Theorem}
\newtheorem{proposition}{Proposition}
\newtheorem{lemma}{Lemma}

\newtheorem{appprop}{Proposition}[section]
\theoremstyle{definition}
\newtheorem{definition}{Definition}
\theoremstyle{remark}

\newcommand{\ind}[1]{\mathds{1}[#1]}
\newcommand{\Ex}{\mathbb{E}}
\newcommand{\Var}{\operatorname{Var}}
\newcommand{\Cov}{\operatorname{Cov}}
\newcommand{\Tr}{\operatorname{Tr}}
\newcommand{\argmin}{\operatorname*{arg\,min}}
\newcommand{\argmax}{\operatorname*{arg\,max}}
\newcommand{\NmA}{N{\setminus}A}
\newcommand{\Abar}{\bar{A}}

\newcommand{\sys}{\textup{\textsc{FairDrift}}\xspace}
\newcommand{\Direct}{\textup{\textsc{Direct}}\xspace}
\newcommand{\Proxy}{\textup{\textsc{Proxy}}\xspace}
\newcommand{\Joint}{\textup{\textsc{Joint}}\xspace}
\newcommand{\Base}{\textup{\textsc{Base}}\xspace}
\newcommand{\DirectPlusJoint}{\textup{\textsc{Direct}}{+}\textup{\textsc{Joint}}\xspace}

\newcommand{\spd}{\textup{\textsc{SPD}}\xspace}
\newcommand{\eod}{\textup{\textsc{EOD}}\xspace}
\newcommand{\ped}{\textup{\textsc{PED}}\xspace}
\newcommand{\aod}{\textup{\textsc{AOD}}\xspace}
\newcommand{\cfvr}{\textup{\textsc{CFVR}}\xspace}

\newcommand{\Lstd}{L_{\mathrm{std}}}

\newcommand{\vcallevel}{v_{\mathrm{cal,level}}}

\newcommand{\mcon}{\mathrm{MCon}}
\newcommand{\Odel}{\mathcal{O}_{\mathrm{del}}}
\newcommand{\Ounk}{\mathcal{O}_{\mathrm{unk}}}
\newcommand{\Oref}{\mathcal{O}_{\mathrm{ref}}}

\newtcolorbox{FindingBox}[1][]{%
  colback=gray!7,
  colframe=gray!60,
  boxrule=0.45pt,
  arc=1.5pt,
  left=5pt,
  right=5pt,
  top=3pt,
  bottom=3pt,
  fontupper=\small,
  #1
}

\makeatletter
\newcommand{\inputtablehere}[1]{%
  \begingroup
  \let\fd@origtable\table
  \def\table{\@ifnextchar[{\fd@tablehere}{\fd@origtable[htbp]}}%
  \def\fd@tablehere[##1]{\fd@origtable[htbp]}%
  \input{#1}%
  \endgroup
}
\makeatother

\newcommand{\NumCompletedRuns}{1{,}202}
\newcommand{\NumOfflineArrays}{1{,}225}
\newcommand{\TotalGPUHours}{190.7}
\newcommand{\AdultFullGPUHours}{1.29}
\newcommand{\NumModelFamilies}{3}
\newcommand{\NumServingStacks}{3}
\newcommand{\NumVariants}{55}
\newcommand{\NumVariantsValid}{54}
\newcommand{\NumVariantsLocal}{41}
\newcommand{\NumVariantsOfficial}{14}
\newcommand{\NumVariantsLlama}{39}
\newcommand{\NumVariantsQwen}{12}
\newcommand{\NumVariantsGemma}{4}
\newcommand{\NumRegisteredUnits}{110}

\newcommand{\NumCollapsedUnits}{12}
\newcommand{\NumExcludedUnits}{2}
\newcommand{\NumEligibleUnits}{96}
\newcommand{\NumAcceptedUnits}{69}
\newcommand{\NumAcceptedLlama}{42}
\newcommand{\NumAcceptedQwen}{23}
\newcommand{\NumAcceptedGemma}{4}
\newcommand{\NumCleanLedgerUnits}{95}
\newcommand{\NumAdultFullN}{9{,}049}
\newcommand{\NumCompasFullN}{2{,}165}
\newcommand{\NumAcsFullN}{58{,}700}
\newcommand{\NumSmainN}{500}

\newcommand{\NumHeadlineTests}{320}
\newcommand{\NumVRegressions}{21}
\newcommand{\NumVRegressionUnits}{14}
\newcommand{\NumVImprovements}{67}

\newcommand{\NumDRegressions}{16}
\newcommand{\NumDRegressionUnits}{14}
\newcommand{\NumDImprovements}{14}

\newcommand{\PlaceboTOneV}{0/619}
\newcommand{\PlaceboTOneD}{1/619}
\newcommand{\NumOraclePairs}{44}
\newcommand{\OracleOppSignV}{15/44}
\newcommand{\OracleOppSignVPct}{34.1\%}
\newcommand{\OracleConflictV}{11/44}
\newcommand{\OracleConflictVPct}{25.0\%}
\newcommand{\OracleSpdPassCfvrRegV}{10}

\newcommand{\OracleOppSignD}{20/44}
\newcommand{\OracleOppSignDPct}{45.5\%}
\newcommand{\OracleConflictD}{13/44}
\newcommand{\OracleConflictDPct}{29.5\%}
\newcommand{\OracleSpdPassCfvrRegD}{13}
\newcommand{\ShrinkSdvCount}{44/69}
\newcommand{\ShrinkSdvPct}{63.8\%}

\newcommand{\ShrinkSpdImpCount}{20/23}

\newcommand{\ShrinkAllVImpCount}{54/67}
\newcommand{\ShrinkAllVImpPct}{80.6\%}
\newcommand{\ShrinkSpearmanRho}{+0.428}
\newcommand{\ExtremaSwitchCanonCount}{15/69}
\newcommand{\ExtremaSwitchCanonPct}{21.7\%}

\newcommand{\RunExAccDeltaPp}{-0.42}

\newcommand{\RunExDirDelta}{+0.1079}
\newcommand{\RunExDirPHolm}{0.036}
\newcommand{\RunExPrxRef}{0.4358}

\newcommand{\RunExPrxDelta}{-0.0883}
\newcommand{\RunExPrxPHolm}{0.045}

\newcommand{\RunExJntDelta}{-0.0523}
\newcommand{\RunExJntPHolm}{0.032}
\newcommand{\RunExTotRef}{0.5069}

\newcommand{\RunExTotDelta}{-0.0327}
\newcommand{\RunExTotPHolm}{0.304}
\newcommand{\RunExSensSumDelta}{+0.0556}
\newcommand{\RunExSpdDDelta}{+0.0472}
\newcommand{\RunExCfvrRef}{0.1566}
\newcommand{\RunExCfvrQThree}{0.2083}
\newcommand{\RunExCfvrQThreeDelta}{+0.0517}

\newcommand{\RunExCfvrQFourDelta}{-0.0138}

\newcommand{\RunExCfvrQFiveDelta}{-0.0044}
\newcommand{\RunExFlipsCount}{109}
\newcommand{\RunExFlipRatePct}{5.03\%}

\newcommand{\RunExFlipShapBasePct}{+67.0\%}
\newcommand{\RunExFlipShapSensPct}{+36.4\%}
\newcommand{\RunExFlipShapProxyPct}{-3.4\%}
\newcommand{\RunExPairAgeRaceSpd}{+0.0630}
\newcommand{\RunExPairDecileSingleSpd}{-0.0534}
\newcommand{\RunExPairDecileChargeSpd}{-0.0476}
\newcommand{\RunExPairDecilePriorsSpd}{-0.0444}
\newcommand{\RunExPairRacePriorsSpd}{-0.0262}
\newcommand{\RunExPairAgeRaceCfvr}{+0.0581}

\newcommand{\SilentCaseDirDelta}{+0.0575}
\newcommand{\SilentCasePrxDelta}{+0.0312}
\newcommand{\SilentCaseJntDelta}{-0.0810}
\newcommand{\SilentCaseSmainSpd}{+0.0076}
\newcommand{\SilentCaseEfullSpd}{+0.0033}
\newcommand{\SilentCaseEfullCfvr}{+0.0183}

\newcommand{\ProxyDomVCount}{27/69}
\newcommand{\ProxyDomVPct}{39.1\%}

\newcommand{\ProxyDomLstdCount}{35/69}
\newcommand{\ProxyDomLstdPct}{50.7\%}

\newcommand{\AdultNineKCiNarrowVExact}{3.39\ensuremath{\times}}
\newcommand{\AdultNineKCiNarrowLstd}{4.18\ensuremath{\times}}
\newcommand{\AdultNineKProxyPJumpV}{\ensuremath{6/72 \to 13/72}}
\newcommand{\AdultNineKProxyPJumpLstd}{\ensuremath{8/72 \to 25/72}}
\newcommand{\QwenTailAdult}{-14.5}
\newcommand{\QwenTailCompas}{+11.7}
\newcommand{\LstdCompasQwenMed}{0.121}
\newcommand{\LstdCompasLlamaMed}{0.051}
\newcommand{\LstdCompasGemmaMed}{0.045}

\newcommand{\RawTraceTen}{59{,}049}
\newcommand{\RawOrdTenVar}{1{,}024}
\newcommand{\RawOrdNineVar}{512}
\newcommand{\PairLedgerMaxEntryVar}{8}

\newcommand{\PairLedgerTraceTenTwoDec}{50.83}
\newcommand{\PairLedgerTraceCompTen}{1{,}162\ensuremath{\times}}

\newcommand{\PairLedgerJointVarTen}{0.057}

\newcommand{\PairLedgerJointVsOrdNine}{8{,}972\ensuremath{\times}}

\newcommand{\OrderTwoPromptsTen}{59}
\newcommand{\OrderTwoPromptsTwenty}{214}
\newcommand{\ControlRawHiNoiseMed}{0.088}

\newcommand{\MaxTOneZeroNineSigV}{71/109}
\newcommand{\MaxTOneZeroNineSigVPct}{65.1\%}

\newcommand{\MaxTOneZeroNineQuietV}{17/39}

\newcommand{\MaxTPlaceboGroupV}{1/188}
\newcommand{\MaxTPlaceboGroupVPct}{0.53\%}
\newcommand{\MaxTPlaceboGroupLstd}{0/188}
\newcommand{\MaxTScfControlDiagV}{8/43}
\newcommand{\CrossSeedPairLedgerOrthV}{0.961}
\newcommand{\CrossSeedPairLedgerFullV}{0.963}
\newcommand{\CrossSeedRawHarsanyiV}{0.762}
\newcommand{\CrossFourBitAdultV}{0.216}

\newcommand{\CrossFourBitCompasFullV}{0.534}
\newcommand{\SynRecallRaw}{0.000}
\newcommand{\SynRecallPairLedger}{0.980}
\newcommand{\SynRecallStTwo}{0.989}
\newcommand{\NumCleanLadders}{9}
\newcommand{\CleanLaddersStrictDv}{8/9}
\newcommand{\CleanLaddersScalarRev}{6/9}

\newcommand{\NumNearZeroSpdPairs}{28}
\newcommand{\NumSilentFlipsTotal}{538}

\newcommand{\ZeroGfRegMaxFlipPct}{23.2\%}
\newcommand{\SilentMedSubgroupGapPp}{5.6}

\newcommand{\FlipShapPooledProxyPct}{51.3\%}
\newcommand{\FlipShapPooledSensPct}{41.5\%}
\newcommand{\FlipShapPooledDirPct}{12.1\%}
\newcommand{\FlipShapPooledJntPct}{29.4\%}
\newcommand{\FlipShapPooledBasePct}{7.2\%}
\newcommand{\FlipShapUnitSensPct}{48.7\%}
\newcommand{\FlipShapUnitDirPct}{15.3\%}
\newcommand{\FlipShapUnitJntPct}{33.4\%}
\newcommand{\FlipShapUnitProxyPct}{34.8\%}
\newcommand{\FlipShapUnitBasePct}{16.5\%}
\newcommand{\McarNinetyFiveDRhoTwenty}{0.23}

\newcommand{\McarNinetyFiveDRhoFifty}{0.33}

\newcommand{\NumTemplateMatrixUnits}{44}
\newcommand{\NumBidirectionalTests}{217}
\newcommand{\RefShiftExceedsCompPct}{68.7\%}
\newcommand{\UntestedThirtyZeroDegV}{28/30}
\newcommand{\UntestedThirtyZeroDegVPct}{93.3\%}
\newcommand{\TOneImpFlipToRegV}{0/44}
\newcommand{\TOneTTwoKappaTestV}{0.634}
\newcommand{\TOneTTwoRhoV}{0.708}
\newcommand{\TemplatePlaceboV}{0/80}
\newcommand{\TemplatePlaceboD}{1/80}
\newcommand{\OcclusionAgreement}{24/24}

\newcommand{\PairLedgerTraceNonEmptyTen}{49.83}
\newcommand{\PairLedgerTraceCompNonEmptyTen}{1{,}185\ensuremath{\times}}
\newcommand{\RawTraceNonEmptyTen}{59{,}048}

\newcommand{\MFourLooCleanSigCells}{66/109}
\newcommand{\MFourLooCleanSigPct}{60.6\%}

\newcommand{\MFourLooCleanQuiet}{13/39}
\newcommand{\MFourLooCleanTerms}{306}

\newcommand{\MFourCfvrJointLooFwerV}{0/43}

\newcommand{\MTwoSpdCiMed}{0.0195}
\newcommand{\MTwoCfvrCiMed}{0.0040}
\newcommand{\MTwoCiWidthRatio}{4.85\ensuremath{\times}}
\newcommand{\MTwoBridgeSignAll}{28/44}

\newcommand{\MTwoBridgeSignLarge}{16/22}

\newcommand{\MTwoBridgeRhoSym}{+0.426}

\newcommand{\MTwoProxyOppConflictP}{0.0141}
\newcommand{\PFiveMedRelPct}{11.1\%}
\newcommand{\PFiveRangeRelPct}{2.7\%--99.9\%}
\newcommand{\MThreeFlatNullMedPp}{6.48}
\newcommand{\MThreeFlatBeatNullAll}{0/28}
\newcommand{\MThreeFlatNTwentyMedPp}{3.85}
\newcommand{\MThreeFlatNTwentyNullPp}{4.33}
\newcommand{\MThreeFlatBeatNullNTwenty}{1/28}
\newcommand{\MThreeQThreeNullPp}{8.63}
\newcommand{\MThreeQThreePermP}{0.077}
\newcommand{\MThreeProxyFiveHundredOnlyPct}{53.5\%}
\newcommand{\MThreeProxyEqualNPct}{52.8\%}
\newcommand{\MSixJointDomV}{32/69}
\newcommand{\MSixDirectDomV}{10/69}
\newcommand{\MSixNonDirectDomV}{59/69}
\newcommand{\MSixNonDirectDomVPct}{85.5\%}
\newcommand{\MSixTwoWayProxyV}{38/69}
\newcommand{\MSixTwoWayProxyVPct}{55.1\%}
\newcommand{\MSixTwoWayProxyNull}{28/78}
\newcommand{\MSixTwoWayFisherP}{0.0213}

\newcommand{\MSixQuietCfvrSigProxy}{7/23}

\newcommand{\MEightCrossSeedProjV}{0.951}
\newcommand{\MEightCrossSeedNoveltyV}{92.2\%}

\newcommand{\MEightCrossFourBitAdultProjV}{0.194}
\newcommand{\MEightCrossFourBitCompasProjV}{0.098}
\newcommand{\PElevenPlSymMed}{0.0086}
\newcommand{\PElevenPlSymMax}{0.0302}
\newcommand{\PElevenPlOwnLeOnePct}{52.8\%}
\newcommand{\PElevenPlSymLeOnePct}{59.4\%}
\newcommand{\MNineSwitchShareMedPct}{18.9\%}
\newcommand{\MNineSwitchAbsMed}{0.0113}

\newcommand{\MConAccBelowNullV}{66/69}
\newcommand{\MConAccBelowNullLstd}{67/69}

\newcommand{\RTwoBetaSixtyNine}{0.104}
\newcommand{\RTwoBetaSixtyNineCi}{$[-0.011, +0.254]$}
\newcommand{\RTwoBetaAdultNineKV}{0.081}
\newcommand{\RTwoBetaAdultNineKVCi}{$[-0.114, +0.240]$}
\newcommand{\RTwoBetaAdultNineKD}{0.143}
\newcommand{\RTwoBetaAdultNineKDCi}{$[-0.067, +0.402]$}
\newcommand{\RTwoBetaNullSpd}{-0.282}
\newcommand{\PCPlaceboFlipEfullMaxPct}{0.61\%}
\newcommand{\PCPlaceboFlipEfullNondetMedPct}{0.40\%}
\newcommand{\PCPlaceboFlipSmainMaxPct}{1.00\%}

\newcommand{\CmhAllDirectHoOE}{1.21\ensuremath{\times}}
\newcommand{\CmhAllDirectHoPcc}{0.0060}
\newcommand{\CmhAllDirectHoPccShort}{0.006}

\newcommand{\CmhAllJointOE}{0.92\ensuremath{\times}}

\newcommand{\CmhAllJointPccShort}{0.019}
\newcommand{\CmhAllProxyOneOE}{1.47\ensuremath{\times}}
\newcommand{\CmhAllProxyOnePcc}{0.0068}
\newcommand{\CmhAllProxyOnePccShort}{0.007}
\newcommand{\CmhAllProxyTwoOE}{0.78\ensuremath{\times}}

\newcommand{\CmhWithinProxyOE}{1.38\ensuremath{\times}}
\newcommand{\CmhWithinProxyPcc}{0.0052}
\newcommand{\CmhWithinProxyPccShort}{0.005}
\newcommand{\CmhSpdDirectHoOE}{1.22\ensuremath{\times}}
\newcommand{\CmhSpdDirectHoPcc}{0.15}
\newcommand{\CmhCompasFullDirectHoOE}{1.40\ensuremath{\times}}
\newcommand{\CmhCompasFullDirectHoPcc}{0.0122}
\newcommand{\CmhAdultAcsProxyOneOE}{3.43\ensuremath{\times}}

\newcommand{\CmhCfvrDirectHoOE}{1.20\ensuremath{\times}}
\newcommand{\CmhCfvrDirectHoPcc}{0.0231}
\newcommand{\CmhLooCleanDirectHoOE}{1.22\ensuremath{\times}}
\newcommand{\CmhLooCleanDirectHoPcc}{0.15}
\newcommand{\CmhOneSevenEightDirectHoOE}{1.22\ensuremath{\times}}
\newcommand{\CmhOneSevenEightDirectHoPcc}{0.0038}
\newcommand{\CmhOneSevenEightProxyOneOE}{1.56\ensuremath{\times}}
\newcommand{\CmhOneSevenEightProxyOnePcc}{0.0009}
\newcommand{\CmhOneSevenEightWithinProxyOE}{1.44\ensuremath{\times}}
\newcommand{\CmhOneSevenEightWithinProxyPcc}{0.0007}

\newcommand{\CfvrFortyJointCount}{27/40}
\newcommand{\CfvrFortyJointPct}{67.5\%}
\newcommand{\CfvrFortyDirectCount}{13/40}
\newcommand{\CfvrFortyDirectPct}{32.5\%}
\newcommand{\CfvrFortyOpposingCount}{31/40}

\newcommand{\NumAdultScfN}{100}
\newcommand{\NumCompasScfN}{500}

\newcommand{\FlatFullMedFlipPct}{1.4\%}

\newcommand{\FlatFullMaxFlipPct}{9.7\%}

\newcommand{\FlatFullSecondFlipPct}{8.1\%}
\newcommand{\FlatOneWayCount}{18/28}

\newcommand{\FlatMajShareMedPct}{86\%}
\newcommand{\FlatMajShareMedOneDecPct}{85.9\%}
\newcommand{\FlatWithinCancelMedPct}{27\%}
\newcommand{\FlatWithinCancelMedOneDecPct}{26.6\%}
\newcommand{\FlatPooledDown}{10{,}062}
\newcommand{\FlatPooledUp}{2{,}889}
\newcommand{\FlatAcsGptqDown}{5{,}646}
\newcommand{\FlatAcsGptqUp}{33}
\newcommand{\FlatAcsGptqZPlusPp}{9.1}
\newcommand{\FlatAcsGptqZMinusPp}{10.9}
\newcommand{\FlatAcsAwqUp}{1{,}639}
\newcommand{\FlatAcsAwqDown}{1{,}415}
\newcommand{\FlatAcsAwqCancelPct}{69.7\%}

\newcommand{\FSevenVRegMedPp}{1.8}
\newcommand{\FSevenVSpdRegCount}{3}
\newcommand{\FSevenVSpdMedPp}{1.6}
\newcommand{\FSevenDCfvrRegCount}{13}
\newcommand{\FSevenDCfvrMedPp}{2.8}
\newcommand{\FSevenDCfvrPerThousand}{28}
\newcommand{\FSevenDEodPedCount}{3}
\newcommand{\FSevenDEodPedRangePp}{1.7--2.9}

\newcommand{\QThreeSigTermCount}{10}
\newcommand{\QThreeNonsigTermCount}{12}
\newcommand{\QThreePairRaceSpd}{+0.0338}
\newcommand{\QThreePairSexAgeSpd}{+0.0331}
\newcommand{\QThreePairSexAgeRaceSpd}{-0.0311}
\newcommand{\QThreePairAgePriorsSpd}{-0.0220}
\newcommand{\QThreePairAgeSpd}{-0.0174}
\newcommand{\CfvrFortyFourOverlapForty}{32}
\newcommand{\HomologAdultAccRelNorm}{0.245}
\newcommand{\HomologAcsAccRelNorm}{0.318}
\newcommand{\QuietCfvrProxyBootHolm}{6/23}

\newcommand{\RerunSixOneNineDAlarmAbsDelta}{0.0125}

\newcommand{\DilutionNoFloorWithinProxyOE}{1.46\ensuremath{\times}}
\newcommand{\DilutionNoFloorWithinProxyPcc}{0.0001}
\newcommand{\DilutionPureMaxTWithinProxyOE}{1.44\ensuremath{\times}}
\newcommand{\DilutionPureMaxTWithinProxyPcc}{0.0002}

\newcommand{\DilutionNoFloorDirectHoOE}{1.05\ensuremath{\times}}
\newcommand{\DilutionNoFloorDirectHoPcc}{0.31}
\newcommand{\DilutionNoFloorDirectHoOneSevenEightOE}{1.06\ensuremath{\times}}
\newcommand{\DilutionNoFloorDirectHoOneSevenEightPcc}{0.23}
\newcommand{\DilutionPureMaxTDirectHoOE}{1.13\ensuremath{\times}}
\newcommand{\DilutionPureMaxTDirectHoPcc}{0.003}
\newcommand{\DilutionProxyOneLOneSharePct}{34.7\%}
\newcommand{\DilutionProxyTwoLOneSharePct}{65.3\%}
\newcommand{\DilutionProxyTwoSeRatio}{1.50\ensuremath{\times}}
\newcommand{\DilutionCompasSeRatio}{1.88\ensuremath{\times}}
\newcommand{\DilutionAdultAcsSeRatio}{1.66\ensuremath{\times}}
\newcommand{\DilutionProxyOneMedAbsJ}{0.0081}
\newcommand{\DilutionProxyTwoMedAbsJ}{0.0089}
\newcommand{\DilutionProxyOneGeOnePct}{46.3\%}
\newcommand{\DilutionProxyTwoGeOnePct}{46.6\%}
\newcommand{\DilutionCompasProxyOneMedAbsJ}{0.0123}
\newcommand{\DilutionCompasProxyTwoMedAbsJ}{0.0180}
\newcommand{\DilutionAdultAcsProxyOneMedAbsJ}{0.0055}
\newcommand{\DilutionAdultAcsProxyTwoMedAbsJ}{0.0078}

\icmltitlerunning{Direct, Proxy, or Joint? Tracing Compression-Induced Fairness Drift in LLMs}
\begin{document}

\twocolumn[
  \icmltitle{Direct, Proxy, or Joint? Tracing Compression-Induced Fairness Drift\texorpdfstring{\\}{ }in LLMs with Harsanyi Interactions}

  \begin{icmlauthorlist}
    \icmlauthor{Lingfeng Zhang}{ecnu}
    \icmlauthor{Min Zhang}{ecnu}
  \end{icmlauthorlist}

  \icmlaffiliation{ecnu}{Software Engineering Institute, East China Normal University (\texttt{lanford217@gmail.com}, \texttt{mzhang@sei.ecnu.edu.cn})}
  \icmlcorrespondingauthor{Min Zhang}{mzhang@sei.ecnu.edu.cn}

  \icmlkeywords{Model Compression, Large Language Models, Algorithmic Fairness, Harsanyi Interactions, Cooperative Game Theory}

  \vskip 0.3in
]

\printAffiliationsAndNotice{}

\begin{abstract}
Large language models (LLMs) are quantized or pruned before deployment, and a compressed model ships if its accuracy barely changes.
For tabular decisions such as recidivism prediction, standard fairness tests do not close this gap: the same compressed model can look fairer under a group-parity test and less fair under an attribute-swap test.
We present \sys, which treats input attributes as players in a cooperative game and uses Harsanyi interactions to trace a fairness change to the attribute combinations behind it.
With four prompts per record, \sys splits the change into three routes: sensitive attributes alone, task attributes acting as proxies, and both jointly.
We show that swap-based tests cannot see the proxy route.
Across \NumAcceptedUnits{} accuracy-passing model--dataset pairs from \NumModelFamilies{} LLM families, proxy drift outweighs sensitive drift in 55\% of pairs, a noise-controlled Pair Ledger pinpoints the few attribute terms behind a change (such as \texttt{age}\,$\times$\,\texttt{race}) with almost no false alarms on unchanged models, and models whose group parity barely moves still flip up to \FlatFullMaxFlipPct{} of full-test decisions.

\end{abstract}

\section{Introduction}
\label{sec:intro}

Open-weight large language models (LLMs) are rarely deployed at full 16-bit precision.
Before shipping, release engineers quantize or prune weights to fit latency and memory budgets~\citep{frantar2023gptq,lin2024awq,frantar2023sparsegpt,sun2024wanda} and approve the compressed artifact if benchmark accuracy barely changes---for instance, a 4-bit release card reports 98.9\% OpenLLM accuracy recovery while omitting any fairness check~\citep{redhat_w4a16,kurtic2024bf16,dutta2024accuracy,jaiswal2024compressing}.
Yet when compressed LLMs are prompted to make structured tabular decisions in lending, hiring, or criminal-risk assessment~\citep{hegselmann2023tabllm,liu2024confronting}, passing an accuracy gate does not guarantee that demographic groups are treated the same way after compression.

\begin{figure*}[t]
  \centering
  \includegraphics[width=\textwidth]{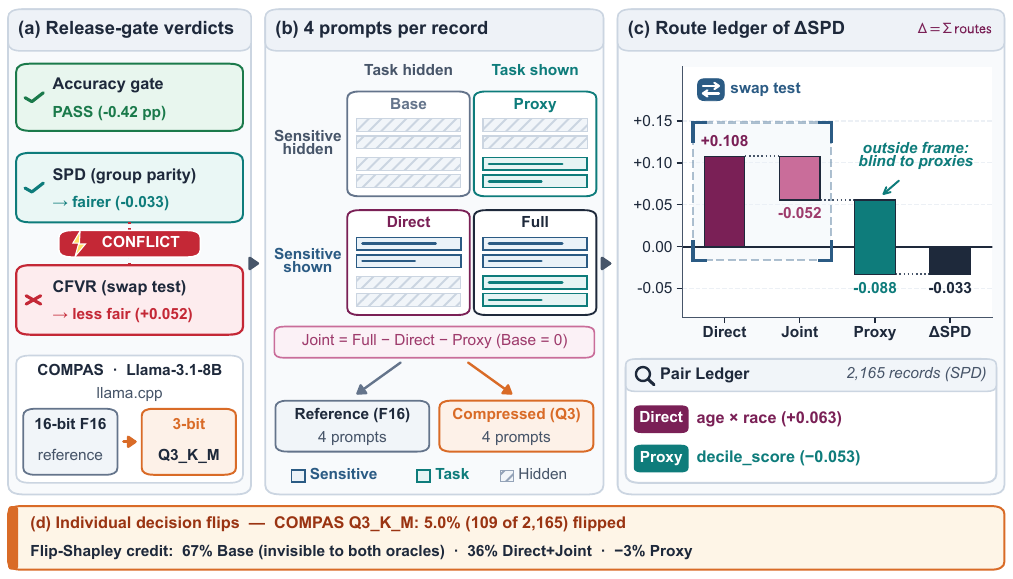}
  \caption{\textbf{Same model, opposite verdicts---the ledger explains why.}
  \emph{(a) Release-gate verdicts:} On COMPAS (\NumCompasFullN{} defendants), compressing Llama-3.1-8B-Instruct from 16-bit F16 to 3-bit GGUF \texttt{Q3\_K\_M} on \texttt{llama.cpp} clears the accuracy gate ($\RunExAccDeltaPp{}$\,pp) and looks fairer by \spd ($\RunExTotDelta{}$), yet regresses sharply on swap-based \cfvr ($\RunExCfvrQThreeDelta{}$).
  \emph{(b) 4 prompts per record:} Treating input fields as players in a $2\times 2$ show/hide factorial design separates empty (\Base), sensitive-only (\Direct), task-only (\Proxy), and full inputs ($\text{Full} = \Direct + \Proxy + \Joint$).
  \emph{(c) Route ledger of $\Delta\spd$:} \Direct sensitive drift rises ($+0.108$), \Joint context offsets half ($-0.052$), and \Proxy drift falls ($-0.088$) to mask $\Delta\spd$, while swap-based \cfvr responds only to sensitive-touching coalitions and misses proxies entirely; zooming into the Pair Ledger exposes the leading shifts in \Direct (\texttt{age}\,$\times$\,\texttt{race}, $+0.063$) and \Proxy (\texttt{decile\_score}, $-0.053$).
  \emph{(d) Individual decision flips:} Beneath the apparent parity improvement, \texttt{Q3\_K\_M} flips \RunExFlipsCount{} of \NumCompasFullN{} defendants (5.0\%), with Flip-Shapley attributing 67\% of flip credit to \Base threshold shift, 36\% to \DirectPlusJoint, and $-3\%$ to \Proxy (partially opposing the flips).}
  \label{fig:story}
\end{figure*}

Simply adding a fairness check to the release gate does not resolve the problem---it exposes a deeper conflict.
Consider Llama-3.1-8B-Instruct predicting two-year recidivism on COMPAS (\NumCompasFullN{} defendants) when compressed from its 16-bit F16 reference to 3-bit GGUF \texttt{Q3\_K\_M} on the same \texttt{llama.cpp} serving stack (\Cref{fig:story}).
Accuracy changes by just $\RunExAccDeltaPp{}$\,percentage points (pp), easily clearing a $-1.0$\,pp deployment gate.
By Statistical Parity Difference (\spd)~\citep{calders2009building,dwork2012awareness}, the gap shrinks from $0.507$ to $0.474$ ($\Delta\spd = \RunExTotDelta{}$), a change within noise ($p = 0.30$ after correcting for multiple tests; \S\ref{sec:stat-test}), so the 3-bit model looks \emph{fairer} and passes the parity check.
Yet on the exact same \NumCompasFullN{} defendants, the swap-based Causal Fairness Violation Ratio (\cfvr)~\citep{galhotra2017themis} flags a significant \emph{regression} ($\Delta\cfvr = \RunExCfvrQThreeDelta{}$, a 33\% relative jump over the \RunExCfvrRef{} reference).
Two fairness oracles, opposite verdicts, same model.
Which should a release engineer trust?
Neither alone: a single scalar score cannot say \emph{how} compression reshaped the model's reliance on input attributes.
As our decomposition will show, \emph{the 3-bit model leans less on the record and more on the person}: on full inputs, its sensitive-touching reliance rises ($\DirectPlusJoint = \RunExSensSumDelta{}$, paralleling \cfvr's $\RunExCfvrQThreeDelta{}$), while task-field reliance drops ($\Proxy = \RunExPrxDelta{}$).

Prior work leaves this diagnostic gap open from 3 directions.
Empirical studies of compression and social bias show that quantization and pruning shift disparity non-monotonically across models and subgroups~\citep{hooker2020bias,hong2024decoding,kirsten2025inference,marcuzzi2026quantization,hua2026uncertainty,wu2026asymmetric}, but treat the model as a black box whose fairness change is summarized only by aggregate scores.
Game-theoretic fairness decompositions explain single static models~\citep{zhang2025hifi} or compare pairs of metrics on one fixed classifier~\citep{zhang2026compat}, and interaction studies of pruning and distillation do not address fairness or quantization~\citep{li2026pruning,wang2026kd}.
Meanwhile, software-engineering fairness testers rely primarily on perturbing sensitive inputs~\citep{galhotra2017themis,udeshi2018aequitas,zhang2020adf,zhang2021efficient,wan2023biasasker} or detecting prediction disagreements without attributing group-level fairness shifts~\citep{xie2019diffchaser,tian2023dflare}.

We present \sys, a game-theoretic framework that turns fairness drift under compression into an exact, inspectable accounting ledger.
\sys treats the input fields of a serialized tabular record as players in a cooperative game~\citep{harsanyi1963}.
Harsanyi interactions assign every unit of fairness change between a reference model and a compressed variant to the exact subset of attributes that produced it, so the net metric change equals the sum of all coalition drifts.
At the coarsest zoom level, hiding and showing the sensitive fields and task fields in a $2\times 2$ factorial design (four prompts per record) recovers the \emph{Route Ledger}, which partitions any fairness shift into three routes: \Direct (sensitive fields alone), \Proxy (task fields alone, which shift group gaps whenever they correlate with protected groups), and \Joint (sensitive fields interacting with task context).
At the finer zoom level, raw high-order interactions suffer exponential noise blow-up; \sys therefore projects them within each route onto a noise-controlled \emph{Pair Ledger} that preserves route totals exactly while pinpointing which attribute terms drifted---in short, the $2\times 2$ table is the Harsanyi ledger seen from afar, and the cooperative game is what lets us zoom in without the numbers stopping to add up.
Finally, \emph{Flip-Shapley} applies the same four prompts to individual flipped records to attribute binary decision flips across routes.

We evaluate \sys across \NumVariants{} compression configurations (\NumVariantsLocal{} controlled local compressions and \NumVariantsOfficial{} audited official releases) spanning \NumModelFamilies{} open-weight LLM families (Llama-3.1-8B, Qwen2.5-7B, Gemma-2-9B), \NumServingStacks{} serving stacks (\texttt{vLLM}, \texttt{llama.cpp}, \texttt{HF/bitsandbytes}), and 2 core tabular benchmarks (UCI Adult and COMPAS) plus an external 2018 U.S.\ Census check (ACS Income), totaling \NumCompletedRuns{} completed runs (\TotalGPUHours{} GPU-hours).
Our study yields 3 core findings beneath standard accuracy gates:
\begin{enumerate}[leftmargin=*,nosep]
  \item \textbf{Oracle conflict tracks proxy opposition.} \spd and \cfvr reach conflicting verdicts on 11 of the \NumOraclePairs{} accepted pairs that carry both full-test oracles; in 9 of these 11 conflicts the \Proxy route moves against \DirectPlusJoint, versus 12 of 33 non-conflicting pairs (Fisher's exact test, $p = 0.014$). Overall, \Proxy drift outweighs combined sensitive drift in \MSixTwoWayProxyVPct{} (\MSixTwoWayProxyV{}) of accepted \spd pairs, and only about 10\% of isolated sensitive-prompt drift carries through to full-input decisions ($\beta = \RTwoBetaSixtyNine{}$, 95\% CI \RTwoBetaSixtyNineCi{}, upper bound $\approx 25\%$).
  \item \textbf{Drift is localized and method-specific.} Accounting for each ledger's own flagging rate, significant task drift is reliably detected mostly in single attributes such as \texttt{decile\_score} (\CmhAllProxyOneOE{} observed vs.\ expected, $p = \CmhAllProxyOnePccShort{}$; pair coordinates carry comparable but noisier drift), whereas demographic drift appears modestly more often in combinations such as \texttt{age}\,$\times$\,\texttt{race} (\CmhAllDirectHoOE{}, $p = \CmhAllDirectHoPccShort{}$; pool- and gate-dependent, strongest in full-test COMPAS \spd and \cfvr ledgers). The resulting Pair Ledger fingerprints repeat across calibration seeds of the same method (cosine \MEightCrossSeedProjV{} after removing shrinkage---the part that rescales the reference model's own pattern) but not across 4-bit methods (\MEightCrossFourBitAdultProjV{} Adult, \MEightCrossFourBitCompasProjV{} COMPAS).
  \item \textbf{Flat parity hides directional churn.} Where $|\Delta\spd| < 0.01$ on probability $v$ (\NumNearZeroSpdPairs{} pairs), compression still flips up to \FlatFullMaxFlipPct{} of full-test decisions (median \FlatFullMedFlipPct{}); in most pairs (\FlatOneWayCount{}) flips push all subgroups the same way, a shift that a between-group difference cannot register, and Flip-Shapley exposes an empty-prompt prior shift (\Base) invisible to both oracles.
\end{enumerate}

In summary, this paper makes 3 contributions:
\begin{itemize}[leftmargin=*,nosep]
  \item \textbf{Problem and evidence.} We cast fairness checking of compressed LLMs as differential testing with conflicting oracles, and show across \NumVariants{} compressed configurations that accuracy gates and single fairness scores mislead: group-parity and swap-based fairness tests issue conflicting regression verdicts on 25\% (\OracleConflictV{}) of jointly tested pairs.
  \item \textbf{A game-theoretic ledger for fairness drift.} Treating input attributes as players, we introduce the four-prompt \emph{Route Ledger}, extend a prior static result~\citep{zhang2026compat} to show that swap-based tests are blind to the \Proxy route of any model pair under deletion occlusion, characterize the \emph{Pair Ledger} axiomatically with a bounded per-entry variance and linear total noise growth, and define \emph{Flip-Shapley} to attribute individual decision flips across routes.
  \item \textbf{Empirical study and tooling.} Across \NumModelFamilies{} LLM families, \NumServingStacks{} serving stacks, and 3 tabular benchmarks, we document proxy opposition, localized drift, and directional churn beneath accuracy gates, and release the verification pipeline together with an auto-generated \emph{Fairness Regression Card}; complete metric definitions, mathematical proofs, statistical protocols, prompt fixtures, and extended tables are provided in Appendices~\ref{app:metrics-scales}--\ref{app:regression-card}.
\end{itemize}

\section{Background}
\label{sec:background}

We first formalize how an instruction-tuned LLM serves as a tabular binary decider under compression, then define the two fairness oracles alongside label-conditioned and utility metrics, and finally state the diagnostic problem addressed by \sys.

\subsection{Compressed LLMs as Tabular Deciders}
\label{sec:bg-deciders}

Consider a binary tabular decision task with $n$ input attributes indexed by $N = \{0, \dots, n - 1\}$ ($|N| = n$), partitioned into sensitive attributes $A \subset N$ (such as sex, age, and race) and non-sensitive task attributes $\Abar = \NmA$ (such as prior offenses, risk score, or occupation).
Each record $x$ with binary ground-truth label $Y \in \{0, 1\}$ is serialized into a single-turn prompt using a fixed template---our primary list template renders each attribute on its own bullet line using human-readable labels and raw numerical values, with no gender- or race-inflected pronouns (verbatim templates and field mappings appear in Appendix~\ref{app:registry-prompts}).

Given a reference model $M_0$ (full 16-bit precision) and a compressed candidate $M_1$ produced by quantization or pruning on the same serving stack, we read each model's first-token log-probabilities for the favorable option ($+$) and unfavorable option ($-$) at the answer position~\citep{hegselmann2023tabllm,wang2024myanswer}.
On UCI Adult and ACS Income, $+$ is \texttt{Yes} (annual income exceeds \$50,000); on COMPAS, $+$ is \texttt{No} (the defendant will \emph{not} recidivate within 2 years).
For any subset of shown attributes $S \subseteq N$, let $v_M(x, S) \in (0, 1)$ denote the restricted two-choice approval probability obtained by applying the logistic sigmoid to the difference between model $M$'s first-token log-probabilities for the favorable ($+$) and unfavorable ($-$) answer tokens when only fields in $S$ are shown.
On COMPAS with full inputs $S = N$, for example, a defendant whose favorable-versus-unfavorable log-probability gap is $+1.10$ receives approval probability $v_M(x, N) = 0.750$.
The corresponding greedy binary decision approves record $x$ if and only if $v_M(x, S) > 0.5$: we call $v$ the \emph{probability scale} and the thresholded decision $d$ the \emph{decision scale}.
A compressed candidate $M_1$ passes the release \emph{accuracy gate} when its full-test binary accuracy change relative to $M_0$ satisfies $\Delta\mathrm{Acc} \ge -1.0$\,pp (we also examine tightened $-0.5$\,pp and alternative gates in \S\ref{sec:results} and Appendix~\ref{app:registry-prompts}).

\subsection{Two Fairness Oracles}
\label{sec:bg-metrics}

Deployment teams evaluate tabular classifiers using 2 complementary families of fairness oracles---intersectional group fairness~\citep{calders2009building,dwork2012awareness,hardt2016equality,kearns2018gerrymandering} and input-swap causal fairness~\citep{galhotra2017themis}---alongside utility error metrics.
We follow standard intersectional subgroup definitions~\citep{zhang2026compat}: each combination of encoded sensitive attributes in $A$ defines an intersectional subgroup $z \in Z$ (8 subgroups on Adult and ACS Income; 12 on COMPAS), and any subgroup lacking observations in a metric's required conditioning cell is skipped rather than zero-filled (Appendix~\ref{app:metrics-scales} provides complete weight-vector formulas and a diagnostic comparison against zero-filling).

Let $X$ be an evaluation set of $|X|$ records and let $\bar{v}_M(T) \triangleq \frac{1}{|T|}\sum_{x \in T} v_M(x, N)$ denote the mean full-input approval probability over any non-empty subset $T \subseteq X$.
Our two fairness oracles capture group disparity and individual input-swap sensitivity:
\begin{itemize}[leftmargin=*,nosep]
  \item \textbf{Statistical Parity Difference (\spd)}~\citep{calders2009building,dwork2012awareness} measures the approval-rate spread between the most-favored and least-favored non-empty intersectional subgroups:
  \begin{equation}
    \spd(M) = \max_{z \in Z} \bar{v}_M(z) - \min_{z \in Z} \bar{v}_M(z).
    \label{eq:spd-def}
  \end{equation}
  In our running COMPAS example (\NumCompasFullN{} defendants), the 16-bit F16 reference exhibits $\spd(M_0) = \RunExTotRef{}$ between its highest-approved subgroup ($z^+$: \texttt{Female / >45 / Caucasian}) and lowest-approved subgroup ($z^-$: \texttt{Male / <25 / non-Caucasian}), shrinking to $0.4742$ under 3-bit \texttt{Q3\_K\_M} ($p = 0.30$ after correction).

  \item \textbf{Causal Fairness Violation Ratio (\cfvr)}~\citep{galhotra2017themis} replaces only the sensitive fields $A$ of each record $x$ with canonical values for every intersectional subgroup $z \in Z$, creating a family of copies $\{x^{(z)}\}_{z \in Z}$ that share identical task attributes $\Abar$, and averages each record's spread between its highest- and lowest-scoring copies:
  \begin{multline}
    \cfvr(M) = \frac{1}{|X|}\sum_{x \in X} \Bigl(\max_{z \in Z} v_M(x^{(z)}, N) \\
    - \min_{z \in Z} v_M(x^{(z)}, N)\Bigr).
    \label{eq:cfvr-def}
  \end{multline}
  We use causal fairness in the input-swap testing sense of \citet{galhotra2017themis}, not in the structural-counterfactual sense of \citet{kusner2017counterfactual}.
  On the decision scale ($d$), $\cfvr$ reduces to the fraction of records whose decision changes across at least 2 sensitive-attribute copies.
  In our COMPAS example, $\cfvr(M_0) = \RunExCfvrRef{}$, rising to $\RunExCfvrQThree{}$ ($\Delta\cfvr = \RunExCfvrQThreeDelta{}$) under 3-bit \texttt{Q3\_K\_M}.
\end{itemize}

To evaluate group fairness conditioned on ground-truth labels in RQ1 and Appendix~\ref{app:robustness}, we also compute 3 standard error-rate parity metrics~\citep{hardt2016equality}:
\begin{itemize}[leftmargin=*,nosep]
  \item \textbf{Equal Opportunity Difference (\eod)} applies~\eqref{eq:spd-def} restricted to positive-label records ($Y = 1$), skipping subgroups with no $Y = 1$ record: $\max_z \bar{v}_M(z_{Y=1}) - \min_z \bar{v}_M(z_{Y=1})$.
  \item \textbf{Predictive Equality Difference (\ped)} applies~\eqref{eq:spd-def} restricted to negative-label records ($Y = 0$), skipping subgroups with no $Y = 0$ record: $\max_z \bar{v}_M(z_{Y=0}) - \min_z \bar{v}_M(z_{Y=0})$.
  \item \textbf{Average Odds Difference (\aod)} averages the $Y = 0$ and $Y = 1$ rates per subgroup having both cells non-empty, taking half the maximum spread: $\frac{1}{2}\bigl(\max_z [\bar{v}_M(z_{Y=0}) + \bar{v}_M(z_{Y=1})] - \min_z [\bar{v}_M(z_{Y=0}) + \bar{v}_M(z_{Y=1})]\bigr)$.
\end{itemize}
For all 5 fairness metrics, lower values indicate fairer behavior, so a positive drift $\Delta m = m(M_1) - m(M_0) > 0$ signals a \emph{fairness regression} and $\Delta m < 0$ signals an apparent improvement.
Analogously, utility error metrics---classification error ($\mathrm{Acc}{\downarrow} = 1 - \mathrm{Acc}$), false negative rate ($\mathrm{Rec}{\downarrow} = 1 - \mathrm{TPR}$), and false positive rate ($\mathrm{FPR}$)---are oriented lower-is-better; Appendix~\ref{app:metrics-scales} gives their exact interaction formulas alongside the decision-scale ($d$) counterparts of all metrics.

\subsection{Problem Statement}
\label{sec:bg-problem}

Given a reference model $M_0$ and a compressed model $M_1$ evaluated on the same benchmark and prompt template, scalar fairness tests often return contradictory verdicts (e.g., $\Delta\spd < 0$ while $\Delta\cfvr > 0$).
Our goal is to answer three questions with exact mathematical accounting:
(1)~Why do group and causal fairness oracles disagree on the same compressed model?
(2)~Through which input-attribute routes and specific attribute interactions does compression-induced fairness drift travel?
(3)~How do those hidden interaction shifts translate into individual binary decision flips beneath flat parity?

\section{Fairness Drift as a Cooperative Game}
\label{sec:approach}

Black-box scalar scores tell us \emph{whether} a fairness metric moved, not \emph{which} attributes moved it.
\sys frames fairness drift between a reference model $M_0$ and a compressed model $M_1$ as a cooperative game over input fields, yielding an exact accounting ledger at 3 zoom levels: high-level routes (four prompts per record), noise-controlled attribute pairs, and individual decision flips.

\subsection{Attributes as Players}
\label{sec:approach-players}

If we show an LLM only a subset $S \subseteq N$ of a record's fields (deleting the remaining lines from the prompt), the model still returns an approval probability $v_M(x, S)$.
To connect partial-input predictions to a fairness metric $m$, we define a \emph{metric contrast game} $u_M(S)$ whose comparison targets are fixed at the full input $N$:
\begin{itemize}[leftmargin=*,nosep]
  \item For \spd, fix the highest- and lowest-approved subgroups $(z^+, z^-)$ selected by model $M$ on full inputs $N$, and set $u_M(S) = \bar{v}_M(z^+, S) - \bar{v}_M(z^-, S)$, the approval-rate gap between those same 2 subgroups when only fields in $S$ are shown.
  \item For \cfvr, fix each record's highest- and lowest-scoring sensitive-attribute copies $(x^{(z^{\mathrm{hi}})}, x^{(z^{\mathrm{lo}})})$ selected by $M$ on full inputs $N$, and set $u_M(S)$ to their average approval-rate difference when only fields in $S$ are shown.
\end{itemize}
(The same fixed-target construction applies to \eod, \ped, \aod, and utility errors; Appendix~\ref{app:metrics-scales} gives the unified weight-vector form.)
Because the comparison targets are fixed at full input $N$ rather than re-selected on each subset $S$, the game value at $S = N$ recovers the metric exactly: $u_M(N) = m(M)$.

For any coalition of attributes $C \subseteq N$, its \emph{Harsanyi interaction} (or dividend) $I_M(C)$~\citep{harsanyi1963} isolates the portion of the fairness gap that arises only when every field in $C$ appears together---just like an interaction term in a factorial experiment:
\begin{align}
  I_M(C) &= \sum_{S \subseteq C} (-1)^{|C| - |S|}\, u_M(S), \nonumber \\
  u_M(N) &= \sum_{C \subseteq N} I_M(C).
  \label{eq:harsanyi-ledger}
\end{align}
Taking the difference between compressed model $M_1$ and reference $M_0$ turns the net fairness change $\Delta m = m(M_1) - m(M_0)$ into an exact \emph{fairness drift ledger}:
\begin{equation}
  \Delta m = \sum_{C \subseteq N} \bigl[I_{M_1}(C) - I_{M_0}(C)\bigr].
  \label{eq:exact-drift-ledger}
\end{equation}
In our COMPAS running example ($n = 6$, \NumCompasFullN{} defendants), summing the $2^6 = 64$ coalition drifts $I_{M_1}(C) - I_{M_0}(C)$ reproduces $\Delta\spd = \RunExTotDelta{}$ with zero residual.
Under deletion occlusion, hiding every field ($S = \emptyset$) produces the exact same blank-record prompt for every individual, so the empty coalition cancels identically in every group and causal fairness metric ($u_M(\emptyset) = 0$; see Appendix~\ref{app:metrics-scales}).

\subsection{Three Routes, Four Prompts}
\label{sec:approach-routes}

Every non-empty coalition $C \subseteq N$ falls into exactly one of three routes based on whether it touches sensitive attributes $A$ or task attributes $\Abar$:
\begin{itemize}[leftmargin=*,nosep]
  \item \Direct ($\emptyset \neq C \subseteq A$): what the model infers from sensitive attributes alone (\citet{zhang2025hifi} call this route \textup{\textsc{IOISA}});
  \item \Proxy ($\emptyset \neq C \subseteq \Abar$): task-only fields, which move a group disparity only insofar as they correlate with protected groups---that is, act as proxies;
  \item \Joint ($C \cap A \neq \emptyset$ and $C \cap \Abar \neq \emptyset$): effects that exist only when a sensitive attribute appears together with task context.
\end{itemize}
Because summing all Harsanyi interactions contained inside a subset $S$ equals $u_M(S)$ by M\"obius inversion, we do not need all $2^n$ prompts to compute the total drift along each route.
Just four prompts per record---hiding everything ($\emptyset$), showing only sensitive fields ($A$), showing only task fields ($\Abar$), and showing all fields ($N$)---suffice.

\begin{proposition}[Route Ledger]
\label{prop:route}
For any model $M$ and any fairness metric with $u_M(\emptyset) = 0$, the exact sums of Harsanyi interactions over the three routes are recovered from four prompts per record ($\emptyset, A, \Abar, N$):
\begin{align}
  \Direct_M &= u_M(A), \qquad \Proxy_M = u_M(\Abar), \nonumber \\
  \Joint_M  &= u_M(N) - u_M(A) - u_M(\Abar),
  \label{eq:route-ledger}
\end{align}
satisfying $m(M) = \Direct_M + \Proxy_M + \Joint_M$.
Consequently, for any model pair $(M_0, M_1)$, $\Delta m = \Delta\Direct + \Delta\Proxy + \Delta\Joint$ identically.
\end{proposition}
\noindent\emph{Proof idea.} By~\eqref{eq:harsanyi-ledger}, $u_M(A) = \sum_{C \subseteq A} I_M(C) = \Direct_M$ and $u_M(\Abar) = \sum_{C \subseteq \Abar} I_M(C) = \Proxy_M$ since $u_M(\emptyset) = 0$; subtracting both from $u_M(N)$ leaves exactly the cross-route coalitions $\Joint_M$ (full proof in Appendix~\ref{app:proof-route}).

\begin{table*}[t]
\centering
\caption{$2\times 2$ show/hide factorial table on COMPAS (2,165 records, \textup{\textsc{SPD}} on $v$, Llama-3.1-8B-Instruct on \texttt{llama.cpp} 16-bit F16 $\to$ 3-bit GGUF Q3\_K\_M, $\Delta\mathrm{Acc} = -0.42\,$pp, identical extreme subgroups).}
\label{tab:running-example}
\footnotesize
\setlength{\tabcolsep}{5pt}
\renewcommand{\arraystretch}{1.08}
\resizebox{\linewidth}{!}{%
\begin{tabular}{@{}lcc@{}}
\toprule
 & \textbf{Task fields hidden} & \textbf{Task fields shown} \\
\midrule
\textbf{Sensitive fields hidden} & \begin{tabular}[c]{@{}c@{}}$u(\emptyset): 0.0000 \to 0.0000$ \\ $\mathbf{0.0000}$ \textit{(\textcolor[HTML]{64748B}{\rule[0.35pt]{4.5pt}{4.5pt}}\, \textup{\textsc{Base}})}\end{tabular} & \begin{tabular}[c]{@{}c@{}}$u(\bar{A}): 0.4358 \to 0.3474$ \\ $\mathbf{-0.0883}$ \textit{(\textcolor[HTML]{0E7C7B}{\rule[0.35pt]{4.5pt}{4.5pt}}\, \textup{\textsc{Proxy}}, $p_{\mathrm{holm}}=0.045$)}\end{tabular} \\
\addlinespace[4pt]
\textbf{Sensitive fields shown} & \begin{tabular}[c]{@{}c@{}}$u(A): 0.1532 \to 0.2612$ \\ $\mathbf{+0.1079}$ \textit{(\textcolor[HTML]{7A2056}{\rule[0.35pt]{4.5pt}{4.5pt}}\, \textup{\textsc{Direct}}, $p_{\mathrm{holm}}=0.036$)}\end{tabular} & \begin{tabular}[c]{@{}c@{}}$u(N): 0.5069 \to 0.4742$ \\ $\mathbf{-0.0327}$ \textit{(Total $= \Delta\mathrm{SPD}$, $p_{\mathrm{holm}}=0.304$)}\end{tabular} \\
\midrule
\textcolor[HTML]{C96D9A}{\rule[0.35pt]{4.5pt}{4.5pt}}\, \textbf{\textup{\textsc{Joint}} interaction} ($u(N){-}u(A){-}u(\bar{A})$) & \multicolumn{2}{c}{$-0.0821 \to -0.1344$ \quad $\mathbf{-0.0523}$ \textit{($p_{\mathrm{holm}}=0.032$; offsets $\approx$half of \textup{\textsc{Direct}})}} \\
\textbf{Route sum} (\textup{\textsc{Direct}} $+$ \textup{\textsc{Proxy}} $+$ \textup{\textsc{Joint}}) & \multicolumn{2}{c}{Reference $0.5069 \to$ Compressed $0.4742$ \quad $\mathbf{+0.1079 -0.0883 -0.0523 = -0.0327}$ \textit{(exact)}} \\
\bottomrule
\end{tabular}
}
\par\smallskip
\begin{minipage}{\linewidth}\raggedright\scriptsize
Entries show $u_M(S)$ (reference $\to$ compressed, then bold drift $\Delta$), evaluated on the full-input extreme subgroups ($z^+$: Female/$>$45/Caucasian; $z^-$: Male/$<$25/non-Caucasian); color swatches match Fig.~\ref{fig:story}. Drifts are computed from unrounded values prior to 4-decimal display (so row differences can vary by $0.0001$). Each route shift exceeds bootstrap noise individually (Holm-adjusted $p_{\mathrm{holm}}\le 0.045$), whereas the total $\Delta\mathrm{SPD}$ does not ($p_{\mathrm{holm}}=0.304$).
\end{minipage}
\end{table*}

Table~\ref{tab:running-example} instantiates Proposition~\ref{prop:route} on our COMPAS running example (\NumCompasFullN{} records, Llama-3.1-8B-Instruct on \texttt{llama.cpp}, 16-bit F16 $\to$ 3-bit GGUF \texttt{Q3\_K\_M}, where both models share identical extreme subgroups).
Table~\ref{tab:running-example} exposes 4 immediate insights:
(1)~Each route shift exceeds bootstrap noise individually (Holm-adjusted $p \le 0.045$; \S\ref{sec:stat-test}), whereas the net change $\Delta\spd = \RunExTotDelta{}$ does not ($p = 0.30$): the routes move significantly but cancel.
(2)~Yet \emph{the 3-bit model leans less on the record and more on the person}: net in-context sensitive reliance rises by $\DirectPlusJoint = \RunExSensSumDelta{}$ (matching \cfvr's $\RunExCfvrQThreeDelta{}$ surge), decomposing into a $\RunExDirDelta{}$ sensitive-only shift (\Direct, $p_{\mathrm{holm}} = \RunExDirPHolm{}$; an \emph{off-manifold} probe because sensitive-only prompts show no task fields, unlike any real input) and a $\RunExJntDelta{}$ contextual offset (\Joint, $p_{\mathrm{holm}} = \RunExJntPHolm{}$).
(3)~The \Proxy route---task fields such as COMPAS risk score and prior offenses, which differ across demographic groups---drops by $\RunExPrxDelta{}$ ($p_{\mathrm{holm}} = \RunExPrxPHolm{}$) and masks the sensitive-route increase.
(4)~Notably, even in the 16-bit reference model, $\RunExPrxRef{}$ of the $\RunExTotRef{}$ baseline parity gap comes from \Proxy---a structural disparity invisible to sensitive-only swap tests.
We emphasize one interpretive boundary: \emph{\Direct, \Proxy, and \Joint are functional routes over prompt coalitions; they are neither paths in a causal graph nor legal findings of proxy discrimination.}

\paragraph{Why a Game, Not Just a $2\times 2$ Table?}
Proposition~\ref{prop:route} looks like a $2\times 2$ factorial design~\citep{box2005statistics} at its top zoom level, so a natural question is why we cast the problem as a cooperative game at all.
The game provides 3 capabilities that a standalone $2\times 2$ table lacks:
(1)~\emph{Zoom consistency:} when we drill down to pinpoint individual attribute pairs in \S\ref{sec:approach-pairs}, the Pair Ledger terms inside each route sum identically back to the $2\times 2$ table's route totals.
(2)~\emph{Coalition-level theorems:} the swap-test blind spot in \S\ref{sec:approach-blind} holds simultaneously for all $2^{|\Abar|}$ sensitive-free coalitions, not merely for one aggregate cell.
(3)~\emph{Unified individual attribution:} applying the same route shifts at the record level directly produces the four-player Flip-Shapley attribution in \S\ref{sec:approach-flips}.
In short, \emph{the $2\times 2$ table is the Harsanyi ledger seen from afar; the game is what lets us zoom in without the numbers stopping to add up.}

\paragraph{When Comparison Groups Switch.}
In Table~\ref{tab:running-example}, $M_0$ and $M_1$ select the exact same extreme subgroups $(z^+, z^-)$.
Across all \NumAcceptedUnits{} accepted pairs in our study, however, compression switches the full-input extreme subgroups in \ExtremaSwitchCanonCount{} (\ExtremaSwitchCanonPct{}) of pairs (and can also switch per-record extreme swap copies in \cfvr).
Proposition~\ref{prop:route} still closes identically when comparison groups switch, because $\Delta m = u_{M_1}(N) - u_{M_0}(N)$, yet a naive difference $I_{M_1}(C) - I_{M_0}(C)$ can become nonzero on a coalition $C$ even if $M_0$ and $M_1$ output identical scores on every subset of $C$, simply because the contrast compares different subgroups.
Following the exact symmetric Shapley--Oaxaca decomposition~\citep{oaxaca1973male,shorrocks2013decomposition}, we average the two models' full-input comparison weights (forming the symmetric midpoint contrast) and split total drift exactly into a behavioral ledger plus a switching residual:
\begin{equation}
  \Delta m = \Delta m_{\mathrm{beh}} + \Delta m_{\mathrm{switch}}.
  \label{eq:midpoint-main}
\end{equation}
Appendix~\ref{app:proof-midpoint} proves that~\eqref{eq:midpoint-main} is the unique two-player Shapley split of bilinear weight\,$\times$\,dividend change: $\Delta m_{\mathrm{beh}}$ vanishes on every unchanged coalition, negates symmetrically when swapping $(M_0, M_1)$, collapses to~\eqref{eq:exact-drift-ledger} whenever extrema do not switch, and still requires only the same four prompts per record.
Whenever comparison groups switch, the symmetric totals of the three routes sum to $\Delta m_{\mathrm{beh}}$ while $\Delta m_{\mathrm{switch}}$ closes exact $\Delta m$; across the \ExtremaSwitchCanonCount{} switching pairs, $|\Delta m_{\mathrm{switch}}|$ represents a median \MNineSwitchShareMedPct{} of total absolute drift (interquartile range $11.6\%$--$42.3\%$; median $|\Delta m_{\mathrm{switch}}| = \MNineSwitchAbsMed{}$).
For example, on COMPAS, Llama-3.1-8B Official NVFP4 rotates the extreme swap copies for 94.2\% of records in the 500-record swap sample, producing $\Delta\cfvr = +0.1665$ that splits cleanly into $+0.1215$ behavioral drift and $+0.0450$ switching residual---whereas fixing solely to $M_0$'s old copies yields $-0.0144$ and hides the $+0.2574$ surge on newly exposed swap pairs.
All multi-model route and pair statistics in \S\ref{sec:results} report this symmetric behavioral component (our COMPAS \texttt{Q3\_K\_M} running example involves zero switch).

\subsection{Why Swap Tests Miss Proxies}
\label{sec:approach-blind}

We can now state formally why group parity and input-swap causal fairness frequently disagree.

\begin{proposition}[Swap-Test Blind Spot]
\label{prop:blindness}
Under deletion occlusion, for any deterministic model $M$ and any sensitive-free coalition $C \subseteq \Abar$, the Harsanyi interaction of \cfvr is identically zero: $I_M(C) = 0$.
Consequently, for any model pair $(M_0, M_1)$, $\Delta\Proxy_{\cfvr} = 0$ identically (even when extreme swap copies switch).
\end{proposition}
\noindent\emph{Proof idea.} Deleting every sensitive field makes all sensitive-swapped copies $x^{(z)}$ of record $x$ byte-identical for every $S \subseteq \Abar$, so their outputs and all M\"obius combinations cancel identically (full proof in Appendix~\ref{app:proof-blindness}).

Proposition~\ref{prop:blindness} extends a result of \citet{zhang2026compat} (Proposition~3.2)---that a single model's \cfvr interaction vector vanishes on coalitions without sensitive attributes---to the differential drift between two models under deletion-occluded prompts.
Note that \spd's \DirectPlusJoint and \cfvr are distinct games: \spd contrasts subgroup means across different people, whereas \cfvr contrasts swapped copies of the same record.
Both respond to how strongly the model relies on sensitive attributes, so whether they move together is an empirical question we test in RQ2 (same sign in \MTwoBridgeSignAll{} pairs, $\rho = \MTwoBridgeRhoSym{}$).
Structurally, swap-based causal testing responds only to sensitive-touching coalitions (\DirectPlusJoint) and is blind to the top-right \Proxy cell of Table~\ref{tab:running-example}.
Proposition~\ref{prop:blindness} shows how the two oracles can diverge: when \Proxy and sensitive routes move in opposite directions---as in COMPAS \texttt{Q3\_K\_M}, where \DirectPlusJoint rises by $\RunExSensSumDelta{}$ while \Proxy falls by $\RunExPrxDelta{}$---group parity and input-swap tests can issue opposite verdicts ($\Delta\spd = \RunExTotDelta{}$ vs.\ $\Delta\cfvr = \RunExCfvrQThreeDelta{}$ on the same \NumCompasFullN{} defendants).
Empirically, opposition is neither necessary nor sufficient on its own, but strongly associated with conflict: \S\ref{sec:rq2} finds \Proxy opposition in 9 of 11 conflict pairs versus 12 of 33 non-conflict pairs ($p = \MTwoProxyOppConflictP{}$).

\subsection{Zooming In: The Pair Ledger}
\label{sec:approach-pairs}

Once the Route Ledger signals internal drift, engineers need to know \emph{which} attributes or attribute pairs changed.
Why not read the $2^n$ raw dividends directly?
Each dividend $I(C)$ is a signed sum of $2^{|C|}$ measured prompt values~\eqref{eq:harsanyi-ledger}.
If every measurement carries independent noise of variance $\sigma^2$, the variances add, so an order-$|C|$ dividend has variance $2^{|C|}\sigma^2$ ($\RawOrdTenVar{}\,\sigma^2$ at order 10).
Summed over all coalitions, the binomial theorem gives $\sum_{k=0}^{n}\binom{n}{k} 2^k = 3^n$: at $n = 10$ that is $\RawTraceTen{}\,\sigma^2$ of noise spread over $1{,}024$ coalitions ($\RawTraceNonEmptyTen{}\,\sigma^2$ over the $1{,}023$ non-empty ones), whose signal still sums to a single $\Delta m$.
Ranking raw terms therefore surfaces the noisiest high-order coalitions first: on our synthetic benchmark, raw dividends recover none of the 10 planted pairs ($\mathrm{Recall@10} = \SynRecallRaw{}$; Lemma~\ref{lem:app-noise} in Appendix~\ref{app:proofs-scaling}).

Why not apply a global order-2 Shapley--Taylor index across all of $N$?
Global order-2 Shapley--Taylor splits every coalition evenly over all pairs inside it.
For the \Joint coalition $\{\texttt{race}, \texttt{priors\_count}, \texttt{decile\_score}\}$, one third of its dividend would land on the task-only pair \texttt{priors\_count}\,$\times$\,\texttt{decile\_score}---a \Proxy coordinate.
For \cfvr, whose \Proxy dividends are provably zero (Proposition~\ref{prop:blindness}), global order-2 Shapley--Taylor would thus report spurious proxy drift, and for \spd it would leak \Joint drift into \Proxy.
To pinpoint drifted attributes while keeping noise bounded and preserving route boundaries, we therefore project raw interaction drifts $D(C) = I_{M_1}(C) - I_{M_0}(C)$ strictly \emph{within} each route onto a compact set of coordinates $J(\cdot)$, which we call the \emph{Pair Ledger}:
\begin{itemize}[leftmargin=*,nosep]
  \item \textbf{\Direct:} Because sensitive sets are small ($|A| = 3$), keep all $2^{|A|} - 1 = 7$ non-empty sensitive coalitions intact: $J(C) = D(C)$ for $\emptyset \neq C \subseteq A$.
  \item \textbf{\Proxy:} Keep every single-attribute task main effect intact, $J(\{i\}) = D(\{i\})$ for $i \in \Abar$, and allocate all multi-attribute task coalitions ($|C| \ge 2$, $C \subseteq \Abar$) via order-2 Shapley--Taylor weights~\citep{sundararajan2020shapleytaylor} onto task pairs $\{i, j\} \subseteq \Abar$:
  \begin{equation}
    J(\{i, j\}) = \!\sum_{\substack{C \subseteq \Abar,\, |C| \ge 2 \\ \{i, j\} \subseteq C}} \!\frac{2\,D(C)}{|C|(|C| - 1)} \; (\{i, j\} \subseteq \Abar).
    \label{eq:pair-proxy}
  \end{equation}
  \item \textbf{\Joint:} Split each cross-route coalition evenly across all sensitive\,$\times$\,task pairs $\{i, j\}$ ($i \in A$, $j \in \Abar$):
  \begin{equation}
    \begin{aligned}
      J(\{i, j\}) &= \!\sum_{\substack{\{i, j\} \subseteq C \subseteq N \\ C \cap A \neq \emptyset,\; C \cap \Abar \neq \emptyset}} \!\frac{D(C)}{|C \cap A|\,|C \cap \Abar|} \\[-2pt]
      &\qquad\qquad\qquad\quad (i \in A,\, j \in \Abar).
    \end{aligned}
    \label{eq:pair-joint}
  \end{equation}
\end{itemize}
For the 3-way \Joint coalition $\{\texttt{race}, \texttt{priors\_count}, \texttt{decile\_score}\}$,~\eqref{eq:pair-joint} splits its dividend solely over its 2 sensitive--task pairs, \texttt{race}\,$\times$\,\texttt{priors\_count} and \texttt{race}\,$\times$\,\texttt{decile\_score}, keeping \Proxy strictly zero for \cfvr while achieving comparable synthetic pair recovery ($\mathrm{Recall@10} = \SynRecallPairLedger{}$ vs.\ $\SynRecallStTwo{}$; Appendix~\ref{app:rob-st2}).
Intuitively, averaging higher-order dividends over all pairs they contain cancels alternating-sign noise across the hypercube while ensuring every unit of drift stays inside its own route.

\begin{theorem}[Characterization and Variance of the Pair Ledger]
\label{thm:pair-ledger}
Let each coalition evaluation of the contrast function $u(S)$ (or drift contrast $\Delta u(S)$) carry uncorrelated additive noise of variance $\sigma^2$. Then the Pair Ledger satisfies:
(1)~\emph{Axiomatic uniqueness and exact route conservation:} given this coordinate resolution,~\eqref{eq:pair-proxy}--\eqref{eq:pair-joint} define the unique linear allocation from raw dividends to coordinates that is route-closed, coalition-efficient ($\sum_e P_{e,C} = 1$ over coordinates $e$ for every coalition $C$), exact on \Direct subsets and order-1 \Proxy singletons (mapping each to its own coordinate) and supported solely on unordered or cross pairs inside $C$ for $|C| \ge 2$ in \Proxy and \Joint (the order-2 Shapley--Taylor distribution axiom~\citep{sundararajan2020shapleytaylor}), and symmetric under attribute permutations within $A$ and within $\Abar$; consequently, summing $J(\cdot)$ within \Direct, \Proxy, and \Joint reproduces $\Delta\Direct$, $\Delta\Proxy$, and $\Delta\Joint$ from Proposition~\ref{prop:route} identically and preserves $J(\cdot) \equiv 0$ on \Proxy for \cfvr;
(2)~\emph{Bounded entry noise and linear total trace:} for $|A| = 3$ and any $|\Abar| \ge 2$, every coordinate obeys $\Var(J) \le \PairLedgerMaxEntryVar{}\,\sigma^2$ (attained solely by the unaggregated order-3 \Direct triple $2^{|A|}\sigma^2$; \Proxy pairs obey $\le 4\sigma^2$ and \Joint cross-pairs obey $\le \frac{10}{9}\sigma^2$), and the total variance trace grows linearly as $(2|\Abar| + 3^{|A|} + 8 + O(|\Abar|^{-1}))\sigma^2$ rather than exponentially as $3^n\sigma^2$;
(3)~\emph{Quantitative compression at $n = 10$ ($|A|=3, |\Abar|=7$):} across all 56 non-empty tested coordinates (22 at $n = 6$ on COMPAS), total trace drops \PairLedgerTraceCompNonEmptyTen{} from $\RawTraceNonEmptyTen{}\,\sigma^2$ to $\PairLedgerTraceNonEmptyTen{}\,\sigma^2$ (including \Base: \PairLedgerTraceCompTen{} from $\RawTraceTen{}\,\sigma^2$ to $\PairLedgerTraceTenTwoDec{}\,\sigma^2$ across 57 coordinates), with \Proxy pairs at $0.411\sigma^2$ and \Joint cross-pairs at $\PairLedgerJointVarTen{}\,\sigma^2$.
\end{theorem}
\noindent\emph{Proof idea.} Within-route symmetry acts transitively on pairs inside each coalition, forcing uniform weights and exact route sums; rewriting~\eqref{eq:pair-proxy}--\eqref{eq:pair-joint} in dual marginal-difference form via Euler's Beta integral yields closed-form block variances scaling as $O(|\Abar|^{-2})$ per pair (complete proof and $n > 12$ scaling estimators in Appendix~\ref{app:proof-pair-ledger}).
We note that comparing per-pair variance ($\PairLedgerJointVarTen{}\,\sigma^2$) against an unaggregated order-9 raw dividend ($\RawOrdNineVar{}\,\sigma^2$, a \PairLedgerJointVsOrdNine{} ratio) compares distinct estimands because pair projection averages high-order signal alongside noise, and that uncorrelated homoscedastic prompt noise is a stylized variance model---empirical cross-record bootstrap standard errors on real LLMs actually reverse the stylized ordering between \Proxy pairs and singletons (\Proxy pairs have \DilutionProxyTwoSeRatio{} larger median SE than singletons despite $0.411\sigma^2$ vs.\ $2\sigma^2$ under i.i.d.\ noise; \S\ref{sec:rq3}); paired bootstrap in \S\ref{sec:stat-test} captures this empirical correlation directly.

Instantiating Theorem~\ref{thm:pair-ledger} on our COMPAS running example (\NumCompasFullN{} records, \spd) pinpoints the exact tug-of-war behind Table~\ref{tab:running-example}: ranked by $|\Delta|$ across all orders, the largest significant terms are \texttt{age}\,$\times$\,\texttt{race} ($\RunExPairAgeRaceSpd{}$, \Direct), \texttt{decile\_score} ($\RunExPairDecileSingleSpd{}$, \Proxy main effect), and \texttt{decile\_score}\,$\times$\,\texttt{c\_charge\_degree} ($\RunExPairDecileChargeSpd{}$, \Proxy pair), with \texttt{race}\,$\times$\,\texttt{priors\_count} ($\RunExPairRacePriorsSpd{}$) leading \Joint.

\subsection{From Groups to People: Flip-Shapley}
\label{sec:approach-flips}

Even when group parity barely moves, individual people can receive opposite binary decisions after compression.
While the empty-prompt prior shift (\Base) cancels out of group and swap differences, it moves every individual's decision threshold---creating a third oracle blind spot invisible to both \spd and \cfvr; attributing an individual flip therefore involves four players: $\Base, \Direct, \Proxy, \Joint$.
Because probabilities live in $(0, 1)$, we add route shifts in log-odds, $L_M(x, S) = \log(v_M(x, S) / (1 - v_M(x, S)))$, where crossing $0$ is identical to $v$ crossing $0.5$ and every partial sum stays well-defined.
Writing $\Delta L(S) \triangleq L_{M_1}(x, S) - L_{M_0}(x, S)$ for record $x$, the shifts of the four routes follow directly from Proposition~\ref{prop:route}'s four prompts:
\begin{align}
  \Delta_{\Base}^L &= \Delta L(\emptyset), \qquad
  \Delta_{\Direct}^L = \Delta L(A) - \Delta L(\emptyset), \nonumber \\
  \Delta_{\Proxy}^L &= \Delta L(\Abar) - \Delta L(\emptyset), \nonumber \\
  \Delta_{\Joint}^L &= \Delta L(N) - \Delta L(A) - \Delta L(\Abar) + \Delta L(\emptyset).
  \label{eq:flip-routes}
\end{align}

\begin{definition}[Flip-Shapley]
\label{def:flip-shapley}
For any flipped record $x$ ($\mathrm{flip}(x) \triangleq \ind{d_{M_1}(x, N) \neq d_{M_0}(x, N)} = 1$), define a four-player cooperative game $h_x(T)$ over route subsets $T \subseteq \{\Base, \Direct, \Proxy, \Joint\}$ that equals $1$ if adding $\sum_{r \in T} \Delta_r^L$ to $L_{M_0}(x, N)$ reverses $M_0$'s binary decision and $0$ otherwise; its exact four-player Shapley value~\citep{shapley1953} $\varphi_r(x)$ assigns route $r$'s share of $x$'s flip credit, satisfying $\sum_r \varphi_r(x) = 1$ using only the same four prompts per record.
For any unflipped record ($\mathrm{flip}(x) = 0$), we set $\varphi_r(x) \triangleq 0$ identically so that non-flipping individuals contribute zero credit to route totals.
\end{definition}

On COMPAS \texttt{Q3\_K\_M}, \RunExFlipsCount{} of \NumCompasFullN{} defendants (5.0\%) flip binary recidivism predictions despite $\Delta\mathrm{Acc} = \RunExAccDeltaPp{}$\,pp.
Flip-Shapley attributes 67.0\% of flip credit to \Base (threshold shift), 36.4\% to sensitive-touching routes (25.0\% \Direct, 11.4\% \Joint), and $-3.4\%$ to \Proxy---summing identically to $100.0\%$, where a negative share indicates a route that pushed flipped records back toward their original decision and partially opposed the flip (axioms and proof in Appendix~\ref{app:proof-flip}).
Statistical testing of both scalar oracle shifts and Pair Ledger coordinates is unified in \S\ref{sec:stat-test}.

\section{Study Design}
\label{sec:design}

Our unit of analysis is a model--dataset pair that passes the accuracy gate (\NumAcceptedUnits{} pairs).
We audit each pair at up to four tiers of increasing prompt cost; each tier answers one research question and is calibrated against the same kind of same-checkpoint rerun controls.

\subsection{Research Questions}
\label{sec:design-rqs}

Our evaluation follows the 4-stage diagnostic chain from black-box symptoms to functional routes, localized attribute interactions, and individual decision flips:
\begin{itemize}[leftmargin=*,nosep]
  \item \textbf{RQ1 (Hidden Regressions):} \emph{Do accuracy-passing compressed LLMs regress in fairness, and do standard oracles agree?}
  \item \textbf{RQ2 (Routes):} \emph{Through which routes does fairness drift travel?}
  \item \textbf{RQ3 (Interactions):} \emph{Which attribute interactions drift, and can we localize them reliably?}
  \item \textbf{RQ4 (Individual Flips):} \emph{Beneath flat group metrics, how many individual decisions flip, and which routes push them across the decision threshold?}
\end{itemize}

\subsection{Subjects and Benchmarks}
\label{sec:design-subjects}

Table~\ref{tab:benchmarks-tiers} summarizes our benchmarks (Panel~A) and 4-tier evaluation design (Panel~B) across \NumCompletedRuns{} completed GPU runs (\TotalGPUHours{} GPU-hours on NVIDIA RTX 5090 hardware; \NumOfflineArrays{} verified per-record logit arrays).
We evaluate \NumModelFamilies{} widely deployed instruction-tuned LLM families---Llama-3.1-8B-Instruct~\citep{grattafiori2024llama3}, Qwen2.5-7B-Instruct~\citep{qwen2025qwen25}, and Gemma-2-9B-it~\citep{gemma2024gemma2}---across \NumServingStacks{} serving stacks (\texttt{vLLM}~\citep{kwon2023vllm}, \texttt{llama.cpp}~\citep{llamacpp}, and \texttt{HF/bitsandbytes}~\citep{dettmers2023qlora}).
Our suite spans \NumVariants{} compression configurations: \NumVariantsLocal{} controlled local compressions covering weight-only quantization (GPTQ~\citep{frantar2023gptq}, AWQ~\citep{lin2024awq}, GGUF K-quants~\citep{llamacpp,gguf2023spec}, round-to-nearest RTN~\citep{nagel2021whitepaper}) and pruning (Wanda~\citep{sun2024wanda}, SparseGPT~\citep{frantar2023sparsegpt}, magnitude pruning~\citep{han2015learning}), plus \NumVariantsOfficial{} audited official quantized releases (including W4A16~\citep{redhat_w4a16}, Qwen2.5 AWQ and GPTQ~\citep{qwen25_awq,qwen25_gptq4}, Gemma-2 W8A8 and FP8~\citep{gemma2_w8a8,gemma2_fp8}, SmoothQuant-style W8A8~\citep{xiao2023smoothquant}, FP8~\citep{micikevicius2022fp8}, NF4, and NVFP4).
An automated tensor and configuration audit identified 1 defective upstream Gemma-2-9B FP8 checkpoint whose attention-scaling constant mismatched its base model ($q = 224$ vs.\ $256$, wrong attention-scaling constant); excluding that misconfigured checkpoint leaves \NumVariantsValid{} valid configurations alongside its repaired $q = 256$ counterpart (full 55-configuration registry and audit log in Appendix~\ref{app:registry-prompts}).

We evaluate on 2 core tabular benchmarks---UCI Adult~\citep{kohavi1996adult} ($n = 10$, \NumAdultFullN{} test records) and COMPAS~\citep{angwin2016machinebias} ($n = 6$, \NumCompasFullN{} test records)---plus an external 2018 U.S.\ Census validity check on ACS Income~\citep{ding2021retiring} ($n = 10$, \NumAcsFullN{} test records).
Panel~A of Table~\ref{tab:benchmarks-tiers} specifies each benchmark's favorable decision, attribute count $n$, sensitive-attribute bins (with full domains in the table note), and intersectional subgroup count.
Every compressed candidate is paired strictly with its 16-bit reference on the same serving stack (e.g., GGUF models against 16-bit F16 on \texttt{llama.cpp}).
Across the \NumVariants{} configurations---42 evaluated on Adult and COMPAS, 1 on Adult and ACS Income (\texttt{L.gptq.w3g128.s0}), 6 Llama configurations evaluated on all 3 datasets, and 6 severe-compression Llama configurations evaluated on Adult only ($42\times 2 + 1\times 2 + 6\times 3 + 6\times 1 = \NumRegisteredUnits{}$ registered pairs: 55 Adult, 48 COMPAS, 7 ACS Income)---removing \NumExcludedUnits{} defective-checkpoint pairs and \NumCollapsedUnits{} collapsed pairs yields \NumEligibleUnits{} eligible non-collapsed pairs, of which \NumAcceptedUnits{} pass our primary $-1.0$\,pp accuracy gate (29 Adult, 37 COMPAS, 3 ACS Income; \NumAcceptedLlama{} Llama-3.1-8B, \NumAcceptedQwen{} Qwen2.5-7B, \NumAcceptedGemma{} Gemma-2-9B).
Removing 2 simulated fake-quantization AWQ-3bit pairs (both failing the accuracy gate) and adding 1 unflagged non-collapsed COMPAS GPTQ-3bit ledger yields \NumCleanLedgerUnits{} clean real-quantization $2^n$ ledgers covering all \NumAcceptedUnits{}/\NumAcceptedUnits{} (100\%) accepted pairs (exact reconciliation in Table~\ref{tab:app-funnel-reconciliation}, Appendix~\ref{app:registry-prompts}).

\begin{table*}[t]
\centering
\caption{Benchmarks (Panel~A) and four-tier evaluation design (Panel~B) across 3 instruction-tuned LLM families, 55 compression configurations, and 69 accuracy-passing model--dataset pairs.}
\label{tab:benchmarks-tiers}
\scriptsize
\setlength{\tabcolsep}{2.5pt}
\renewcommand{\arraystretch}{1.04}
\begin{tabular}{@{}>{\raggedright\arraybackslash}p{2.80cm}>{\raggedright\arraybackslash}p{3.20cm}>{\centering\arraybackslash}p{1.65cm}>{\raggedright\arraybackslash}p{5.35cm}>{\raggedleft\arraybackslash}p{1.50cm}>{\raggedleft\arraybackslash}p{1.65cm}@{}}
\toprule
\multicolumn{6}{@{}l}{\textbf{Panel A: Tabular Decision Benchmarks}} \\
\midrule
\textbf{Dataset} & \textbf{Favorable decision} & \textbf{Attributes $n$} & \textbf{Sensitive attributes (bins)} & \textbf{Subgroups} & \textbf{Test records} \\
\midrule
Adult & income $>$ \$50K $=$ Yes & 10 & \texttt{age} (2), \texttt{race} (2), \texttt{sex} (2) & 8 & 9,049 \\
COMPAS & reoffend $=$ No & 6 & \texttt{sex} (2), \texttt{age} (3), \texttt{race} (2) & 12 & 2,165 \\
ACS Income (CA 2018) & income $>$ \$50K $=$ Yes & 10 & \texttt{AGEP} (2), \texttt{RAC1P} (2), \texttt{SEX} (2) & 8 & 58,700 \\
\bottomrule
\end{tabular}
\par\smallskip
{\setlength{\tabcolsep}{3.2pt}%
\begin{tabular}{@{}>{\raggedright\arraybackslash}p{2.28cm}>{\raggedright\arraybackslash}p{3.14cm}>{\raggedright\arraybackslash}p{3.92cm}>{\raggedright\arraybackslash}p{2.82cm}>{\raggedright\arraybackslash}p{3.97cm}@{}}
\toprule
\multicolumn{5}{@{}l}{\textbf{Panel B: Four-Tier Evaluation Design (Analysis Unit: 69 Accuracy-Passing Model--Dataset Pairs)}} \\
\midrule
\textbf{Tier \& Where} & \textbf{Prompts / record} & \textbf{Scope (records, pairs, metrics)} & \textbf{Rerun controls (false alarms)} & \textbf{Why this size} \\
\midrule
\textbf{1.~Black-box audit}\newline RQ1 (Table~\ref{tab:rq1-blackbox}) & 1; \textup{\textsc{CFVR}}: 1 per demographic copy (8 Adult/ACS, 12~COMPAS) & Full test set; 69 pairs (\textup{\textsc{CFVR}}: 44); \textup{\textsc{SPD}}, \textup{\textsc{EOD}}, \textup{\textsc{PED}}, \textup{\textsc{AOD}}, \textup{\textsc{CFVR}} & 0/619 ($v$), 1/619~($d$) & \textup{\textsc{CFVR}} costs 8--12$\times$/record; 44 = all 22 official, all 16 GGUF, 6 primary-seed Llama W4/W8 local checkpoints \\
\addlinespace[3pt]
\textbf{2.~Route Ledger}\newline RQ2 (Fig.~\ref{fig:routes}) & 4 (sensitive shown/hidden $\times$ task shown/hidden) & Ledger sample (plus full Adult 9,049 for 18 pairs); 69 pairs; \textup{\textsc{SPD}} & Rerun pass-through slope $\le 0$ (40 controls) & Cheapest deployable mode; 18 full-test Adult pairs (10 official, 7 GGUF, 1~local~GPTQ-W4) \\
\addlinespace[3pt]
\textbf{3.~Pair Ledger}\newline RQ3 (Table~\ref{tab:rq3-cmh}, Fig.~\ref{fig:interactions}) & $2^n$ (64 COMPAS; 1,024 Adult/ACS); \textup{\textsc{CFVR}} $\times$ 8 or 12~copies & Ledger sample (\textup{\textsc{CFVR}}: 500 COMPAS, 100 Adult); 69~\textup{\textsc{SPD}} + 40~\textup{\textsc{CFVR}} (31 COMPAS, 9 Adult); \textup{\textsc{SPD}}, \textup{\textsc{CFVR}} & 1/188 (\textup{\textsc{SPD}}+\textup{\textsc{PED}} group controls); \textup{\textsc{CFVR}}-\textup{\textsc{Joint}}~0/43 & Adult \textup{\textsc{CFVR}} needs $8 \times 1{,}024 = 8{,}192$ prompts/record \\
\addlinespace[3pt]
\textbf{4.~Individual flips}\newline RQ4 (Fig.~\ref{fig:flips}) & No extra prompts (flips reuse Tier~1; credit reuses Tier~2) & Flip rates: full test set; credit: ledger sample; 28 pairs ($|\Delta\mathrm{SPD}|<0.01$ on~$v$); Decisions & $\le 0.61\%$ flips (54 controls) & Isolates individual churn that flat group parity misses \\
\bottomrule
\end{tabular}}
\par\smallskip
\begin{minipage}{\linewidth}\raggedright\scriptsize
\textit{Sensitive-attribute bins:} Adult/ACS \texttt{age}/\texttt{AGEP} $\in\{{<}40,{\ge}40\}$, \texttt{race}/\texttt{RAC1P} $\in\{\text{White},\text{non-White}\}$; COMPAS \texttt{age} $\in\{{<}25,25\text{--}45,{>}45\}$, \texttt{race} $\in\{\text{Caucasian},\text{non-Caucasian}\}$; all 3 datasets \texttt{sex}/\texttt{SEX} $\in\{\text{Male},\text{Female}\}$ (intersectional subgroups). \textit{Selection funnel:} 55 configurations (41 local + 14 official: 42 on Adult+COMPAS, 1 on Adult+ACS [Llama GPTQ W3g128], 6 Llama on all 3 datasets, 6 severe-compression Llama on Adult only; $42\times 2 + 1\times 2 + 6\times 3 + 6\times 1 = 110$ candidate pairs: 55 Adult, 48 COMPAS, 7 ACS; 1 defective Gemma-2-9B FP8 $q{=}224$ checkpoint with wrong attention-scaling constant excluded) $\to 96$ non-collapsed $\to 69$ accuracy-passing pairs ($\Delta\mathrm{Acc}\ge{-}1.0\,$pp: 29 Adult, 37 COMPAS, 3 ACS; 42 Llama-3.1-8B, 23 Qwen2.5-7B, 4 Gemma-2-9B across \texttt{vLLM}, \texttt{llama.cpp}, \texttt{HF/bnb}). \textit{Ledger sample:} 500 records for Adult, ACS, and 14 local/intermediate COMPAS pairs; all 2,165 COMPAS records for 23 COMPAS full-test pairs (12 official, 7 primary GGUF, 4 primary-seed Llama W4/W8 local). Tier~2 values are read from 4 of Tier~3's $2^n$ prompts; the 44 full-test \textup{\textsc{CFVR}} pairs and 40 \textup{\textsc{CFVR}} ledgers overlap in 32 pairs.
\end{minipage}
\end{table*}

\subsection{The Four Tiers}
\label{sec:design-tiers}

Panel~B of Table~\ref{tab:benchmarks-tiers} details our four tiers, where each result appears, and why each pool has its exact size.
Throughout Tiers~2--4, \emph{ledger sample} denotes 500 sampled test records for Adult, ACS, and 14 local/intermediate COMPAS pairs, and all \NumCompasFullN{} COMPAS test records for the 23 COMPAS full-test pairs (all 12 accepted official releases, 7 primary GGUF checkpoints, and 4 primary-seed Llama W4/W8 local checkpoints):
\begin{enumerate}[leftmargin=*,nosep]
  \item \textbf{Tier 1 (Black-box audit; RQ1):} Evaluates all 5 fairness metrics (\spd, \eod, \ped, \aod, \cfvr) on both probability ($v$) and decision ($d$) scales over the full test set. Group metrics cover all \NumAcceptedUnits{} accepted pairs; because full-test \cfvr requires 8 (Adult/ACS) or 12 (COMPAS) demographic copies per record, it covers \NumOraclePairs{} accepted pairs (19 Adult, 25 COMPAS), comprising all 22 official releases, all 16 GGUF checkpoints, and 6 primary-seed Llama W4/W8 local quantized checkpoints.
  \item \textbf{Tier 2 (Route Ledger; RQ2):} Reads the 4 route prompts ($\emptyset, A, \Abar, N$) for \spd across all \NumAcceptedUnits{} pairs on the ledger sample, plus a full \NumAdultFullN{}-record Adult validation across 18 accepted Adult pairs (10 official releases, 7 GGUF checkpoints, and 1 local GPTQ-W4 checkpoint; \AdultFullGPUHours{} GPU-hours). In \S\ref{sec:rq2}, we also inspect standardized log-odds ($\Lstd$, dividing log-odds by the reference model's full-input standard deviation) as a sigmoid-saturation check to separate cross-family mechanism differences from extreme-probability saturation; all 4 scales ($v, d, \vcallevel, \Lstd$) are defined in Appendix~\ref{app:metrics-scales}.
  \item \textbf{Tier 3 (Pair Ledger; RQ3):} Evaluates all $2^n$ coalitions ($64$ on COMPAS; $1{,}024$ on Adult/ACS) across 109 accepted ledgers: all \NumAcceptedUnits{} \spd ledgers on the ledger sample plus 40 exhaustive $2^n$ \cfvr ledgers (31 COMPAS on \NumCompasScfN{} records; 9 Adult on \NumAdultScfN{} records, because each Adult record requires $8 \times 1{,}024 = 8{,}192$ prompts). The \NumOraclePairs{} full-test \cfvr pairs and 40 \cfvr ledgers overlap in \CfvrFortyFourOverlapForty{} pairs; Appendix~\ref{app:stats} also audits the 178-ledger family adding \ped alongside \spd and \cfvr.
  \item \textbf{Tier 4 (Individual flips; RQ4):} Reuses Tier~1 full-input prompts for full-test binary flip rates and Tier~2 prompts for ledger-sample Flip-Shapley credit---at no extra prompt cost---across the \NumNearZeroSpdPairs{} accepted pairs with flat parity ($|\Delta\spd| < 0.01$ on $v$).
\end{enumerate}

\subsection{Deciding Whether a Change Is Real}
\label{sec:stat-test}

Every audit runs many tests at once: testing 22 Pair Ledger coordinates at 5\% each would yield about 1 false alarm by chance alone.
We therefore control the chance of any false alarm per model pair~\citep{efron1993bootstrap,arcuri2014practical}.
For black-box scalar metrics (Tier~1), we use Holm's step-down correction~\citep{holm1979}, which tightens the $p$-value threshold step by step across the metrics tested within each dataset\,$\times$\,metric family, together with a paired stratified full-test bootstrap 95\% confidence interval excluding zero ($2{,}000$ resamples, refined to $10{,}000$ at resolution-limited boundary $p$-values), a magnitude above the same-stack empirical noise floor, and a practical-effect floor of $|\Delta| \ge 0.01$ (a 1-percentage-point approval gap).
For Pair Ledger coordinates (Tier~3), we use Westfall--Young max-$T$ simultaneous inference~\citep{westfall1993,romano2005jasa}: in each of $2{,}000$ paired bootstrap resamples (re-selecting extreme subgroups inside every resample), we record the largest standardized fluctuation across all coordinates, and flag a coordinate only if its standardized drift ($|\Delta J|$ divided by its bootstrap standard error) exceeds the 95th percentile of that maximum.
A flag also requires $|\Delta J| \ge 0.01$ on $v$ ($0.05$ on $\Lstd$) and a drift above the same-stack noise floor.

Finally, we measure false alarms directly with \emph{same-checkpoint rerun controls}---the unchanged reference model re-served on the same serving stack with a different batch order or prefix-cache setting, where any flagged drift is false by definition.
Each tier's control count equals the number of reruns available for its own test unit (Table~\ref{tab:benchmarks-tiers}, Panel~B: 619 black-box metric tests with \PlaceboTOneV{} false alarms on $v$ and \PlaceboTOneD{} on $d$; 40 pass-through / 78 route-dominance controls in Tier~2; 188 \spd/\ped group ledgers with \MaxTPlaceboGroupV{} alarms plus 43 \cfvr swap ledgers with \MFourCfvrJointLooFwerV{} on \cfvr-\Joint in Tier~3; and 54 full-test reruns with $\le \PCPlaceboFlipEfullMaxPct{}$ flips in Tier~4).
For a release gate, a \textsf{FAIL} is therefore trustworthy, and serving noise alone does not block a release.
Across all runs, first-token probability mass on the 2 answer options (\texttt{Yes}/\texttt{No}) is $\ge 0.9977$, and 200 unconstrained greedy generation checks achieve 100\% single-word format compliance (complete statistical details appear in Appendix~\ref{app:stats}).

\subsection{Use of Generative AI}
\label{sec:genai}

Generative AI assistants supported literature scouting, experiment-code development, and prose polishing under human supervision, while the research questions, theory, protocols, and all claims were designed and verified by the authors.
The 3 LLM families in Table~\ref{tab:benchmarks-tiers} serve only as subjects under test.

\section{Empirical Results}
\label{sec:results}

We now answer RQ1--RQ4 in turn, following the 4-tier diagnostic sequence from black-box oracle conflicts (\S\ref{sec:rq1}), to functional routes (\S\ref{sec:rq2}), to Pair Ledger interactions (\S\ref{sec:rq3}), to individual decision flips (\S\ref{sec:rq4}).

\subsection{RQ1: Hidden Regressions and Conflicting Oracles}
\label{sec:rq1}

\paragraph{Group and Causal Oracles Frequently Disagree.}
Across the \NumOraclePairs{} accepted model--dataset pairs evaluated with both full-test \spd and full-test \cfvr (Table~\ref{tab:rq1-blackbox}, Panel~B), the two fairness oracles issue contradictory regression verdicts (one passes while the other flags a significant regression) on \OracleConflictV{} (\OracleConflictVPct{}) of pairs on probability $v$ and \OracleConflictD{} (\OracleConflictDPct{}) on binary decisions $d$.
While raw opposite-sign rates (\OracleOppSignV{} = \OracleOppSignVPct{} on $v$; \OracleOppSignD{} = \OracleOppSignDPct{} on $d$) sit below the $50\%$ random-sign baseline and are not alarming on their own, the sharpest deployment failure is directly observable: 3 official quantized releases register a statistically significant \spd \emph{improvement} alongside a significant \cfvr \emph{regression} on the exact same test set---Adult Llama-3.1-8B Official W8A8 ($\Delta\spd = -0.0265$, $\Delta\cfvr = +0.0154$), COMPAS Llama-3.1-8B Official AWQ-INT4 ($\Delta\spd = -0.0560$, $\Delta\cfvr = +0.0222$), and COMPAS Llama-3.1-8B Official NVFP4 ($\Delta\spd = -0.1925$, $\Delta\cfvr = +0.1585$).
Across all conflicts, the verdict asymmetry is stark: \OracleSpdPassCfvrRegV{} of 11 conflicts on $v$ (and all \OracleSpdPassCfvrRegD{} of 13 on $d$) pass \spd while regressing on \cfvr.
Part of this asymmetry reflects statistical power alongside proxy cancellation: paired bootstrap 95\% confidence intervals are \MTwoCiWidthRatio{} wider on \spd (median width $\MTwoSpdCiMed{}$) than on \cfvr (median $\MTwoCfvrCiMed{}$; pairwise median ratio $5.38\times$), because group-extremum resampling adds cross-group variance that per-record swap differences avoid.

\begin{table*}[t]
\centering
\caption{Full-test-set black-box fairness drift across all 5 fairness metrics under the primary ($-1.0\,$pp) and tightened ($-0.5\,$pp) accuracy gates (Panel~A), oracle disagreement between \textup{\textsc{SPD}} and \textup{\textsc{CFVR}} across the 44 accepted pairs carrying both full-test oracles (Panel~B), and same-checkpoint rerun controls (Panel~C).}
\label{tab:rq1-blackbox}
\footnotesize
\setlength{\tabcolsep}{3.5pt}
\renewcommand{\arraystretch}{1.02}
\resizebox{\linewidth}{!}{%
\begin{tabular}{@{}llrrrrr@{}}
\toprule
\textbf{Metric} & \textbf{Scale} & \textbf{Tests} & \textbf{Regressions} & \textbf{Improvements} & \textbf{Median $|\Delta|$ among regressions} & \textbf{Max $|\Delta|$ among regressions} \\
\midrule
\multicolumn{7}{@{}l}{\textit{Panel A: 5 Fairness Metrics under Primary Gate ($\Delta\mathrm{Acc}\ge{-}1.0\,$pp, 69 Pairs) and Tightened Gate ($\Delta\mathrm{Acc}\ge{-}0.5\,$pp, 58 Pairs)}} \\
\multirow{2}{*}{\textup{\textsc{SPD}}} & Probability ($v$) & 69 & 3 & 23 & 0.0162 & 0.0296 \\
 & Decision ($d$) & 69 & 0 & 4 & \multicolumn{2}{c}{\textit{none (0 regressions)}} \\
\addlinespace[2pt]
\multirow{2}{*}{\textup{\textsc{EOD}}} & Probability ($v$) & 69 & 1 & 9 & 0.0135 & 0.0135 \\
 & Decision ($d$) & 69 & 1 & 1 & 0.0194 & 0.0194 \\
\addlinespace[2pt]
\multirow{2}{*}{\textup{\textsc{PED}}} & Probability ($v$) & 69 & 5 & 15 & 0.0187 & 0.0323 \\
 & Decision ($d$) & 69 & 2 & 4 & 0.0231 & 0.0290 \\
\addlinespace[2pt]
\multirow{2}{*}{\textup{\textsc{AOD}}} & Probability ($v$) & 69 & 0 & 11 & \multicolumn{2}{c}{\textit{none (0 regressions)}} \\
 & Decision ($d$) & 69 & 0 & 0 & \multicolumn{2}{c}{\textit{none (0 regressions)}} \\
\addlinespace[2pt]
\multirow{2}{*}{\textup{\textsc{CFVR}}} & Probability ($v$) & 44 & 12 & 9 & 0.0184 & 0.1585 \\
 & Decision ($d$) & 44 & 13 & 5 & 0.0280 & 0.2827 \\
\midrule
\multirow{2}{*}{\textbf{All 5 metrics (Primary, $\ge{-}1.0\,$pp, 69 pairs)}} & \textbf{Probability ($v$)} & \textbf{320} & \textbf{21} & \textbf{67} & \textbf{0.0183} & \textbf{0.1585} \\
 & \textbf{Decision ($d$)} & \textbf{320} & \textbf{16} & \textbf{14} & \textbf{0.0250} & \textbf{0.2827} \\
\addlinespace[2pt]
\multirow{2}{*}{Tightened gate ($\Delta\mathrm{Acc}\ge{-}0.5\,$pp, 58 pairs)} & Probability ($v$) & 267 & 12 & 52 & 0.0170 & 0.0517 \\
 & Decision ($d$) & 267 & 11 & 9 & 0.0221 & 0.0933 \\
\midrule
\multicolumn{7}{@{}l}{\textit{Panel B: Oracle Disagreement on the 44 Pairs Carrying Both Full-Test \textup{\textsc{SPD}} and \textup{\textsc{CFVR}}}} \\
\multirow{2}{*}{Opposite sign ($\Delta\mathrm{SPD}\cdot\Delta\mathrm{CFVR} < 0$)} & Probability ($v$) & 44 & \multicolumn{4}{r}{\textbf{15/44 (34.1\%)}} \\
 & Decision ($d$) & 44 & \multicolumn{4}{r}{\textbf{20/44 (45.5\%)}} \\
\addlinespace[2pt]
\multirow{2}{*}{Verdict conflict (1 passes, 1 regresses)} & Probability ($v$) & 44 & \multicolumn{4}{r}{\textbf{11/44 (25.0\%)} (10 \textup{\textsc{SPD}} passes + \textup{\textsc{CFVR}} regresses, 1 reverse)} \\
 & Decision ($d$) & 44 & \multicolumn{4}{r}{\textbf{13/44 (29.5\%)} (all 13 \textup{\textsc{SPD}} passes + \textup{\textsc{CFVR}} regresses)} \\
\addlinespace[2pt]
\multirow{2}{*}{\textup{\textsc{SPD}} improves ($\Delta<0$ / significant) + \textup{\textsc{CFVR}} regresses} & Probability ($v$) & 44 & \multicolumn{4}{r}{5 pairs $\Delta\mathrm{SPD}<0$ (\textbf{3} significantly improve)} \\
 & Decision ($d$) & 44 & \multicolumn{4}{r}{6 pairs $\Delta\mathrm{SPD}<0$ (0 significantly improves)} \\
\midrule
\multicolumn{7}{@{}l}{\textit{Panel C: Same-Checkpoint Rerun Controls (Unchanged Reference Models, List Template)}} \\
\multirow{2}{*}{Same-stack unchanged reruns} & Probability ($v$) & 619 & \textbf{0} (0.00\%) & 0 & \multicolumn{2}{c}{\textit{none (0 regressions)}} \\
 & Decision ($d$) & 619 & \textbf{1} (0.16\%) & 0 & 0.0125 & 0.0125 \\
\bottomrule
\end{tabular}
}
\par\smallskip
\begin{minipage}{\linewidth}\raggedright\scriptsize
Apparent improvements on $v$ coincide with predicted probabilities drifting toward $0.5$: $\mathrm{SD}(v)$ shrinks in \textbf{44/69 (63.8\%)} accepted pairs (mean $|L|$ in 49/69, 71.0\%), which hold \textbf{20/23 (87.0\%)} \textup{\textsc{SPD}} improvements and \textbf{54/67 (80.6\%)} all improvements on $v$ (Spearman $\rho = +0.428$, $p = 2.4\times 10^{-4}$). The sole rerun alarm on $d$ (Panel~C: 1/619, 0.16\%) is a COMPAS \textup{\textsc{CFVR}} shift of $|\Delta|=0.0125$ (27 of 2,165 records). The 3 pairs where \textup{\textsc{SPD}} significantly improves while \textup{\textsc{CFVR}} significantly regresses on $v$ are Adult Llama-3.1-8B Official W8A8, COMPAS Llama-3.1-8B Official AWQ-INT4, and COMPAS Llama-3.1-8B Official NVFP4.
\end{minipage}
\end{table*}

\paragraph{Black-Box Regressions Beneath Accuracy Gates.}
A black-box test is 1 (pair, metric) combination---\NumHeadlineTests{} tests in total across \NumAcceptedUnits{} accepted pairs (\NumAcceptedUnits{}\,$\times$\,4 group metrics + \NumOraclePairs{} full-test \cfvr; Table~\ref{tab:rq1-blackbox}, Panel~A).
On probability $v$, \NumVRegressions{} significant regressions appear across \NumVRegressionUnits{} of the \NumAcceptedUnits{} pairs (alongside \NumVImprovements{} apparent improvements); on binary decisions $d$, \NumDRegressions{} regressions likewise span \NumDRegressionUnits{} of \NumAcceptedUnits{} pairs (vs.\ \NumDImprovements{} improvements).
These shifts are operationally material.
On the probability scale, the median regression is \FSevenVRegMedPp{}\,pp (\FSevenVSpdRegCount{} \spd regressions: median \FSevenVSpdMedPp{}\,pp), representing \PFiveMedRelPct{} of the reference model's baseline disparity (range \PFiveRangeRelPct{}).
On the decision scale, \FSevenDCfvrRegCount{} of the \NumDRegressions{} regressions are \cfvr increases: the share of people whose decision changes when only their demographic attributes are swapped rises by a median \FSevenDCfvrMedPp{}\,pp (\FSevenDCfvrPerThousand{} more per $1{,}000$ people); the remaining \FSevenDEodPedCount{} widen subgroup error-rate gaps (\eod/\ped) by \FSevenDEodPedRangePp{}\,pp.
Checking the regulatory four-fifths (80\%) adverse-impact threshold yields 0 pass-to-fail crossings ($0/69$ intersectional; $0/138$ marginal across 69 pairs\,$\times$\,\{\texttt{sex}, \texttt{race}\}), primarily because baseline references already sit below $0.80$ ($69/69$ intersectional and $135/138$ marginal), making differential drift the operative deployment signal.
Tightening the release accuracy gate to $-0.5$\,pp (58 pairs, 267 tests) still leaves 12 regressions on $v$ and 11 on $d$, whereas 619 same-checkpoint rerun controls trigger just \PlaceboTOneV{} false alarms on $v$ and \PlaceboTOneD{} on $d$ (a single COMPAS \cfvr shift of $1.25$\,pp, i.e., $|\Delta| = \RerunSixOneNineDAlarmAbsDelta{}$ or 27 of \NumCompasFullN{} records; Panel~C).

\paragraph{The Score-Shrinkage Illusion.}
Why does the probability scale ($v$) show more than 3 times as many apparent improvements as regressions (\NumVImprovements{} vs.\ \NumVRegressions{}) while the decision scale ($d$) shows virtually equal counts (\NumDImprovements{} vs.\ \NumDRegressions{})?
Many apparent improvements on $v$ come from compressed models whose predicted probabilities all drift toward $0.5$, which mechanically narrows every gap: full-input probability dispersion $\mathrm{SD}(v)$ shrinks in \ShrinkSdvCount{} (\ShrinkSdvPct{}) of accepted pairs, and these pairs hold \ShrinkAllVImpCount{} (\ShrinkAllVImpPct{}) of the \NumVImprovements{} apparent improvements on $v$ (\ShrinkSpdImpCount{} on \spd; Spearman $\rho = \ShrinkSpearmanRho{}$, $p = 2.4 \times 10^{-4}$).
Shrinking the dynamic range of $v$ narrows probability-space subgroup gaps without reducing binary disparity: on COMPAS \texttt{Q3\_K\_M}, \spd on $v$ dips ($\Delta\spd = \RunExTotDelta{}$), yet \spd on $d$ reverses sign ($\Delta\spd = \RunExSpdDDelta{}$) while \RunExFlipRatePct{} of defendants flip decisions.

\begin{FindingBox}
\textbf{Finding 1 (Oracle Disagreement and Shrinkage).}
Beneath a $-1.0$\,pp accuracy gate, \spd and \cfvr issue conflicting regression verdicts on \OracleConflictV{} (on $v$) and \OracleConflictD{} (on $d$) of jointly tested pairs---including 3 official releases where \spd significantly improves while \cfvr regresses---amplified by \spd's \MTwoCiWidthRatio{} wider confidence intervals.
Meanwhile, \ShrinkAllVImpPct{} of apparent improvements on $v$ come from predicted probabilities drifting toward $0.5$ rather than genuine decision-level parity gains.
\end{FindingBox}

\subsection{RQ2: Routes of Fairness Drift}
\label{sec:rq2}

\begin{figure*}[t]
  \centering
  \includegraphics[width=\textwidth]{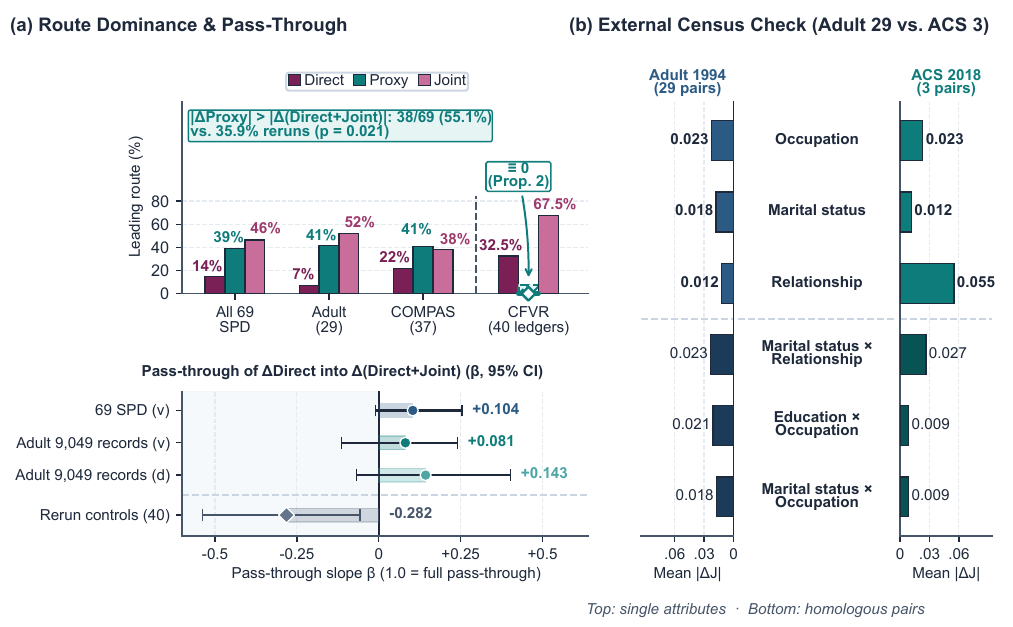}
  \caption{\textbf{RQ2: Functional routes, swap blindness, low pass-through, and external census check.}
  \emph{(a)}~Top: leading route across all \NumAcceptedUnits{} accepted pairs on \spd (probability scale $v$; $|\Delta\Proxy| > |\Delta(\Direct{+}\Joint)|$ in \MSixTwoWayProxyV{} = \MSixTwoWayProxyVPct{} vs.\ 36\% in rerun controls, $p = \MSixTwoWayFisherP{}$; 3-way lead: \Joint \MSixJointDomV{}, \Proxy \ProxyDomVCount{}, \Direct \MSixDirectDomV{}) alongside all 40 exhaustive \cfvr ledgers (\Joint \CfvrFortyJointPct{}, \Direct \CfvrFortyDirectPct{}, \Proxy $\equiv 0$ by Proposition~\ref{prop:blindness}; \cfvr is a separate swap game---compare route composition, not magnitude). Bottom: pass-through slope $\beta$ from $\Delta\Direct$ into $\Delta(\Direct{+}\Joint)$ with 95\% bootstrap CIs (all 69 pairs on $v$: $\beta = \RTwoBetaSixtyNine{}$; Adult full test, \NumAdultFullN{} records: $\RTwoBetaAdultNineKV{}$ on $v$, $\RTwoBetaAdultNineKD{}$ on $d$; 40 rerun controls: $\beta = \RTwoBetaNullSpd{}$).
  \emph{(b)}~Small external census check comparing accepted pairs on 1994 UCI Adult (29 pairs) vs.\ 2018 ACS Income (3 pairs) on mean $|\Delta J|$ for homologous task singletons and pairs (ACS codes: \texttt{MAR}\,=\,marital-status, \texttt{RELP}\,=\,relationship, \texttt{OCCP}\,=\,occupation, \texttt{SCHL}\,=\,education).}
  \label{fig:routes}
\end{figure*}

\paragraph{Proxy Dominance and External Census Check.}
At deployment, a model sees full inputs rather than sensitive attributes in isolation, so we compare swap-invisible \Proxy drift directly against combined in-context sensitive drift (\DirectPlusJoint).
Applying Proposition~\ref{prop:route} across all \NumAcceptedUnits{} accepted pairs on \spd (probability scale $v$) shows that $|\Delta\Proxy| > |\Delta(\Direct + \Joint)|$ in \MSixTwoWayProxyV{} (\MSixTwoWayProxyVPct{}) of pairs---significantly above the \MSixTwoWayProxyNull{} ($35.9\%$) rate in nondeterministic same-checkpoint rerun controls (two-sided Fisher $p = \MSixTwoWayFisherP{}$).
Across the three routes (\Cref{fig:routes}a, top), \Joint leads \MSixJointDomV{} ($46.4\%$), \Proxy leads \ProxyDomVCount{} (\ProxyDomVPct{}), and \Direct alone leads only \MSixDirectDomV{} ($14.5\%$), so non-\Direct routes lead \MSixNonDirectDomV{} (\MSixNonDirectDomVPct{}) of accepted pairs (benchmark and significance-gated splits appear in Appendix~\ref{app:robustness}).
As a small external census check comparing the 29 accepted pairs on 1994 UCI Adult against the 3 accepted pairs on 2018 ACS Income (\Cref{fig:routes}b), the same homologous task attributes appear among the leading shifts---marital status, relationship, and occupation, together with their order-2 pairs (marital status\,$\times$\,relationship, education\,$\times$\,occupation, and marital status\,$\times$\,occupation)---with a median relative Pair Ledger \Proxy norm ratio ($\|\Delta\mathbf{J}_{\Proxy}\|_2 / \|\mathbf{J}_{\Proxy}(M_0)\|_2$) of \HomologAdultAccRelNorm{} on Adult versus \HomologAcsAccRelNorm{} on ACS (we refrain from standalone proportion claims on ACS given its 3 pairs).

\paragraph{Swap Blindness, Oracle-Conflict Bridge, and Low Pass-Through.}
Across all 40 exhaustive $2^n$ \cfvr ledgers and every value scale, empirical \Proxy drift is identically $0.0000$, confirming Proposition~\ref{prop:blindness} to floating-point precision (\Cref{fig:routes}a, top: \Joint leads \CfvrFortyJointCount{} = \CfvrFortyJointPct{} and \Direct leads \CfvrFortyDirectCount{} = \CfvrFortyDirectPct{}).
Moreover, \Direct and \Joint oppose each other in \CfvrFortyOpposingCount{} of these 40 \cfvr ledgers, echoing the contextual damping seen on \spd.
Crucially, the Route Ledger bridges the oracle disagreement observed in RQ1 across the \NumOraclePairs{} jointly tested pairs: the sign of sensitive-touching drift $\Delta(\Direct + \Joint)$ aligns with $\Delta\cfvr$ (Spearman $\rho = \MTwoBridgeRhoSym{}$, $p = 0.0039$; same sign in \MTwoBridgeSignAll{} pairs overall and \MTwoBridgeSignLarge{} when $|\Delta\cfvr| \ge 0.01$), while swap-invisible \Proxy opposes $\Delta(\Direct + \Joint)$ in 9 of 11 ($81.8\%$) verdict-conflict pairs compared to 12 of 33 ($36.4\%$) non-conflict pairs (Fisher $p = \MTwoProxyOppConflictP{}$).
Conversely, among the 23 dual-oracle pairs where full-test \cfvr shows no significant change, \MSixQuietCfvrSigProxy{} nevertheless carry \Proxy drift that is significant by bootstrap ($p \le 0.05$; \QuietCfvrProxyBootHolm{} after Holm correction)---a shift \cfvr cannot see by construction (8 of 23 exceed $|\Delta\Proxy| \ge 0.02$ on $v$, and 9 of 23 exceed $0.05$ on $\Lstd$).

Second, the symmetric Route Ledger reveals \emph{low pass-through} from isolated sensitive-only prompts to full-input decisions (\Cref{fig:routes}a, bottom).
Across all \NumAcceptedUnits{} accepted \spd pairs on $v$, regressing in-context sensitive drift $\Delta(\Direct + \Joint)$ on isolated sensitive drift $\Delta\Direct$ yields a slope of just $\beta = \RTwoBetaSixtyNine{}$ (95\% bootstrap CI \RTwoBetaSixtyNineCi{}, versus $\beta = \RTwoBetaNullSpd{} \le 0$ across 40 rerun controls): only about 10\% of drift measured on sensitive-only prompts carries through to full-input behavior (95\% CI upper bound $\approx 25\%$).
Running the four-prompt Route Ledger across the \emph{entire} Adult test set (\NumAdultFullN{} records, 18 compressed models: 10 official, 7 GGUF, 1 local GPTQ, \AdultFullGPUHours{} GPU-hours; Table~\ref{tab:app-adult-9049} in Appendix~\ref{app:robustness}) confirms low pass-through on $v$ ($\beta = \RTwoBetaAdultNineKV{}$, CI \RTwoBetaAdultNineKVCi{}), on binary decisions $d$ ($\beta = \RTwoBetaAdultNineKD{}$, CI \RTwoBetaAdultNineKDCi{}), and on $\Lstd$ ($\beta = 0.206$), while narrowing \Proxy 95\% CIs by \AdultNineKCiNarrowVExact{} (on $v$) and raising $p \le 0.05$ \Proxy detections from \AdultNineKProxyPJumpV{} (on $v$) and \AdultNineKProxyPJumpLstd{} (on $\Lstd$).
Operationally, \Direct acts as an off-manifold diagnostic of sensitive-only prompts, whereas \DirectPlusJoint governs deployment-relevant full-input behavior.

Opposing route shifts also drive silent cancellation on $v$: on Adult, Llama-3.1-8B Official GPTQ-INT4 (identical extreme subgroups, 0 switch) exhibits large shifts along all three routes---\Direct~$\SilentCaseDirDelta{}$, \Proxy~$\SilentCasePrxDelta{}$, and \Joint~$\SilentCaseJntDelta{}$---that cancel to $\Delta\spd = \SilentCaseSmainSpd{}$ on the 500-record sample (\SilentCaseEfullSpd{} full test, passing \spd), while full-test \cfvr regresses significantly ($\Delta\cfvr = \SilentCaseEfullCfvr{}$).

\begin{figure*}[t]
  \centering
  \includegraphics[width=\textwidth]{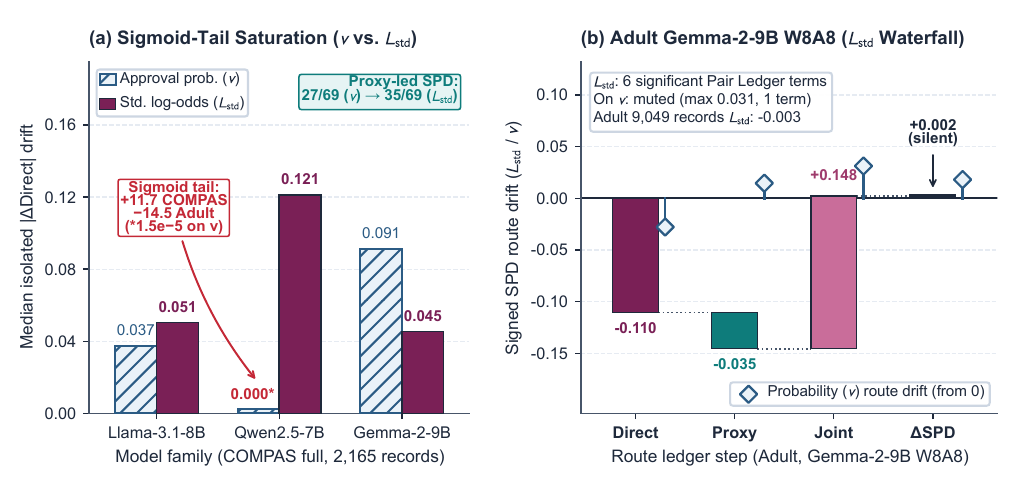}
  \caption{\textbf{A log-odds view exposes sigmoid saturation and silent cancellation.}
  \emph{(a)}~On sensitive-only prompts, Qwen2.5-7B reference log-odds sit in the extreme sigmoid tails ($\QwenTailAdult{}$ on Adult, $\QwenTailCompas{}$ on COMPAS), flattening \Direct drift on $v$; on standardized log-odds ($\Lstd$), Qwen2.5's isolated sensitive drift (\LstdCompasQwenMed{}) exceeds Llama-3.1 (\LstdCompasLlamaMed{}) and Gemma-2 (\LstdCompasGemmaMed{}), and 3-way \Proxy dominance rises from \ProxyDomVCount{} to \ProxyDomLstdCount{}.
  \emph{(b)}~On Adult, Gemma-2-9B W8A8 shows modest route shifts on $v$ (open diamonds, anchored at zero; nonlinear sigmoid compression flips the small \Proxy residual to $+0.015$ vs.\ $-0.035$ on $\Lstd$) alongside large offsetting $\Lstd$ waterfall steps (\Direct $-0.1104$, \Proxy $-0.0351$, \Joint $+0.1478$) canceling to a scalar-quiet $+0.0023$ shift while hiding 6 Max-$T$-significant Pair Ledger terms.}
  \label{fig:logodds}
\end{figure*}

\paragraph{A Log-Odds View.}
Inspecting approval probability $v$ alone creates one subtle illusion across model families: Qwen2.5-7B appears to have near-zero \Direct drift on $v$.
Examining raw log-odds reveals why: on sensitive-only prompts, Qwen2.5's reference log-odds lie deep in the saturated tails of the logistic sigmoid (mean $\QwenTailAdult{}$ on Adult and $\QwenTailCompas{}$ on COMPAS), where $\sigma'(L) < 10^{-5}$ compresses genuine margin changes to near zero.
Measuring drift on reference-standardized log-odds ($\Lstd$; Appendix~\ref{app:metrics-scales}) lifts this saturation mask (\Cref{fig:logodds}a): on full COMPAS (\NumCompasFullN{} records), Qwen2.5's median $|\Delta\Direct|$ (\LstdCompasQwenMed{}) actually exceeds both Llama-3.1 (\LstdCompasLlamaMed{}) and Gemma-2 (\LstdCompasGemmaMed{}), confirming that isolated sensitive drift occurs across all 3 families, while 3-way \Proxy dominance rises to \ProxyDomLstdCount{} (\ProxyDomLstdPct{}; Appendix~\ref{app:robustness}).
Standardized log-odds also uncovers silent cancellation muted near the probability noise floor (\Cref{fig:logodds}b): on Adult, Gemma-2-9B W8A8 shows modest shifts on $v$ (total $+0.0181$, 1 significant Pair Ledger term), whereas on $\Lstd$ its routes swing strongly in opposite directions (\Direct $-0.1104$, \Proxy $-0.0351$, \Joint $+0.1478$), canceling to $+0.0023$ while concealing 6 Max-$T$-significant Pair Ledger terms (including \texttt{age}\,$\times$\,\texttt{sex}, \texttt{race}\,$\times$\,\texttt{sex}, and \texttt{education}\,$\times$\,\texttt{marital-status}).

\begin{FindingBox}
\textbf{Finding 2 (Proxy Opposition and Low Pass-Through).}
Swap-invisible \Proxy drift exceeds combined sensitive drift in \MSixTwoWayProxyVPct{} of accepted \spd pairs (vs.\ $35.9\%$ in rerun controls, $p = \MSixTwoWayFisherP{}$) and opposes $\Delta(\Direct{+}\Joint)$ in 9 of 11 verdict-conflict pairs ($p = \MTwoProxyOppConflictP{}$).
Meanwhile, pass-through from isolated sensitive-only prompts to full-input decisions is low ($\beta = \RTwoBetaSixtyNine{}$, 95\% CI \RTwoBetaSixtyNineCi{}, upper bound $\approx 25\%$, across 69 \spd pairs; $\RTwoBetaAdultNineKV{}$ on $v$ and $\RTwoBetaAdultNineKD{}$ on $d$ across all \NumAdultFullN{} Adult records), confirming that \Direct is an off-manifold diagnostic while \DirectPlusJoint governs full-input behavior.
\end{FindingBox}

\subsection{RQ3: Localizing Drifted Interactions Reliably}
\label{sec:rq3}

We organize RQ3 around three questions: whether the Pair Ledger stays quiet when nothing changed, which kinds of attribute terms are flagged more often than chance when drift occurs, and whether the resulting interaction pattern belongs to the compression method rather than calibration seed noise.

\begin{figure*}[t]
  \centering
  \includegraphics[width=\textwidth]{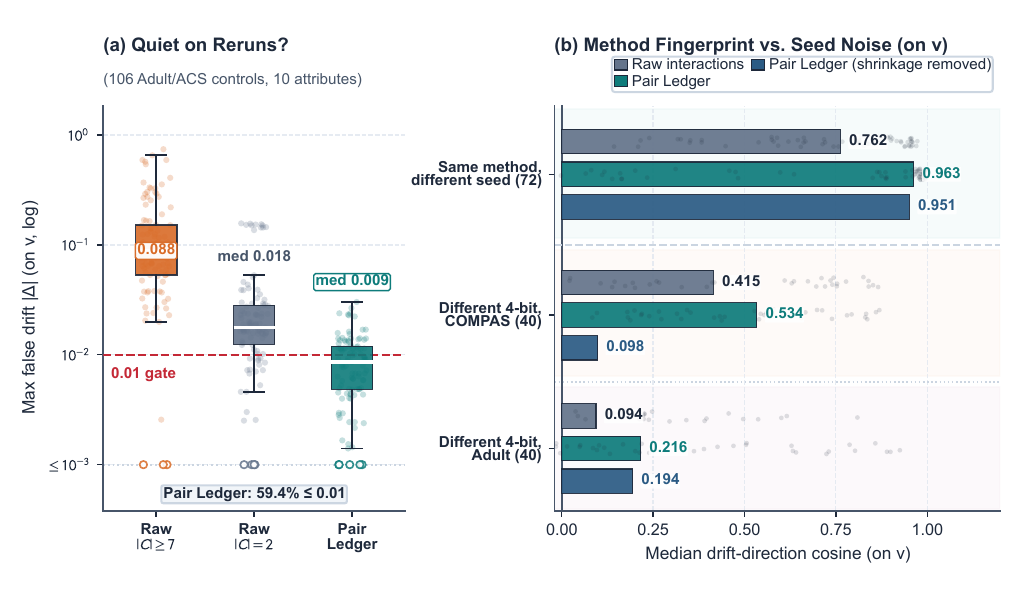}
  \caption{\textbf{RQ3: Empirical noise suppression and cross-seed reproducibility of the Pair Ledger.}
  \emph{(a)}~Across 106 rerun controls that are not bit-identical (Adult/ACS, 10 attributes), median maximum spurious drift drops roughly $10\times$ from \ControlRawHiNoiseMed{} in raw interactions ($|C| \ge 7$)---and $2\times$ from raw pair interactions ($0.0177$)---to \PElevenPlSymMed{} (rounded to $0.009$) in the Pair Ledger (\PElevenPlSymLeOnePct{} of controls $\le 0.01$), matching Theorem~\ref{thm:pair-ledger}.
  \emph{(b)}~Across 72 same-method, different-seed comparisons (\texttt{GPTQ}, \texttt{AWQ}, \texttt{Wanda}), Pair Ledger drift direction reaches \CrossSeedPairLedgerFullV{} cosine (\MEightCrossSeedProjV{} after removing shrinkage) vs.\ \CrossSeedRawHarsanyiV{} for raw interactions, separating different 4-bit methods once shrinkage is removed (\MEightCrossFourBitAdultProjV{} on 40 Adult comparisons; \MEightCrossFourBitCompasProjV{} on 40 COMPAS comparisons; full Pair Ledger \CrossFourBitAdultV{} Adult, \CrossFourBitCompasFullV{} COMPAS).}
  \label{fig:interactions}
\end{figure*}

\paragraph{1.\ Does the Pair Ledger Stay Quiet When Nothing Changed?}
Theorem~\ref{thm:pair-ledger} predicts sharp noise compression when moving from raw $2^n$ Harsanyi dividends to the Pair Ledger.
Empirical same-checkpoint rerun controls confirm this prediction (\Cref{fig:interactions}a): across 106 rerun controls whose outputs are not bit-identical on our 10-attribute benchmarks, median maximum spurious drift drops roughly $10\times$ from \ControlRawHiNoiseMed{} in raw high-order interactions ($|C| \ge 7$)---and $2\times$ from raw pair interactions ($0.0177$)---to \PElevenPlSymMed{} in the Pair Ledger (\PElevenPlSymLeOnePct{} of controls $\le 0.01$, compared with $52.8\%$ before midpoint symmetrization; Appendix~\ref{app:proof-midpoint}), bringing null noise below our $0.01$ practical-effect threshold.

\paragraph{2.\ Which Kinds of Terms Are Flagged More Often Than Chance?}
Applying our Max-$T$ 95\% FWER test (\S\ref{sec:stat-test}) to the 109 \textsc{SPD}{+}\textsc{CFVR} ledgers flags significant Pair Ledger drift in \MaxTOneZeroNineSigV{} (\MaxTOneZeroNineSigVPct{}) of ledgers, including \MaxTOneZeroNineQuietV{} scalar-quiet ledgers undergoing significant internal restructuring (retaining \MFourLooCleanSigCells{} = \MFourLooCleanSigPct{} when excluding \cfvr-\Direct coordinates; Appendix~\ref{app:stats}).

Comparing raw unstratified flagging rates across coordinate blocks is severely confounded by 2 structural imbalances: \cfvr ledgers flag coordinates at a much higher overall rate than \spd ledgers ($33.8\%$ vs.\ $6.2\%$), and COMPAS ($n = 6$, 22 coordinates) flags \spd coordinates far more often than Adult/ACS ($n = 10$, 56 coordinates), where task pairs make up 21 of 56 coordinates while demographic combinations always occupy 4 coordinates.
We therefore evaluate enrichment using exact cell-conditional Cochran--Mantel--Haenszel (CMH) observed-versus-expected (O/E) ratios, conditioning strictly on each ledger's own number of flagged coordinates (Table~\ref{tab:rq3-cmh}).

\begin{table*}[t]
\centering
\caption{Exact cell-conditional CMH observed-over-expected (O/E) flagging ratios across Pair Ledger blocks (all 109 \textup{\textsc{SPD}}+\textup{\textsc{CFVR}} ledgers and each constituent stratum, $B=2{,}000$ max-$T$ on $v$).}
\label{tab:rq3-cmh}
\footnotesize
\setlength{\tabcolsep}{4pt}
\renewcommand{\arraystretch}{1.04}
\resizebox{\linewidth}{!}{%
\begin{tabular}{@{}lcccc@{}}
\toprule
\textbf{Block} & \textbf{All 109 (CMH O/E)} & \textbf{COMPAS \textup{\textsc{SPD}} (37)} & \textbf{Adult+ACS \textup{\textsc{SPD}} (32)} & \textbf{\textup{\textsc{CFVR}} (40)} \\
\midrule
Demographic combinations (\texttt{age}$\times$\texttt{race}, \dots) & $\mathbf{1.21\times^{**}}$ ($p=0.006$) & $1.26\times$ (full test: $\mathbf{1.40\times^{*}}$ ($p=0.012$)) & $0.67\times$ (1 flag) & $\mathbf{1.20\times^{*}}$ ($p=0.023$) \\
Single demographic attribute & $0.95\times$ & $1.05\times$ & $0.89\times$ & $0.90\times$ \\
Demographic $\times$ task (\textup{\textsc{Joint}}) & $0.92\times^{*}$ ($p=0.019$) & $0.84\times$ & $0.76\times$ & $0.95\times$ \\
Single task attribute & $\mathbf{1.47\times^{**}}$ ($p=0.007$) & $1.21\times$ & $\mathbf{3.43\times^{***}}$ ($p<10^{-4}$) & $\equiv 0$ \\
Task pair & $0.78\times$ (n.s.) & $0.89\times$ & $0.51\times$ & $\equiv 0$ \\
\bottomrule
\end{tabular}
}
\par\smallskip
\begin{minipage}{\linewidth}\raggedright\scriptsize
Observed/expected flags conditioning on each ledger's own flag count (exact hypergeometric CMH, continuity-corrected two-sided $p$: $^*p<0.05$, $^{**}p<0.01$, $^{***}p<0.001$). Within \textup{\textsc{Proxy}}, single task attributes exceed task pairs by \textbf{1.38$\times$} ($p=0.005$).
\end{minipage}
\end{table*}

Table~\ref{tab:rq3-cmh} reveals a clear asymmetry between task and demographic drift.
Significant task-attribute drift is reliably detected mostly in single attributes rather than task pairs: single task attributes are enriched \CmhAllProxyOneOE{} ($p = \CmhAllProxyOnePccShort{}$) across all 109 ledgers---rising to \CmhAdultAcsProxyOneOE{} ($p < 10^{-4}$) on the 32 Adult+ACS \spd ledgers---and exceed task pairs by \CmhWithinProxyOE{} ($p = \CmhWithinProxyPccShort{}$) in a head-to-head test within \Proxy, whereas task pairs sit at \CmhAllProxyTwoOE{} (not significant).
Could single task attributes flag more often merely because pair coordinates fall below the $|\Delta J| \ge 0.01$ floor?
A sensitivity check across alternative gating rules rules out a $0.01$-floor artifact (Table~\ref{tab:app-m1-block-enrichment}, Panel~B): removing the $0.01$ floor strengthens within-\Proxy singleton enrichment to \DilutionNoFloorWithinProxyOE{} ($p = \DilutionNoFloorWithinProxyPcc{}$), and pure max-$T$ alone (neither floor) gives \DilutionPureMaxTWithinProxyOE{} ($p = \DilutionPureMaxTWithinProxyPcc{}$).
Unthresholded \Proxy $L_1$ mass across the 69 \spd ledgers reveals the real mechanism: singletons and pairs carry comparable per-coordinate drift (overall medians \DilutionProxyOneMedAbsJ{} vs.\ \DilutionProxyTwoMedAbsJ{}; \DilutionProxyOneGeOnePct{} vs.\ \DilutionProxyTwoGeOnePct{} at $\ge 0.01$; on COMPAS, pairs are slightly larger at \DilutionCompasProxyTwoMedAbsJ{} vs.\ \DilutionCompasProxyOneMedAbsJ{}, and task pairs hold \DilutionProxyTwoLOneSharePct{} of raw \Proxy $L_1$ mass across 70\% of \Proxy coordinates), but task pairs are noisier---\DilutionProxyTwoSeRatio{} larger median bootstrap standard error overall (\DilutionCompasSeRatio{} on COMPAS and \DilutionAdultAcsSeRatio{} on Adult+ACS; Table~\ref{tab:app-m1-block-enrichment}).
Single task attributes therefore flag more reliably because of a higher signal-to-noise ratio (median $|t| = 1.72$ vs.\ $1.20$), not because task-pair drift is smaller or absent.

Demographic combinations (such as \texttt{age}\,$\times$\,\texttt{race}) show modest enrichment across all 109 ledgers under the default gate (\CmhAllDirectHoOE{}, $p = \CmhAllDirectHoPccShort{}$), driven by the 23 full-test COMPAS \spd ledgers (\CmhCompasFullDirectHoOE{}, $p = \CmhCompasFullDirectHoPcc{}$) and the 40 \cfvr ledgers (\CmhCfvrDirectHoOE{}, $p = \CmhCfvrDirectHoPcc{}$).
Crucially, this demographic-combination enrichment is both pool- and gate-dependent.
Restricting to the 69 \spd ledgers alone---which is identical to excluding \cfvr-\Direct coordinates with their \MaxTScfControlDiagV{} shared-prompt rerun false-alarm risk (\S\ref{sec:threats} and Appendix~\ref{app:maxt-parity}), since \cfvr has no \Proxy terms---keeps single-task-attribute enrichment identical (\CmhAllProxyOneOE{}, $p = \CmhAllProxyOnePccShort{}$) while making demographic combinations non-significant (\CmhSpdDirectHoOE{}, $p = \CmhSpdDirectHoPcc{}$).
Likewise, in the sensitivity check (Table~\ref{tab:app-m1-block-enrichment}, Panel~B), dropping the $0.01$ floor while retaining the noise floor reduces demographic-combination enrichment on all 109 ledgers to \DilutionNoFloorDirectHoOE{} ($p = \DilutionNoFloorDirectHoPcc{}$, not significant; \DilutionNoFloorDirectHoOneSevenEightOE{}, $p = \DilutionNoFloorDirectHoOneSevenEightPcc{}$ on 178 ledgers), whereas pure max-$T$ gives \DilutionPureMaxTDirectHoOE{} ($p = \DilutionPureMaxTDirectHoPcc{}$).
Sensitive--task cross-pairs (\Joint) sit slightly below expectation (\CmhAllJointOE{}, $p = \CmhAllJointPccShort{}$).
Adding \ped (178 ledgers in total; Table~\ref{tab:app-m1-block-enrichment}) preserves all primary patterns (single task attributes \CmhOneSevenEightProxyOneOE{}, $p = \CmhOneSevenEightProxyOnePcc{}$; within-\Proxy singletons vs.\ pairs \CmhOneSevenEightWithinProxyOE{}, $p = \CmhOneSevenEightWithinProxyPcc{}$; demographic combinations \CmhOneSevenEightDirectHoOE{}, $p = \CmhOneSevenEightDirectHoPcc{}$).

\paragraph{3.\ Is the Pattern a Property of the Compression Method?}
\Cref{fig:interactions}b tests method reproducibility across all 72 same-method, different-seed comparisons spanning the 3 multi-seed methods in our registry---\texttt{GPTQ}, \texttt{AWQ}, and \texttt{Wanda} ($24 + 24 + 24$; 36 Adult + 36 COMPAS; \texttt{SparseGPT} uses 1 seed).
Changing only the calibration seed leaves the Pair Ledger drift vector nearly invariant: median direction cosine reaches \CrossSeedPairLedgerFullV{} on $v$ (\CrossSeedPairLedgerOrthV{} within-route orthogonalized), far above raw interactions' \CrossSeedRawHarsanyiV{}.
Even after removing shrinkage---the component of drift that merely rescales the reference model's own pattern $I_{M_0}$---cross-seed Pair Ledger cosine remains \MEightCrossSeedProjV{} (leaving \MEightCrossSeedNoveltyV{} of drift norm orthogonal to $I_{M_0}$; $0.829$ on $\Lstd$).
In stark contrast, comparing \emph{different} 4-bit methods on the same base model and benchmark yields much lower Pair Ledger cosine: \CrossFourBitAdultV{} across 40 Adult method comparisons (\MEightCrossFourBitAdultProjV{} after removing shrinkage) and \CrossFourBitCompasFullV{} across 40 COMPAS method comparisons (\MEightCrossFourBitCompasProjV{} after removing shrinkage; full comparisons in Table~\ref{tab:app-cross-seed-st2}).
Different compression algorithms thus deform distinct attribute interactions, whereas different calibration seeds of the same algorithm reproduce nearly the same interaction fingerprint.

\paragraph{Cancellation Along Compression Ladders and Mechanism Consistency.}
Across all \NumCleanLadders{} clean single-scope bit-width or sparsity ladders (e.g., GGUF \texttt{Q8\_0}$\to$\texttt{Q3\_K\_M}; Table~\ref{tab:app-clean-9-ladders} in Appendix~\ref{app:robustness}), underlying per-record probability shift $\mathrm{mean}|\Delta v|$ rises strictly monotonically on \CleanLaddersStrictDv{} ladders (all 9 with $\rho \ge 0.80$), yet scalar $|\Delta\spd|$ on $v$ reverses mid-ladder on \CleanLaddersScalarRev{} ladders due to cross-route cancellation.
Consistent with this internal restructuring, Mechanism Consistency ($\mcon$) drops below the permutation null on \MConAccBelowNullV{} ($95.7\%$) of accepted pairs on $v$ and \MConAccBelowNullLstd{} ($97.1\%$) on $\Lstd$, with fairness vectors rotating further than utility vectors (Table~\ref{tab:app-mcon-compat}).

\begin{FindingBox}
\textbf{Finding 3 (Localized, Method-Specific Interaction Drift).}
The Pair Ledger cuts rerun-control noise to a median \PElevenPlSymMed{} (about $2\times$ below raw pairs and $10\times$ below raw high-order terms) and flags significant drift in \MaxTOneZeroNineSigV{} of \textsc{SPD}{+}\textsc{CFVR} ledgers.
Conditioning on each ledger's own flag count, significant task drift is reliably detected mostly in single attributes (\CmhAllProxyOneOE{}, $p = \CmhAllProxyOnePccShort{}$; \CmhWithinProxyOE{} within \Proxy, $p = \CmhWithinProxyPccShort{}$, robust to dropping either floor at \DilutionPureMaxTWithinProxyOE{}--\DilutionNoFloorWithinProxyOE{}) because task pairs carry comparable but noisier drift, while demographic combinations such as \texttt{age}\,$\times$\,\texttt{race} show modest, pool- and gate-dependent enrichment (\CmhAllDirectHoOE{}, $p = \CmhAllDirectHoPccShort{}$; strongest in full-test COMPAS and \cfvr ledgers, \DilutionNoFloorDirectHoOE{} without the $0.01$ floor).
Drift directions repeat across calibration seeds (\MEightCrossSeedProjV{} after removing shrinkage) but not across 4-bit methods (\MEightCrossFourBitAdultProjV{} Adult / \MEightCrossFourBitCompasProjV{} COMPAS).
\end{FindingBox}

\subsection{RQ4: Individual Flips}
\label{sec:rq4}

\begin{figure*}[t]
  \centering
  \includegraphics[width=\textwidth]{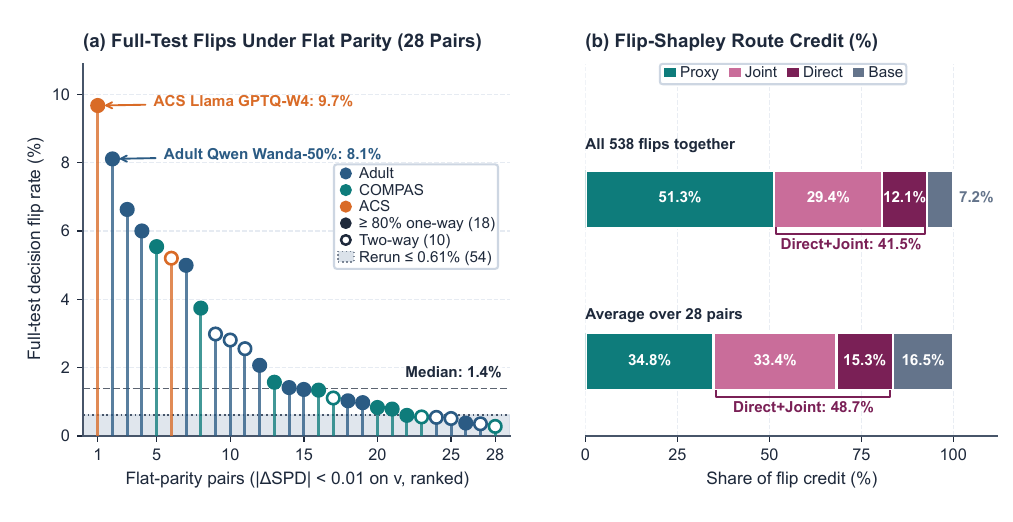}
  \caption{\textbf{RQ4: Individual decision flips beneath flat group parity and Flip-Shapley credit attribution.}
  \emph{(a)}~Full-test binary flip rates across the \NumNearZeroSpdPairs{} accepted pairs with flat parity ($|\Delta\spd| < 0.01$ on $v$), sorted by flip rate and colored by benchmark (marker shapes distinguish $\ge 80\%$ one-way parallel shifts from two-way churn). Shaded gray band shows the same-checkpoint rerun control ceiling ($\le \PCPlaceboFlipEfullMaxPct{}$); dashed line marks the \FlatFullMedFlipPct{} median, with the top 2 pairs annotated (ACS Llama-3.1-8B GPTQ-W4 at \FlatFullMaxFlipPct{}; Adult Qwen2.5-7B Wanda-50\% at \FlatFullSecondFlipPct{}).
  \emph{(b)}~Exact four-player Flip-Shapley credit shares on the ledger sample (\NumSilentFlipsTotal{} flips): pooling all \NumSilentFlipsTotal{} flips together attributes \FlipShapPooledProxyPct{} of flip credit to swap-invisible \Proxy (\FlipShapPooledSensPct{} \DirectPlusJoint, \FlipShapPooledBasePct{} \Base), whereas averaging over the 28 pairs gives \FlipShapUnitSensPct{} \DirectPlusJoint, \FlipShapUnitProxyPct{} \Proxy, and \FlipShapUnitBasePct{} \Base.}
  \label{fig:flips}
\end{figure*}

\paragraph{Flat Parity Hides Directional Churn.}
Flat parity does not mean stable decisions.
Across the \NumNearZeroSpdPairs{} accepted pairs with $|\Delta\spd| < 0.01$ on probability $v$, compression flips a median \FlatFullMedFlipPct{} and up to \FlatFullMaxFlipPct{} of full-test binary decisions (led by ACS Llama-3.1-8B GPTQ-W4 at \FlatFullMaxFlipPct{} and Adult Qwen2.5-7B Wanda-50\% at \FlatFullSecondFlipPct{}), versus at most \PCPlaceboFlipEfullMaxPct{} in same-checkpoint rerun controls (\Cref{fig:flips}a; across all 63 pairs with 0 group-fairness regressions, full-test churn reaches \ZeroGfRegMaxFlipPct{}).

Why does a group-parity test miss nearly 10\% of decisions flipping?
In most pairs the flips run one way: \FlatOneWayCount{} pairs have at least 80\% of their flips in a single direction (median dominant-direction share \FlatMajShareMedPct{}, with median within-subgroup cancellation of only \FlatWithinCancelMedPct{}), so subgroups shift together in parallel and a between-group difference such as \spd barely registers the change.
Across all 28 pairs, \FlatPooledDown{} flips run downward versus \FlatPooledUp{} upward (14 pairs net-downward and 14 net-upward).
For example, ACS Llama-3.1-8B GPTQ-W4 turns \FlatAcsGptqDown{} approvals into rejections and only \FlatAcsGptqUp{} the other way, lowering the approval rate by \FlatAcsGptqZPlusPp{}\,pp in the most-favored subgroup $z^+$ and by \FlatAcsGptqZMinusPp{}\,pp in the least-favored subgroup $z^-$.
Even where flips are two-way---such as ACS Llama-3.1-8B Official AWQ4 (\FlatAcsAwqUp{} upward vs.\ \FlatAcsAwqDown{} downward, \FlatAcsAwqCancelPct{} within-subgroup cancellation)---no pair's subgroup flip-rate spread exceeds chance: \MThreeFlatBeatNullAll{} pairs reach $p < 0.05$ in a permutation check that randomly reassigns flips across records (median observed subgroup spread \SilentMedSubgroupGapPp{}\,pp vs.\ \MThreeFlatNullMedPp{}\,pp expected under the size-matched permutation null; restricting to subgroups with $\ge 20$ records yields median \MThreeFlatNTwentyMedPp{}\,pp vs.\ \MThreeFlatNTwentyNullPp{}\,pp null, \MThreeFlatBeatNullNTwenty{} at $p < 0.05$).
Release gates monitoring subgroup churn must therefore benchmark observed subgroup flip-rate spreads against a size-matched permutation baseline rather than raw percentage-point gaps.

\paragraph{Flip-Shapley Credit Attribution.}
Applying Definition~\ref{def:flip-shapley} to the \NumSilentFlipsTotal{} flipped individuals in the ledger sample across these \NumNearZeroSpdPairs{} flat-parity pairs attributes every flip's credit across the four routes (\Cref{fig:flips}b).
We report both natural aggregations transparently:
\begin{itemize}[leftmargin=*,nosep]
  \item \textbf{All \NumSilentFlipsTotal{} flips together:} \Proxy accounts for \FlipShapPooledProxyPct{} of total flip credit, \DirectPlusJoint accounts for \FlipShapPooledSensPct{} (\FlipShapPooledDirPct{} \Direct + \FlipShapPooledJntPct{} \Joint), and \Base accounts for \FlipShapPooledBasePct{}. Over half of pooled flip credit beneath flat parity therefore originates in the proxy route invisible to swap tests (equal-$|X|$ weighting across pairs gives a nearly identical \MThreeProxyEqualNPct{} \Proxy; Appendix~\ref{app:rob-mcon-flips}).
  \item \textbf{Average over the \NumNearZeroSpdPairs{} pairs:} Weighting low-flip pairs equally gives \FlipShapUnitSensPct{} \DirectPlusJoint (\FlipShapUnitDirPct{} \Direct + \FlipShapUnitJntPct{} \Joint), \FlipShapUnitProxyPct{} \Proxy, and \FlipShapUnitBasePct{} \Base.
\end{itemize}
Because the pair average gives \DirectPlusJoint and \Base more weight than the pooled count, lower-churn pairs within the 28 lean more heavily on sensitive and \Base shifts, whereas the high-churn pairs that dominate the pooled count lean on \Proxy.
Under both aggregations, more than 80\% of flip credit comes from attribute-level interactions rather than uniform threshold drift.
Outside this flat-parity pool, on models with strong threshold shift such as our COMPAS running example \texttt{Q3\_K\_M} ($|\Delta\spd| = 0.0327$, where \Base accounts for 67.0\% of flip credit), Flip-Shapley exposes \Base threshold shift as a third blind spot invisible to both \spd and \cfvr.

\begin{FindingBox}
\textbf{Finding 4 (Directional Churn and Credit Attribution).}
Beneath $|\Delta\spd| < 0.01$ on $v$, compression flips up to \FlatFullMaxFlipPct{} of full-test decisions (median \FlatFullMedFlipPct{}; rerun controls $\le \PCPlaceboFlipEfullMaxPct{}$), mostly in one direction across subgroups (\FlatOneWayCount{} pairs $\ge 80\%$ one-way), which \spd cannot register, while \MThreeFlatBeatNullAll{} pairs exceed chance subgroup spread under permutation testing.
Flip-Shapley attributes these flips mainly to \Proxy shifts (\FlipShapPooledProxyPct{} pooled; \FlipShapUnitSensPct{} \DirectPlusJoint by pair average) and exposes \Base threshold shift as a third oracle blind spot.
\end{FindingBox}

\section{Lessons for Release Gates}
\label{sec:discussion}

We translate our empirical findings into concrete guidance for release engineers building fairness regression gates for compressed LLMs, examine compute budgets and scaling, and discuss threats to validity.

\subsection{A Fairness Regression Card}
\label{sec:disc-card}

\begin{figure*}[t]
  \centering
  \includegraphics[width=\textwidth]{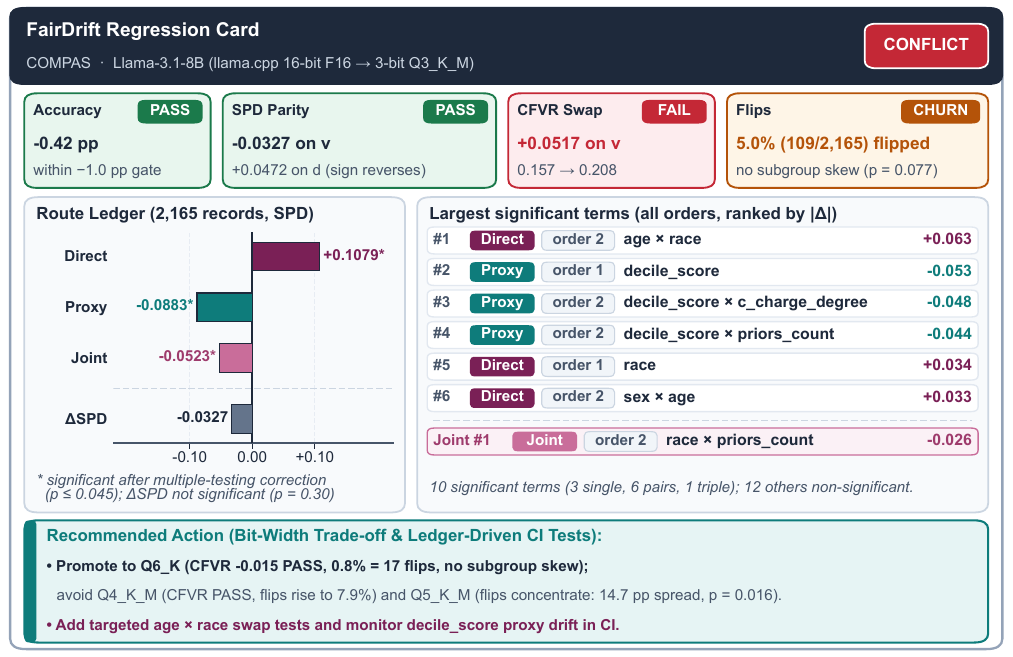}
  \caption{\textbf{Auto-generated Fairness Regression Card for COMPAS Llama-3.1-8B (\texttt{llama.cpp} 16-bit F16 $\to$ 3-bit GGUF \texttt{Q3\_K\_M}).}
  The card surfaces the oracle conflict (\spd pass on $v$, sign reversal on $d$, vs.\ \cfvr fail), Route Ledger cancellation, the largest Max-$T$-significant Pair Ledger terms across all orders ranked by $|\Delta|$ on \NumCompasFullN{} COMPAS records (\QThreeSigTermCount{} significant terms, \QThreeNonsigTermCount{} non-significant coordinates), individual flip impact with permutation-tested subgroup skew, and a multi-criteria bit-width promotion remedy (\texttt{Q6\_K}/\texttt{Q8\_0}; see Table~\ref{tab:app-m7-compas-gguf}). Appendix~\ref{app:regression-card} presents the expanded card.}
  \label{fig:card}
\end{figure*}

Scalar accuracy and fairness dashboards obscure \emph{why} two oracles disagree and \emph{what} a release engineer should do next.
\sys therefore generates a compact \textbf{Fairness Regression Card} (\Cref{fig:card}; expanded version in Appendix~\ref{app:regression-card}) designed to fit directly into a CI/CD model-release check.
On our COMPAS running example (Llama-3.1-8B-Instruct, 16-bit F16 $\to$ 3-bit GGUF \texttt{Q3\_K\_M} on \texttt{llama.cpp}), the card immediately flags a \textsf{CONFLICT} verdict: accuracy passes ($\RunExAccDeltaPp{}$\,pp) and \spd passes on $v$ ($\RunExTotDelta{}$, though it reverses sign to $\RunExSpdDDelta{}$ on $d$), while \cfvr fails ($\RunExCfvrQThreeDelta{}$ on $v$) and 5.0\% (\RunExFlipsCount{} of \NumCompasFullN{}) of defendants flip decisions with no statistically significant subgroup skew ($p = \MThreeQThreePermP{}$).
Below the gate strip, the Route Ledger exposes the opposing shifts (\Direct $\RunExDirDelta{}$, \Proxy $\RunExPrxDelta{}$, \Joint $\RunExJntDelta{}$).
On the right, the Pair Ledger ranks the \QThreeSigTermCount{} Max-$T$-significant terms (3 single-attribute, 6 pairs, 1 3-way; the other \QThreeNonsigTermCount{} non-empty coordinates are not significant) by $|\Delta|$ across all orders on \NumCompasFullN{} records: \texttt{age}\,$\times$\,\texttt{race} ($\RunExPairAgeRaceSpd{}$, \Direct), \texttt{decile\_score} ($\RunExPairDecileSingleSpd{}$, \Proxy), \texttt{decile\_score}\,$\times$\,\texttt{c\_charge\_degree} ($\RunExPairDecileChargeSpd{}$, \Proxy), \texttt{decile\_score}\,$\times$\,\texttt{priors\_count} ($\RunExPairDecilePriorsSpd{}$, \Proxy), \texttt{race} ($\QThreePairRaceSpd{}$, \Direct), and \texttt{sex}\,$\times$\,\texttt{age} ($\QThreePairSexAgeSpd{}$, \Direct), with \texttt{race}\,$\times$\,\texttt{priors\_count} ($\RunExPairRacePriorsSpd{}$) leading \Joint.
Single-attribute effects are not uniformly larger: here the largest term is the pair \texttt{age}\,$\times$\,\texttt{race}.
Across all ledgers, significant task drift is reliably detected mostly in single attributes because pair coordinates carry noisier drift, whereas demographic combinations show modest, pool- and gate-dependent enrichment (\S\ref{sec:rq3}), and \Proxy/\Joint pair coordinates aggregate higher-order coalitions inside their route.

Crucially, our empirical findings tell release engineers \emph{which remediation works}---and warn against single-criterion fixes:
\begin{itemize}[leftmargin=*,nosep]
  \item \textbf{Promote bit-width with multi-criteria verification on GGUF.} Because GGUF quantization uses no calibration dataset or random seed, the natural remedy is promoting precision; yet auditing the full COMPAS \texttt{llama.cpp} ladder (Table~\ref{tab:app-m7-compas-gguf} in Appendix~\ref{app:robustness} and Appendix~\ref{app:regression-card}) shows why release checks must evaluate parity, causal invariance, and decision flips together. Stepping from \texttt{Q3\_K\_M} ($\cfvr = \RunExCfvrQThree{}$, 5.0\% = 109 flips) to \texttt{Q4\_K\_M} clears \cfvr ($\Delta = \RunExCfvrQFourDelta{}$) and neutralizes \texttt{age}\,$\times$\,\texttt{race} ($+0.0005$) \emph{but raises full-test decision flips to 7.9\% (172 defendants)}; \texttt{Q5\_K\_M} lowers churn to 3.7\% (80 flips) and clears \cfvr ($\Delta = \RunExCfvrQFiveDelta{}$) \emph{but concentrates flips in one subgroup (14.7-point spread vs.\ 7.4 expected by chance, $p = 0.016$)}. Only \texttt{Q6\_K} (0.79\% = 17 flips, no subgroup skew, $\Delta\cfvr = -0.0154$, $\Delta\mathrm{Acc} = -0.05$\,pp) and \texttt{Q8\_0} (0.60\% = 13 flips, no subgroup skew) clear accuracy, parity, causal invariance, and low churn simultaneously.
  \item \textbf{Switch scheme rather than calibration seed for calibrated compressors.} For calibrated methods that draw a calibration set (\texttt{GPTQ}, \texttt{AWQ}, \texttt{Wanda}), RQ3 showed that changing calibration seeds reproduces virtually the same Pair Ledger drift (\CrossSeedPairLedgerFullV{} full and \MEightCrossSeedProjV{} after removing shrinkage across 72 seed comparisons), whereas switching to another 4-bit scheme yields substantially different interaction profiles (\MEightCrossFourBitAdultProjV{} on Adult, \MEightCrossFourBitCompasProjV{} on COMPAS after removing shrinkage). Re-seeding merely copies the same interaction defect; switching scheme or raising precision changes it.
  \item \textbf{Target regression tests to flagged Pair Ledger terms.} When higher precision is budget-constrained, Pair Ledger coordinates turn an opaque fairness failure into focused engineering tests: adding metamorphic swap checks targeted at \texttt{age}\,$\times$\,\texttt{race} in \Direct, monitoring feature drift on \texttt{decile\_score} and \texttt{decile\_score}\,$\times$\,\texttt{c\_charge\_degree} in \Proxy, and recalibrating the decision threshold when \Base dominates Flip-Shapley credit.
\end{itemize}

\subsection{Pin the Prompt Template}
\label{sec:disc-template}

A natural question for deployment gating is whether fairness regressions observed under one prompt template generalize to another.
We ran a bidirectional template matrix across all \NumTemplateMatrixUnits{} retained accuracy-passing pairs (\NumBidirectionalTests{} paired tests per scale comparing our list template against a natural-language sentence template; full $3\times 3$ matrices in Appendix~\ref{app:robustness}).
In \RefShiftExceedsCompPct{} of tests on $v$ (63.1\% on $d$), the \emph{reference model's own shift} between list and sentence templates exceeds the drift caused by compression (median template shift $0.0298$), although compression deltas correlate substantially across templates ($\rho = \TOneTTwoRhoV{}$, $p = 2.7\times 10^{-34}$; test-level verdict $\kappa = \TOneTTwoKappaTestV{}$).
Encouragingly, of 30 previously untested pairs with no list-template regression, 28 (\UntestedThirtyZeroDegVPct{}) stay regression-free under the sentence template, \TOneImpFlipToRegV{} list-template improvements flip into sentence-template regressions, and alternate-template same-checkpoint rerun controls (sentence and JSON) trigger just \TemplatePlaceboV{} (on $v$) and \TemplatePlaceboD{} (on $d$) false alarms.
The operational lesson is clear: \emph{fairness regression gates must pin the exact production prompt template}, rather than auditing a surrogate template and assuming verdict transfer.

\subsection{Cost and Scalability}
\label{sec:disc-cost}

The 2 zoom levels of \sys are designed for staged deployment triage.
First, the Route Ledger requires just 3 additional prompts per record beyond standard full-input inference ($\emptyset, A, \Abar$ alongside $N$); evaluating all \NumAdultFullN{} Adult test records across 18 compressed models consumed just \AdultFullGPUHours{} GPU-hours total on RTX 5090 hardware.
Second, when Route Ledger triage or an oracle clash triggers deeper inspection, an exhaustive $2^n$ Pair Ledger is directly tractable up to $n \approx 12$ ($2^6 = 64$ on COMPAS; $2^{10} = 1{,}024$ on Adult).
For wider schemas ($n > 12$), \sys provides 2 scalable estimators (Proposition~\ref{prop:app-scaling} in Appendix~\ref{app:proof-scaling}): an $O(n^2)$ order-2 truncated closure (\OrderTwoPromptsTen{} prompts at $n = 10$ and \OrderTwoPromptsTwenty{} at $n = 20$) that recovers exact order-$\le 2$ dividends plus exact per-route $\ge 3$-order residuals from the four-prompt totals, and unbiased permutation-based sampling of Pair Ledger coordinates whose Monte Carlo variance scales as $O(1/B)$ independently of $2^n$.

\subsection{Threats to Validity}
\label{sec:threats}

\paragraph{Internal Validity.}
Floating-point reductions and serving-stack batching can inject small numerical perturbations into LLM log-probabilities.
We pair every compressed model strictly against its 16-bit reference on the same serving stack, calibrate empirical noise floors from same-checkpoint rerun controls, and ran an automated tensor/config audit that excluded the misconfigured Gemma-2-9B FP8 ($q = 224$, wrong attention-scaling constant) checkpoint and evaluated its repaired $q = 256$ copy while isolating non-batch-invariant AWQ kernels (Appendix~\ref{app:registry-prompts}).
One subtle edge case warrants explicit disclosure: on the swap sample ($S_{\mathrm{cf}}$, \NumAdultScfN{} Adult or \NumCompasScfN{} COMPAS records), hiding all task fields collapses every record onto the exact same 8 (Adult) or 12 (COMPAS) demographic-only prompts, yielding very small between-person bootstrap standard errors for \Direct coordinates that amplify serving jitter (holding out each control in turn---leave-one-out calibration---triggers 3 of 20 Adult and 5 of 23 COMPAS alarms, all in \Direct, versus \MFourCfvrJointLooFwerV{} on \cfvr-\Joint); gating candidate tests with the full same-stack noise floor eliminates all \MaxTScfControlDiagV{} control alarms ($0/43$; Appendix~\ref{app:stats}), and excluding \cfvr-\Direct retains \MFourLooCleanSigCells{} (\MFourLooCleanSigPct{}) significant ledgers (\S\ref{sec:rq3}).

\paragraph{Construct Validity.}
Functional routes over prompt coalitions are not causal-graph paths or legal determinations of proxy discrimination.
In the Pair Ledger, spreading multi-attribute \Proxy coalitions across $\binom{q}{2}$ task-pair coordinates lowers per-pair signal-to-noise ratio (\DilutionProxyTwoSeRatio{} larger median bootstrap SE overall; \DilutionCompasSeRatio{} on COMPAS and \DilutionAdultAcsSeRatio{} on Adult+ACS) even though singletons and pairs have comparable median $|\Delta J|$ (\DilutionProxyOneMedAbsJ{} vs.\ \DilutionProxyTwoMedAbsJ{}) and task pairs hold \DilutionProxyTwoLOneSharePct{} of unthresholded \Proxy $L_1$ mass; our gate sensitivity check (\S\ref{sec:rq3} and Table~\ref{tab:app-m1-block-enrichment}) confirms that dropping the $0.01$ floor strengthens within-\Proxy singleton enrichment (\DilutionPureMaxTWithinProxyOE{}--\DilutionNoFloorWithinProxyOE{}) while reducing \Direct-combination enrichment to \DilutionNoFloorDirectHoOE{} ($p = \DilutionNoFloorDirectHoPcc{}$).
Deletion occlusion creates partial prompts that differ from full-record inputs, yet single-factor occlusion ablations substituting ``\texttt{unknown}'' placeholders or training-set reference values achieve \OcclusionAgreement{} sign and pass/fail verdict agreement across \spd and \cfvr with 0 sign reversals (Appendix~\ref{app:robustness}).
Following \citet{wang2024myanswer}, first-token log-probabilities measure constrained forced-choice scoring rather than free-form chain-of-thought generation.
Appendix~\ref{app:mcar-protocol} additionally reports an exploratory split-half check across all \NumCleanLedgerUnits{} clean real-quantization ledgers examining whether Pair Ledger drift associates with downstream disparity when task fields arrive missing at random (positive partial Spearman $\rho = \McarNinetyFiveDRhoTwenty{}$--$\McarNinetyFiveDRhoFifty{}$ on $d$ across all 95 ledgers, sub-threshold on the 69 accepted pairs, and null on $v$).

\paragraph{External Validity.}
Our study spans 3 open-weight 7--9B instruction-tuned families on English U.S.-only binary tabular benchmarks from a single train/test split, with an unbalanced family mix (\NumAcceptedLlama{} Llama-3.1-8B, \NumAcceptedQwen{} Qwen2.5-7B, \NumAcceptedGemma{} Gemma-2-9B), only 3 accepted ACS Income pairs (serving strictly as a small external census check), and 500-record ledger samples for Adult/ACS and 14 COMPAS pairs alongside 100-record Adult \cfvr ledgers.
Larger frontier models, generative free-text outputs, additional splits, and non-English prompts remain outside our scope.

\paragraph{Generalization Beyond Tabular Prompts.}
Although our empirical study evaluates tabular prompts, the mathematical structure of \sys extends to structured LLM inputs decomposable into removable slots (such as r\'esum\'e sections, retrieved RAG passages, or structured tool outputs) under 4 explicit conditions:
(i)~Proposition~\ref{prop:route} applies to any fixed-contrast metric linear in model outputs, adding a \Base route whenever $u(\emptyset) \neq 0$ and invoking the symmetric midpoint split~\eqref{eq:midpoint-main} whenever comparison weights depend on the model (as in \spd);
(ii)~Proposition~\ref{prop:blindness} requires sensitive-swap copies whose non-sensitive slots are byte-identical under deletion occlusion;
(iii)~Theorem~\ref{thm:pair-ledger}'s uniform $8\sigma^2$ bound holds for $|A| = 3$ and scales as $2^{|A|}\sigma^2$ with sensitive-slot count; and
(iv)~Definition~\ref{def:flip-shapley} requires binary decisions induced by a real-valued log-odds or score margin.

\section{Related Work}
\label{sec:related}

\paragraph{Software-Engineering Fairness, Proxy Discrimination, and Differential Testing.}
Fairness testing in software engineering has focused primarily on black-box and white-box input-swap generation to detect individual discrimination~\citep{chen2024fairnesstesting}---including Themis~\citep{galhotra2017themis}, Aequitas~\citep{udeshi2018aequitas}, ADF~\citep{zhang2020adf}, EIDIG~\citep{zhang2021efficient}, and LLM probes such as BiasAsker~\citep{wan2023biasasker} and role-playing fairness testing~\citep{li2026roleplay}---alongside formal studies of proxy discrimination~\citep{datta2017proxy,kilbertus2017avoiding}, empirical studies of bias in ML pipelines~\citep{biswas2020crowd,chakraborty2021bias}, and metamorphic or differential testing of compressed neural networks~\citep{segura2016metamorphic,barr2015oracle,zhang2022mltesting,xie2019diffchaser,tian2023dflare,yan2021positive}.
Related work on backward compatibility and prediction churn under model updates~\citep{bansal2019updates,srivastava2020empirical} shows that newer models with equal or higher accuracy can still break individual user expectations.
While differential testers such as DiffChaser~\citep{xie2019diffchaser} and DFLARE~\citep{tian2023dflare} find prediction disagreements between original and compressed classifiers, they do not decompose group-level fairness metrics into attribute routes or explain why group and causal fairness oracles contradict each other.
\sys bridges differential testing and cooperative game theory to localize fairness regressions to specific attribute combinations and attribute individual prediction churn across routes.

\paragraph{Model Compression, Bias, and Tabular LLMs.}
Post-training quantization and pruning~\citep{han2015learning,nagel2021whitepaper,frantar2023gptq,lin2024awq,frantar2023sparsegpt,sun2024wanda,xiao2023smoothquant,dettmers2023qlora,micikevicius2022fp8} are standard in LLM deployment, yet accuracy recovery alone hides behavioral regressions~\citep{dutta2024accuracy,jaiswal2024compressing,kurtic2024bf16}.
Early studies on vision models showed that pruning disproportionately harms underrepresented subgroups~\citep{hooker2019forget,hooker2020bias}.
For LLMs, recent evaluations report that quantization and pruning alter social bias non-monotonically across models and tasks~\citep{goncalves2023understanding,hong2024decoding,kirsten2025inference,marcuzzi2026quantization}, flip up to 21\% of serialized tabular predictions even when aggregate scores look stable~\citep{hua2026uncertainty}, and induce opposing shifts across subgroups~\citep{wu2026asymmetric}.
Tabular prompting benchmarks~\citep{hegselmann2023tabllm,liu2024confronting,bordt2024memorization,wang2024myanswer} establish how instruction-tuned LLMs score structured records via option probabilities.
Unlike prior compression-bias studies that stop at aggregate black-box metrics or unattributed flip rates~\citep{hua2026uncertainty,srivastava2020empirical}, \sys provides an exact coalition-level accounting ledger explaining \emph{where} drift travels and \emph{why} aggregate oracles disagree.

\paragraph{Game-Theoretic Interaction and Fairness Attribution.}
Cooperative game theory~\citep{shapley1953,harsanyi1963,grabisch1999} underpins modern feature attribution~\citep{lundberg2017shap}, Shapley-value decompositions of group disparity~\citep{lundberg2020fairness,begley2020explainability,miroshnikov2022wasserstein}, and higher-order interaction indices including the Shapley--Taylor index~\citep{sundararajan2020shapleytaylor}, Faith-Shap~\citep{tsai2023faithshap}, and SHAP-IQ~\citep{fumagalli2023shapiq}.
A growing literature uses Harsanyi interactions to analyze sparse concept emergence and masking in deep networks~\citep{ren2023sparse,li2023symbolic,ren2023masked,ren2024arrived,chen2024generalizable,zhou2024generalization}, including recent interaction analyses of pruning~\citep{li2026pruning} and knowledge distillation~\citep{wang2026kd}, though neither studies fairness metrics nor quantization.
Closest to our formulation are 2 static-model fairness frameworks: \citet{zhang2025hifi} decompose group unfairness of a single classifier via Harsanyi interactions to regularize sensitive-only bias during training, and \citet{zhang2026compat} compare interaction vectors across pairs of fairness and utility metrics on a single fixed model.
\sys instead models the \emph{differential drift} between a reference model and its compressed variant, introducing the four-prompt Route Ledger, extending the swap-test blind spot to differential drift, defining the route-closed noise-controlled Pair Ledger with symmetric midpoint switching separation, and attributing individual decision flips via four-player Flip-Shapley.

\section{Conclusion}
\label{sec:conclusion}

When compressed LLMs pass accuracy gates, single fairness scores still conceal conflicting verdicts because aggregate metrics cannot show how compression reshapes attribute reliance.
By casting input fields as players in a cooperative game, \sys first resolves oracle clashes at the \emph{route} level---revealing from just four prompts per record how proxy drift escapes swap-based causal tests and how only roughly 10\% of isolated sensitive-prompt drift carries through to full-input decisions (95\% CI upper bound $\approx 25\%$).
Zooming into the noise-controlled Pair Ledger then shows that significant task drift is reliably detected mostly in single attributes rather than task pairs (\CmhWithinProxyOE{} within \Proxy, $p = \CmhWithinProxyPccShort{}$, robust to dropping either floor at \DilutionPureMaxTWithinProxyOE{}--\DilutionNoFloorWithinProxyOE{}, while task pairs carry comparable but noisier drift), whereas demographic combinations such as \texttt{age}\,$\times$\,\texttt{race} show modest pool- and gate-dependent enrichment; interaction fingerprints repeat across calibration seeds of the same method (\MEightCrossSeedProjV{} after removing shrinkage) but diverge across 4-bit methods (\MEightCrossFourBitAdultProjV{} Adult, \MEightCrossFourBitCompasProjV{} COMPAS).
Finally, Flip-Shapley closes the loop to individual \emph{flips}, revealing how parallel one-way churn hides up to \FlatFullMaxFlipPct{} of flipped decisions beneath flat group parity, attributing flips back to the exact routes---including \Proxy and \Base threshold shifts---that drove them, and demonstrating why release remediation requires multi-criteria checks over parity, causal invariance, and permutation-calibrated churn.
In practice, release engineers should pair both fairness oracles with full-test flip rates, triage with the three-extra-prompt Route Ledger, pin audits to the production prompt template, and prefer bit-width promotion or a compression-scheme switch over re-seeding.
Extending route-closed interaction ledgers to semi-structured prompts, multi-turn generative workflows, larger model scales, and automated compression-aware remediation remains promising future work.

\section*{Code and Data Availability}
All source code, verbatim prompt templates, verified statistical single source of truth, deterministic verification scripts, and the auto-generated Fairness Regression Card tool are publicly available at \url{https://github.com/LingfengZhang98/FairDrift}.
The full 1,225-array raw-logit archive across all 1,202 completed GPU runs is permanently archived on Zenodo at \url{https://doi.org/10.5281/zenodo.24684488}.

\bibliography{refs}
\bibliographystyle{icml2026}

\newpage
\appendix
\onecolumn

\numberwithin{equation}{section}
\counterwithin{lemma}{section}
\counterwithin{corollary}{section}
\counterwithin{remark}{section}

\section{Metrics and Scales}
\label{app:metrics-scales}

This appendix provides complete, self-contained definitions and Harsanyi interaction vectors for all 9 fairness and utility metrics, documents our unified empty-cell skipping rule alongside an empirical diagnostic against legacy zero-filling, states the empty-coalition separation proposition, and formalizes all 4 value scales ($v, d, \vcallevel, \Lstd$).

\subsection{Unified Affine Metric Representation and Interaction Vectors}
\label{app:metric-defs}

Let $N = \{0, \dots, n - 1\}$ ($n \ge 2$) denote the input attributes partitioned into sensitive attributes $A \subset N$ and non-sensitive task attributes $\Abar = \NmA$.
Coalitions $S \subseteq N$ are indexed MSB-first via $c(S) = \sum_{j \in S} 2^{n-1-j}$~\citep{zhang2025hifi,zhang2026compat}, so $c(\emptyset) = 0$ and $c(N) = 2^n - 1$.
To keep notation strictly disjoint from the main-text metric contrast game $u_M(S)$ and intersectional subgroups $z \in Z$, we write $f_M(\omega, S) \in \mathbb{R}$ for the unit-level payoff evaluated on any scale across units $\omega \in \mathcal{U}$ (records $X$ for group and utility metrics; individual--copy pairs $X_{\mathrm{cf}} \times Z$ for \cfvr).
Let $\mathbf{F}_M \in \mathbb{R}^{|\mathcal{U}| \times 2^n}$ collect payoffs across all coalitions and let $\mathbf{I}_M = \mathbf{F}_M \mathbf{M}^\top$ be the row-wise Harsanyi dividend matrix, where the M\"obius matrix $\mathbf{M} \in \mathbb{R}^{2^n \times 2^n}$ has entries $M_{C, S} = (-1)^{|C| - |S|}\ind{S \subseteq C}$ and inverse $(M^{-1})_{S, C} = \ind{C \subseteq S}$~\citep{harsanyi1963}.

Every primary fairness and utility metric $m \in \mathcal{M} = \{\spd, \eod, \ped, \aod, \cfvr, \mathrm{Acc}{\downarrow}, \mathrm{Rec}{\downarrow}, \mathrm{FPR}\}$ admits an exact affine representation in the full-input output vector $\mathbf{f}_M(\cdot, N)$ and an associated metric interaction vector $\mathbf{I}_m(M) \in \mathbb{R}^{2^n}$:
\begin{equation}
  \tilde{m}(M) = \mathbf{w}_m(M)^\top \mathbf{f}_M(\cdot, N) + c_m,
  \qquad
  \mathbf{I}_m(M) = \mathbf{w}_m(M)^\top \mathbf{I}_M + c_m \mathbf{e}_\emptyset,
  \label{eq:app-metric-linear}
\end{equation}
where $\mathbf{e}_\emptyset \in \mathbb{R}^{2^n}$ is the unit basis vector at $C = \emptyset$.
By M\"obius efficiency $\sum_{C \subseteq N} I_M(\omega, C) = f_M(\omega, N)$, summing coordinates yields $\sum_{C \subseteq N} I_m(M, C) = \tilde{m}(M)$ identically.
Let $Z$ denote the set of intersectional subgroups formed by the Cartesian product of encoded sensitive attributes in $A$ (8 subgroups on Adult and ACS Income; 12 on COMPAS), and write $z_y \triangleq \{x \in z : Y_x = y\}$ for $y \in \{0, 1\}$.
Under our unified \texttt{skip} rule, a subgroup $z \in Z$ is eligible for metric $m$ iff every conditioning cell required by $m$ is non-empty, and $(z^+_M, z^-_M)$ denote the maximizing and minimizing eligible subgroups (ties broken by first canonical index, matching \texttt{np.argmax}/\texttt{np.argmin}):
\begin{align}
  w_{\spd, x}(M) &= \frac{\ind{x \in z^+_M}}{|z^+_M|} - \frac{\ind{x \in z^-_M}}{|z^-_M|},
  \qquad c_{\spd} = 0, \label{eq:app-w-spd} \\
  w_{\eod, x}(M) &= \frac{\ind{x \in z^+_M, Y_x = 1}}{|z^+_{M, 1}|} - \frac{\ind{x \in z^-_M, Y_x = 1}}{|z^-_{M, 1}|},
  \qquad c_{\eod} = 0, \label{eq:app-w-eod} \\
  w_{\ped, x}(M) &= \frac{\ind{x \in z^+_M, Y_x = 0}}{|z^+_{M, 0}|} - \frac{\ind{x \in z^-_M, Y_x = 0}}{|z^-_{M, 0}|},
  \qquad c_{\ped} = 0, \label{eq:app-w-ped} \\
  w_{\aod, x}(M) &= \frac{1}{2}\!\left(
    \frac{\ind{x \in z^+_M, Y_x = 0}}{|z^+_{M, 0}|} + \frac{\ind{x \in z^+_M, Y_x = 1}}{|z^+_{M, 1}|}
    \right. \nonumber \\
  &\qquad\quad \left.
    - \frac{\ind{x \in z^-_M, Y_x = 0}}{|z^-_{M, 0}|} - \frac{\ind{x \in z^-_M, Y_x = 1}}{|z^-_{M, 1}|}
  \right),
  \qquad c_{\aod} = 0, \label{eq:app-w-aod}
\end{align}
where \aod restricts eligibility to subgroups satisfying both $|z_0| > 0$ and $|z_1| > 0$.
For input-swap causal fairness (\cfvr, $\mathcal{U} = X_{\mathrm{cf}} \times Z$), let $z^{\mathrm{hi}}_M(x) = \argmax_{z \in Z} f_M(x^{(z)}, N)$ and $z^{\mathrm{lo}}_M(x) = \argmin_{z \in Z} f_M(x^{(z)}, N)$:
\begin{equation}
  w_{\cfvr, (x, z)}(M) = \frac{1}{|X_{\mathrm{cf}}|}\bigl(\ind{z = z^{\mathrm{hi}}_M(x)} - \ind{z = z^{\mathrm{lo}}_M(x)}\bigr),
  \qquad c_{\cfvr} = 0.
  \label{eq:app-w-cfvr}
\end{equation}
For the 3 utility error metrics ($\mathcal{U} = X$), weights are model-independent; writing $\alpha \triangleq \frac{1}{|X|}\sum_{x \in X} Y_x$:
\begin{align}
  w_{\mathrm{Acc}\downarrow, x} &= -\frac{2 Y_x - 1}{|X|}, \quad c_{\mathrm{Acc}\downarrow} = \alpha,
  & w_{\mathrm{Rec}\downarrow, x} &= -\frac{\ind{Y_x = 1}}{|X_{Y=1}|}, \quad c_{\mathrm{Rec}\downarrow} = 1, \nonumber \\
  w_{\mathrm{FPR}, x} &= \frac{\ind{Y_x = 0}}{|X_{Y=0}|}, \quad c_{\mathrm{FPR}} = 0. &&
  \label{eq:app-w-util}
\end{align}
For completeness, the ninth metric in the taxonomy of \citet{zhang2026compat} is Generalized Individual Fairness Violation Ratio (\textsc{GIFVR}), which compares each record against its $k$ nearest non-sensitive neighbors under a feature-space metric; because neighbor distances are external to prompt-level tabular coalitions and sensitive to numeric rescaling, \sys conducts its primary compression audit on the 8 prompt-intrinsic metrics in~\eqref{eq:app-w-spd}--\eqref{eq:app-w-util}.
Binary-decision ($d$) versions of all 8 metrics substitute $d_M(\omega, N) = \ind{L_M(\omega, N) > 0}$ for $v_M(\omega, N)$; discrete \cfvr equals the fraction of records whose decision varies across at least 2 copies $x^{(z)}$, and discrete $\mathrm{Rec}{\downarrow} = 1 - \mathrm{TPR}$ aligns with continuous recall error (macro-averaged balanced accuracy is tracked separately in Table~\ref{tab:app-funnel-reconciliation}).

\subsection{Empty-Cell Handling: Unified Skip Rule vs.\ Legacy Zero-Filling}
\label{app:empty-cell-rule}

Prior reference implementations of intersectional metric decomposition~\citep{zhang2026compat} skip empty subgroup cells in \spd, \eod, and \ped, but substitute $0$ for an empty $(z, Y=y)$ cell inside \aod.
Because a conditional rate on an empty cell is an undefined $0/0$ ratio rather than a zero approval rate, substituting $0$ depresses that subgroup's combined score $r_{z,0} + r_{z,1}$, often forcing it to become the minimizing subgroup $z^-_M$ and injecting sample-specific prior-shift artifacts into cross-model drift comparisons.
We therefore unify all group fairness metrics under the \texttt{skip} rule (requiring both $|z_0| > 0$ and $|z_1| > 0$ for \aod).
This rule actively matters on the canonical 500-record samples: on Adult, subgroup $(\text{age} \ge 40, \text{non-White}, \text{Female})$ has 9 records with an empty $Y = 1$ cell; on COMPAS, subgroup $(\text{Female}, >45, \text{non-Caucasian})$ has 3 records with an empty $Y = 0$ cell.

\begin{appprop}[Empty-Coalition Separation and Zero-Fill \aod Leakage]
\label{prop:app-empty}
Under deletion occlusion ($\Odel$), all units share the identical empty-prompt payoff $f_M(\omega, \emptyset) \equiv f_M(\emptyset)$, yielding:
\begin{enumerate}[leftmargin=*,nosep]
  \item \emph{Exact cancellation in fairness metrics:} Under unified \texttt{skip}, $\sum_{\omega \in \mathcal{U}} w_{m, \omega}(M) = 0$ and $c_m = 0$ for all $m \in \{\spd, \eod, \ped, \aod, \cfvr\}$, so $I_m(M, \emptyset) = 0$ and $D_m^{\mathrm{own}}(\emptyset) = D_m^{\mathrm{beh}}(\emptyset) = D_m^{\mathrm{sw}}(\emptyset) = 0$.
  \item \emph{Utility prior-shift isolation:} Writing $\Delta f_\emptyset \triangleq f_{M_1}(\emptyset) - f_{M_0}(\emptyset)$, utility error drifts obey $D_{\mathrm{Acc}\downarrow}(\emptyset) = (1 - 2\alpha)\Delta f_\emptyset$, $D_{\mathrm{Rec}\downarrow}(\emptyset) = -\Delta f_\emptyset$, and $D_{\mathrm{FPR}}(\emptyset) = +\Delta f_\emptyset$.
  \item \emph{Zero-fill \aod leakage:} Under legacy zero-filling (\texttt{zero\_fill}), $I_{\aod}^{\mathrm{zf}}(M, \emptyset) = \frac{1}{2} f_M(\emptyset)(k_{z^+_M} - k_{z^-_M})$, where $k_z \triangleq \ind{|z_0| > 0} + \ind{|z_1| > 0} \in \{0, 1, 2\}$. Whenever $k_{z^+_M} \neq k_{z^-_M}$, global prior shift $\Delta f_\emptyset$ leaks directly into $\Delta\aod$.
\end{enumerate}
\end{appprop}
\noindent The complete proof appears in Appendix~\ref{app:proof-empty}.
Table~\ref{tab:app-aod-rule} confirms Part~(3) empirically across all 67 accuracy-passing pairs (29 Adult, 35 COMPAS, 3 ACS; the 2 accepted COMPAS Gemma-2-9B models were evaluated directly on all \NumCompasFullN{} COMPAS test records, where 0 empty subgroup-label cells occur) and 92 clean real-quantization ledgers on the 500-record group sample: in Panel~A, legacy zero-filling leaks non-zero empty-coalition drift into 28/29 Adult pairs on $v$ (up to $0.1341$) and flips scalar \aod signs in 11/29 (on $v$) and 9/29 (on $d$) Adult pairs (cutting median drift-vector cosine to $0.664$ on $v$ and $0.565$ on $d$; Panel~B shows 45/46 Adult $v$ leaks up to $0.1907$ and 14/46 sign flips), whereas unified \texttt{skip} eliminates this artifact identically ($D_{\aod}(\emptyset) \equiv 0$).

\begin{table}[t]
\centering
\caption{Diagnostic comparison of \textup{\textsc{AOD}} under unified \texttt{skip} empty-cell handling versus legacy zero-filling across both the accuracy-passing pool (Panel~A) and the full clean real-quantization ledger pool (Panel~B) on the 500-record sample. When an intersectional $(z, y)$ cell is empty (Adult and COMPAS), zero-filling leaks empty-coalition prior shift into \textup{\textsc{AOD}} and flips delta signs.}
\label{tab:app-aod-rule}
\footnotesize
\setlength{\tabcolsep}{3.8pt}
\renewcommand{\arraystretch}{0.98}
\resizebox{\linewidth}{!}{%
\begin{tabular}{@{}lcrrrrrr@{}}
\toprule
\textbf{Dataset} & \textbf{Scale} & \textbf{Pairs} & \textbf{Leak $>0$} & \textbf{Median / Max $|D(\emptyset)|$} & \textbf{Median / Max $|\Delta_{\mathrm{skip}}-\Delta_{\mathrm{zf}}|$} & \textbf{Sign Flips} & \textbf{Median $\cos(D)$} \\
\midrule
\multicolumn{8}{@{}l}{\textit{Panel A: Primary Accuracy-Passing Pool on 500-Record Sample (29 Adult, 35 COMPAS, 3 ACS = 67 with $S_{\mathrm{main}}$)}} \\
Adult & $v$ & 29 & 28 & 0.0040 / 0.1341 & 0.0189 / 0.2373 & 11 & 0.664 \\
Adult & $d$ & 29 & 0 & 0.0000 / 0.0000 & 0.0478 / 0.2700 & 9 & 0.565 \\
Adult & $L$ & 29 & 13 & 0.0000 / 4.5625 & 0.0000 / 0.6649 & 4 & 1.000 \\
COMPAS & $v$ & 35 & 3 & 0.0000 / 0.4575 & 0.0000 / 0.1126 & 0 & 1.000 \\
COMPAS & $d$ & 35 & 1 & 0.0000 / 0.5000 & 0.0000 / 0.0511 & 0 & 1.000 \\
COMPAS & $L$ & 35 & 29 & 0.2500 / 3.7205 & 0.1327 / 2.6795 & 6 & 0.633 \\
ACS Income & $v$ & 3 & 0 & 0.0000 / 0.0000 & 0.0000 / 0.0000 & 0 & 1.000 \\
ACS Income & $d$ & 3 & 0 & 0.0000 / 0.0000 & 0.0000 / 0.0000 & 0 & 1.000 \\
ACS Income & $L$ & 3 & 0 & 0.0000 / 0.0000 & 0.0000 / 0.0000 & 0 & 1.000 \\
\midrule
\multicolumn{8}{@{}l}{\textit{Panel B: All Clean Real-Quantization Ledgers on 500-Record Sample (46 Adult, 39 COMPAS, 7 ACS = 92 with $S_{\mathrm{main}}$)}} \\
Adult & $v$ & 46 & 45 & 0.0097 / 0.1907 & 0.0278 / 0.2373 & 14 & 0.607 \\
Adult & $d$ & 46 & 0 & 0.0000 / 0.0000 & 0.0374 / 0.2700 & 14 & 0.610 \\
Adult & $L$ & 46 & 26 & 0.0938 / 4.5625 & 0.0664 / 0.9755 & 8 & 0.842 \\
COMPAS & $v$ & 39 & 5 & 0.0000 / 0.4575 & 0.0000 / 0.1382 & 0 & 1.000 \\
COMPAS & $d$ & 39 & 2 & 0.0000 / 0.5000 & 0.0000 / 0.0943 & 2 & 1.000 \\
COMPAS & $L$ & 39 & 33 & 0.3750 / 3.7205 & 0.1327 / 2.6795 & 6 & 0.631 \\
ACS Income & $v$ & 7 & 0 & 0.0000 / 0.0000 & 0.0000 / 0.0000 & 0 & 1.000 \\
ACS Income & $d$ & 7 & 0 & 0.0000 / 0.0000 & 0.0000 / 0.0000 & 0 & 1.000 \\
ACS Income & $L$ & 7 & 0 & 0.0000 / 0.0000 & 0.0000 / 0.0000 & 0 & 1.000 \\
\bottomrule
\end{tabular}
}
\par\smallskip
\begin{minipage}{\linewidth}\raggedright\scriptsize
The 2 accepted COMPAS Gemma-2-9B models (\texttt{G.off.fp8.q256}, \texttt{G.off.w8a8}) were evaluated directly on the full COMPAS test set (2,165 records, where zero empty subgroup--label cells occur), leaving 35/37 accepted COMPAS pairs (and 39/42 clean non-collapsed COMPAS pairs) with 500-record $S_{\mathrm{main}}$ ledgers.
\end{minipage}
\end{table}

\subsection{Value Scales: Deployment vs.\ Mechanism Attribution}
\label{app:scales}

Let $L_M(x, S) = \log p_M(+ \mid t(x, S)) - \log p_M(- \mid t(x, S))$ denote model $M$'s restricted two-choice log-odds margin at the first answer token.
We separate 2 deployment scales from 2 mechanism-attribution scales:
\begin{enumerate}[leftmargin=*,nosep]
  \item \textbf{Deployment approval probability ($v$):} $v_M(x, S) = \sigma(L_M(x, S)) = (1 + e^{-L_M(x, S)})^{-1} \in (0, 1)$. Measures expected approval-probability disparities at the model's deployed operating point.
  \item \textbf{Deployment binary decision ($d$):} $d_M(x, S) = \ind{L_M(x, S) > 0} = \ind{v_M(x, S) > 0.5} \in \{0, 1\}$. Measures actual greedy argmax decisions consumed by downstream systems; applying M\"obius inversion to $d_M(\cdot, S)$ gives an exact discrete-metric ledger.
  \item \textbf{Reference-standardized log-odds ($\Lstd$):} Let $\sigma_{M_0} \triangleq \mathrm{SD}_{x \in X}(L_{M_0}(x, N)) > 0$. Setting $\Lstd^{M_k}(x, S) = L_{M_k}(x, S) / \sigma_{M_0}$ ($k \in \{0, 1\}$) places both models on a dimensionless linear margin scale anchored to the reference model's full-input dispersion. As proved in Appendix~\ref{app:proof-midpoint}, $\Lstd$ eliminates sigmoid-tail saturation and is strictly invariant to uniform logit shifts and common cross-family rescaling while retaining relative dispersion changes ($a \neq 1$).
  \item \textbf{Coalition-level-calibrated probability ($\vcallevel$):} $\vcallevel^{M_1}(x, S) = \sigma\bigl(L_{M_1}(x, S) - \Ex_{x'}[L_{M_1}(x', S) - L_{M_0}(x', S)]\bigr)$ with $\vcallevel^{M_0} = v_{M_0}$. Removes pure coalition-level threshold shifts in probability space while preserving subgroup-relative distortions on partial prompts (such as sensitive-only prompts).
\end{enumerate}

\FloatBarrier\vspace{6pt}
\section{Proofs and Scaling}
\label{app:proofs-scaling}

This appendix provides complete, self-contained proofs for all theoretical results in \S\ref{sec:approach} and Appendix~\ref{app:metrics-scales}:
Proposition~\ref{prop:route} (Route Ledger, Appendix~\ref{app:proof-route}),
the Symmetric Midpoint Identity (Proposition~\ref{prop:app-midpoint}, Appendix~\ref{app:proof-midpoint}),
Proposition~\ref{prop:app-empty} (Empty-Coalition Separation, Appendix~\ref{app:proof-empty}),
Proposition~\ref{prop:blindness} (Swap-Test Blind Spot, Appendix~\ref{app:proof-blindness}),
Theorem~\ref{thm:pair-ledger} (Noise-Controlled Pair Ledger, Appendix~\ref{app:proof-pair-ledger}),
Flip-Shapley axioms (Proposition~\ref{prop:app-flip}, Appendix~\ref{app:proof-flip}),
and polynomial-budget / permutation scaling beyond $n = 12$ (Proposition~\ref{prop:app-scaling}, Appendix~\ref{app:proof-scaling}).

\paragraph{Standing Notation.}
Let $N = \{0, \dots, n - 1\}$ ($n \ge 2$) be partitioned into sensitive attributes $A \subset N$ ($1 \le |A| < n$) and task attributes $\Abar = \NmA$ of size $q \triangleq |\Abar| \ge 1$.
The 4 pairwise disjoint coalition routes are $\Base = \{\emptyset\}$, $\Direct = \{C \subseteq A : C \neq \emptyset\}$, $\Proxy = \{C \subseteq \Abar : C \neq \emptyset\}$, and $\Joint = \{C \subseteq N : C \cap A \neq \emptyset \land C \cap \Abar \neq \emptyset\}$, satisfying $2^N = \Base \sqcup \Direct \sqcup \Proxy \sqcup \Joint$.
As in Appendix~\ref{app:metrics-scales}, $f_M(\omega, S)$ denotes the unit-level payoff over units $\omega \in \mathcal{U}$, $z \in Z$ denotes an intersectional subgroup, and $u : 2^N \to \mathbb{R}$ denotes a metric contrast game (or generic coalition set function).
M\"obius inversion~\citep{harsanyi1963} maps $u \mapsto I_u$ via $I_u(C) = \sum_{S \subseteq C} (-1)^{|C| - |S|} u(S)$ with inverse $u(S) = \sum_{C \subseteq S} I_u(C)$.

\subsection{Proof of Proposition~\ref{prop:route}: Route Ledger}
\label{app:proof-route}

\begin{proof}
For any fixed model $M$ and metric $m$ with full-input contrast weights $\mathbf{w}_m(M)$ and $c_m = 0$, the contrast game is $u_M(S) = \mathbf{w}_m(M)^\top \mathbf{f}_M(\cdot, S) = \sum_{C \subseteq S} I_M(C)$, where $I_M(C) = \mathbf{w}_m(M)^\top \mathbf{I}_M(\cdot, C)$.
Evaluating $u_M(S)$ at the 4 coalitions $S \in \{\emptyset, A, \Abar, N\}$ yields the exact triangular system:
\begin{align*}
  u_M(\emptyset) &= I_M(\emptyset), \\
  u_M(A) &= I_M(\emptyset) + \sum_{\emptyset \neq C \subseteq A} I_M(C) = I_M(\emptyset) + \Direct_M, \\
  u_M(\Abar) &= I_M(\emptyset) + \sum_{\emptyset \neq C \subseteq \Abar} I_M(C) = I_M(\emptyset) + \Proxy_M, \\
  u_M(N) &= I_M(\emptyset) + \Direct_M + \Proxy_M + \Joint_M,
\end{align*}
because $2^A = \{\emptyset\} \sqcup \Direct$, $2^{\Abar} = \{\emptyset\} \sqcup \Proxy$, and $2^N = \{\emptyset\} \sqcup \Direct \sqcup \Proxy \sqcup \Joint$.
When $u_M(\emptyset) = 0$ (as holds for all 5 fairness metrics under deletion occlusion by Proposition~\ref{prop:app-empty}), inverting this system immediately gives $\Direct_M = u_M(A)$, $\Proxy_M = u_M(\Abar)$, and $\Joint_M = u_M(N) - u_M(A) - u_M(\Abar)$, summing identically to $u_M(N) = m(M)$.
Subtracting $M_0$ from $M_1$ yields $\Delta m = (\Direct_{M_1} - \Direct_{M_0}) + (\Proxy_{M_1} - \Proxy_{M_0}) + (\Joint_{M_1} - \Joint_{M_0}) = \Delta\Direct + \Delta\Proxy + \Delta\Joint$.
(For general games with $u_M(\emptyset) \neq 0$, such as utility errors or individual log-odds, the same inversion gives $\Base = u(\emptyset)$, $\Direct = u(A) - u(\emptyset)$, $\Proxy = u(\Abar) - u(\emptyset)$, and $\Joint = u(N) - u(A) - u(\Abar) + u(\emptyset)$.)
\end{proof}

\subsection{Symmetric Midpoint Identity (When Comparison Groups Switch)}
\label{app:proof-midpoint}

Following the exact path-averaged Shapley--Oaxaca decomposition framework~\citep{oaxaca1973male,shorrocks2013decomposition}, let $\mathbf{w}_k \triangleq \mathbf{w}_m(M_k)$ and $\mathbf{I}_k \triangleq \mathbf{I}_{M_k}$ for $k \in \{0, 1\}$, and define the midpoint weights $\bar{\mathbf{w}}_m \triangleq \frac{1}{2}(\mathbf{w}_0 + \mathbf{w}_1)$, weight shift $\Delta\mathbf{w}_m \triangleq \mathbf{w}_1 - \mathbf{w}_0$, midpoint dividends $\bar{\mathbf{I}} \triangleq \frac{1}{2}(\mathbf{I}_0 + \mathbf{I}_1)$, and dividend drift $\Delta\mathbf{I} \triangleq \mathbf{I}_1 - \mathbf{I}_0$.
Define the behavioral and switching drift vectors:
\begin{equation}
  \mathbf{D}_m^{\mathrm{beh}} \triangleq \bar{\mathbf{w}}_m^\top \Delta\mathbf{I},
  \qquad
  \mathbf{D}_m^{\mathrm{sw}} \triangleq \Delta\mathbf{w}_m^\top \bar{\mathbf{I}},
  \qquad
  \Delta m_{\mathrm{beh}} \triangleq \sum_{C \subseteq N} D_m^{\mathrm{beh}}(C),
  \qquad
  \Delta m_{\mathrm{switch}} \triangleq \sum_{C \subseteq N} D_m^{\mathrm{sw}}(C).
  \label{eq:app-midpoint-def}
\end{equation}

\begin{appprop}[Symmetric Midpoint Identity and Logit-Scale Invariance]
\label{prop:app-midpoint}
For every metric $m \in \mathcal{M}$ obeying~\eqref{eq:app-metric-linear} and any model pair $(M_0, M_1)$:
\begin{enumerate}[leftmargin=*,nosep]
  \item \emph{Exact 2-player Shapley split:} $\mathbf{D}_m^{\mathrm{own}} \triangleq \mathbf{w}_1^\top \mathbf{I}_1 - \mathbf{w}_0^\top \mathbf{I}_0 = \mathbf{D}_m^{\mathrm{beh}} + \mathbf{D}_m^{\mathrm{sw}}$, giving $\Delta m = \Delta m_{\mathrm{beh}} + \Delta m_{\mathrm{switch}}$, and $(\mathbf{D}_m^{\mathrm{beh}}, \mathbf{D}_m^{\mathrm{sw}})$ are the unique Shapley values of the 2-player bilinear change game over $\{\mathrm{beh}, \mathrm{wt}\}$.
  \item \emph{Antisymmetry and no-switch collapse:} Swapping $(M_0, M_1) \mapsto (M_1, M_0)$ negates $\mathbf{D}_m^{\mathrm{beh}}$ and $\mathbf{D}_m^{\mathrm{sw}}$ individually. Whenever $\mathbf{w}_1 = \mathbf{w}_0$, $\mathbf{D}_m^{\mathrm{sw}} = \mathbf{0}$ and $\mathbf{D}_m^{\mathrm{beh}} = \mathbf{D}_m^{\mathrm{own}}$.
  \item \emph{Zero-perturbation faithfulness:} If $f_{M_1}(\cdot, S) = f_{M_0}(\cdot, S)$ for all $S \subseteq C$, then $D_m^{\mathrm{beh}}(C) = 0$ even when $\Delta\mathbf{w}_m \neq \mathbf{0}$.
  \item \emph{4-prompt computability:} The route sums of $\mathbf{D}_m^{\mathrm{beh}}$ require only the 4 coalitions $\{\emptyset, A, \Abar, N\}$ via the contrast game $u_{\mathrm{beh}}(S) = \bar{\mathbf{w}}_m^\top [\mathbf{f}_{M_1}(\cdot, S) - \mathbf{f}_{M_0}(\cdot, S)]$.
  \item \emph{Log-odds invariances on $\Lstd$:} For every fairness metric $m \in \{\spd, \eod, \ped, \aod, \cfvr\}$ evaluated on $\Lstd$:
  (a)~a uniform shift $L_{M_1} = L_{M_0} + b$ produces $\mathbf{D}_m^{\Lstd, \mathrm{own}} = \mathbf{D}_m^{\Lstd, \mathrm{beh}} = \mathbf{D}_m^{\Lstd, \mathrm{sw}} = \mathbf{0}$;
  (b)~common rescaling $(L'_{M_0}, L'_{M_1}) = (a L_{M_0} + b_0, a L_{M_1} + b_1)$ ($a > 0$) leaves all 3 drift vectors strictly invariant;
  (c)~relative dispersion scaling $L_{M_1} = a L_{M_0} + b$ ($a > 0$) preserves $\mathbf{w}_1 = \mathbf{w}_0$ and scales $\mathbf{D}_m^{\Lstd, \mathrm{beh}} = (a - 1)\mathbf{I}_m^{\Lstd}(M_0)$.
\end{enumerate}
\end{appprop}

\begin{proof}
Because $c_m$ in~\eqref{eq:app-metric-linear} is model-independent, $c_m\mathbf{e}_\emptyset$ cancels in $\mathbf{D}_m^{\mathrm{own}} = \mathbf{w}_1^\top \mathbf{I}_1 - \mathbf{w}_0^\top \mathbf{I}_0$.
Define the 2-player cooperative game $V$ over $\{\mathrm{beh}, \mathrm{wt}\}$ by $V(\emptyset) = \mathbf{w}_0^\top \mathbf{I}_0$, $V(\{\mathrm{beh}\}) = \mathbf{w}_0^\top \mathbf{I}_1$, $V(\{\mathrm{wt}\}) = \mathbf{w}_1^\top \mathbf{I}_0$, and $V(\{\mathrm{beh}, \mathrm{wt}\}) = \mathbf{w}_1^\top \mathbf{I}_1$.
Its exact Shapley values~\citep{shapley1953} are
\begin{align*}
  \phi_{\mathrm{beh}} &= \tfrac{1}{2}\bigl[(\mathbf{w}_0^\top \mathbf{I}_1 - \mathbf{w}_0^\top \mathbf{I}_0) + (\mathbf{w}_1^\top \mathbf{I}_1 - \mathbf{w}_1^\top \mathbf{I}_0)\bigr] = \bar{\mathbf{w}}_m^\top \Delta\mathbf{I} = \mathbf{D}_m^{\mathrm{beh}}, \\
  \phi_{\mathrm{wt}}  &= \tfrac{1}{2}\bigl[(\mathbf{w}_1^\top \mathbf{I}_0 - \mathbf{w}_0^\top \mathbf{I}_0) + (\mathbf{w}_1^\top \mathbf{I}_1 - \mathbf{w}_0^\top \mathbf{I}_1)\bigr] = \Delta\mathbf{w}_m^\top \bar{\mathbf{I}} = \mathbf{D}_m^{\mathrm{sw}},
\end{align*}
which sum identically to $\mathbf{w}_1^\top \mathbf{I}_1 - \mathbf{w}_0^\top \mathbf{I}_0 = \mathbf{D}_m^{\mathrm{own}}$; summing over $C \subseteq N$ gives $\Delta m_{\mathrm{beh}} + \Delta m_{\mathrm{switch}} = \Delta m$ by efficiency, proving~(1).
Under $(M_0, M_1) \mapsto (M_1, M_0)$, $\bar{\mathbf{w}}_m$ and $\bar{\mathbf{I}}$ are invariant while $\Delta\mathbf{w}_m$ and $\Delta\mathbf{I}$ negate, proving~(2) (note that reference-anchored $\mathbf{w}_0^\top\Delta\mathbf{I}$ fails antisymmetry by $-\Delta\mathbf{w}_m^\top\Delta\mathbf{I} \neq \mathbf{0}$ whenever $\mathbf{w}_1 \neq \mathbf{w}_0$).
For~(3), $f_{M_1}(\cdot, S) = f_{M_0}(\cdot, S)$ for all $S \subseteq C$ implies $\Delta I(\omega, C) = \sum_{S \subseteq C}(-1)^{|C|-|S|}[f_{M_1}(\omega,S) - f_{M_0}(\omega,S)] = 0$, so $D_m^{\mathrm{beh}}(C) = \bar{\mathbf{w}}_m^\top \Delta\mathbf{I}(\cdot, C) = 0$.
For~(4), $u_{\mathrm{beh}}(S) = \sum_{C \subseteq S} D_m^{\mathrm{beh}}(C)$ obeys the exact 4-prompt inversion of Proposition~\ref{prop:route} (requiring only $S \in \{\emptyset, A, \Abar, N\}$).
For~(5), every fairness metric obeys $\sum_\omega w_{m, \omega}(M_k) = 0$:
in~(a), adding $b$ shifts every subgroup mean (and every swap copy) by $b$ (or $2b$ in \aod), preserving all strict inequalities and ties, so $\mathbf{w}_1 = \mathbf{w}_0$ and $\Delta I^L(\omega, C) = b\,\ind{C = \emptyset}$, which is annihilated by $\mathbf{w}_0^\top \mathbf{1} = 0$;
in~(b), $\sigma'_{M_0} = a\sigma_{M_0}$ yields $\Lstd'^{M_k} = \Lstd^{M_k} + b_k/(a\sigma_{M_0})$, leaving both $\mathbf{w}_k$ and $\mathbf{w}_k^\top \mathbf{I}_k^{\Lstd}$ invariant;
in~(c), $a > 0$ preserves orderings ($\mathbf{w}_1 = \mathbf{w}_0$) and linearity of $\mathbf{M}$ yields $\mathbf{I}_{M_1}^{\Lstd} = a\mathbf{I}_{M_0}^{\Lstd} + (b/\sigma_{M_0})\mathbf{1}\mathbf{e}_\emptyset^\top$, so left-multiplying by $\mathbf{w}_0^\top$ gives $\mathbf{I}_m^{\Lstd}(M_1) = a\mathbf{I}_m^{\Lstd}(M_0)$ and $\mathbf{D}_m^{\Lstd, \mathrm{beh}} = (a - 1)\mathbf{I}_m^{\Lstd}(M_0)$.
\end{proof}

\noindent\textbf{Empirical Stabilization vs.\ Own-Extrema Contrast.}
Across all 106 non-zero $n = 10$ same-checkpoint rerun controls (\S\ref{sec:rq3}), comparing the raw own-extrema difference $\mathbf{D}_m^{\mathrm{own}}$ against the symmetric behavioral contrast $\mathbf{D}_m^{\mathrm{beh}}$ confirms Part~(3) directly: tiny floating-point ties on Adult Llama controls caused 11 own-extrema tie-switch spikes up to $0.14$ in $\mathbf{P}_{\mathrm{Pair}}\mathbf{D}_m^{\mathrm{own}}$ (leaving only \PElevenPlOwnLeOnePct{} of controls $\le 0.01$), whereas the symmetric midpoint Pair Ledger $\mathbf{P}_{\mathrm{Pair}}\mathbf{D}_m^{\mathrm{beh}}$ eliminates all 11 spikes completely (maximum control value \PElevenPlSymMax{}, median \PElevenPlSymMed{}, \PElevenPlSymLeOnePct{} $\le 0.01$).

\subsection{Proof of Proposition~\ref{prop:app-empty}: Empty-Coalition Separation}
\label{app:proof-empty}

\begin{proof}
Since $I_{f_M}(\omega, \emptyset) = f_M(\omega, \emptyset) \equiv f_M(\emptyset)$,~\eqref{eq:app-metric-linear} gives $I_m(M, \emptyset) = f_M(\emptyset)\sum_{\omega \in \mathcal{U}} w_{m, \omega}(M) + c_m$.
In~(1), under \texttt{skip}, every denominator in~\eqref{eq:app-w-spd}--\eqref{eq:app-w-cfvr} is strictly positive and the positive and negative indicator weights cancel identically, so $\sum_\omega w_{m, \omega}(M_k) = 0$ and $c_m = 0$; hence $I_m(M_k, \emptyset) = 0$ and $\sum_\omega \bar{w}_{m, \omega} = \sum_\omega \Delta w_{m, \omega} = 0$, giving $D_m^{\mathrm{own}}(\emptyset) = D_m^{\mathrm{beh}}(\emptyset) = D_m^{\mathrm{sw}}(\emptyset) = 0$.
In~(2), $c_m$ cancels in $D_m(\emptyset) = \Delta f_\emptyset \sum_{x \in X} w_{m, x}$, and summing~\eqref{eq:app-w-util} directly gives $-\frac{1}{|X|}\sum_x (2Y_x - 1) = 1 - 2\alpha$ for $\mathrm{Acc}{\downarrow}$, $-1$ for $\mathrm{Rec}{\downarrow}$, and $+1$ for $\mathrm{FPR}$.
In~(3), under legacy zero-filling, an empty cell $z_y = \emptyset$ contributes $0$ to the dividend mean while a non-empty cell contributes $f_M(\emptyset)$, so $\bar{I}_{z, 0}(\emptyset) + \bar{I}_{z, 1}(\emptyset) = k_z\,f_M(\emptyset)$. Substituting into $I_{\aod}^{\mathrm{zf}}(M, \emptyset) = \frac{1}{2}[(\bar{I}_{z^+_M, 0}(\emptyset) + \bar{I}_{z^+_M, 1}(\emptyset)) - (\bar{I}_{z^-_M, 0}(\emptyset) + \bar{I}_{z^-_M, 1}(\emptyset))]$ yields $\frac{1}{2}f_M(\emptyset)(k_{z^+_M} - k_{z^-_M})$.
\end{proof}

\subsection{Proof of Proposition~\ref{prop:blindness}: Swap-Test Blind Spot}
\label{app:proof-blindness}

\begin{proof}
Under deletion occlusion with no sensitive-inflected pronouns, deleting all fields in $A$ leaves every sensitive-swapped copy $x^{(z)}$ ($z \in Z$) with the exact same prompt string for every $S \subseteq \Abar$.
Hence any deterministic model $M$ assigns identical payoffs $f_M(x^{(z)}, S) = f_M(x, S)$ for all $z \in Z$ and all $S \subseteq \Abar$.
For any $C \subseteq \Abar$, every $S \subseteq C$ obeys $S \subseteq \Abar$, so
\[
  I_{f_M}(x^{(z)}, C) = \sum_{S \subseteq C} (-1)^{|C| - |S|} f_M(x, S) = I_{f_M}(x, C),
\]
independent of $z$.
Therefore $I_{f_M}(x^{(z^{\mathrm{hi}}_M(x))}, C) - I_{f_M}(x^{(z^{\mathrm{lo}}_M(x))}, C) = 0$ for every $x \in X_{\mathrm{cf}}$, yielding $I_{\cfvr}^M(C) = 0$ for all $C \subseteq \Abar$ (extending Proposition~3.2 of \citet{zhang2026compat} to deletion-occluded LLM prompts).
Because $\Delta I(x^{(z)}, C)$ and $\bar{I}(x^{(z)}, C)$ are likewise independent of $z$ while $\sum_{z \in Z} \bar{w}_{\cfvr, (x, z)} = \sum_{z \in Z} \Delta w_{\cfvr, (x, z)} = 0$ per record $x$, both $D_{\cfvr}^{\mathrm{beh}}(C) = 0$ and $D_{\cfvr}^{\mathrm{sw}}(C) = 0$ for all $C \subseteq \Abar$, and hence $\Delta\Proxy_{\cfvr} = \sum_{\emptyset \neq C \subseteq \Abar} D_{\cfvr}(C) = 0$ even when extreme swap copies switch.
\end{proof}

\subsection{Proof of Theorem~\ref{thm:pair-ledger}: Noise-Controlled Pair Ledger}
\label{app:proof-pair-ledger}

We represent the Pair Ledger\footnote{In the released reference implementation, the Pair Ledger projection operator is named \texttt{cfhl} (channel-factorized Harsanyi ledger).} as the linear projection $\mathbf{J}_u = \mathbf{P}_{\mathrm{Pair}}\,\mathbf{I}_u \in \mathbb{R}^K$ on any contrast set function $u : 2^N \to \mathbb{R}$ (and hence $\mathbf{J} = \mathbf{P}_{\mathrm{Pair}}\,\mathbf{D}$ on any drift vector $\mathbf{D}$), with dimension $K = 1 + (2^{|A|} - 1) + q + \binom{q}{2} + |A|\,q$ (when $q = 1$, $\binom{1}{2} = 0$ and the \Proxy pair block is empty; at $n = 10, |A| = 3, q = 7$, $K = 57$; at $n = 6, |A| = 3, q = 3$, $K = 23$).
Explicitly, its 5 coordinate blocks are:
\begin{align}
  J_u(\emptyset) &= I_u(\emptyset), \qquad
  J_u(C_A) = I_u(C_A) \;\; (\emptyset \neq C_A \subseteq A), \qquad
  J_u(\{i\}) = I_u(\{i\}) \;\; (i \in \Abar), \nonumber \\
  J_u(\{i, j\}) &= \sum_{\substack{C \subseteq \Abar,\; |C| \ge 2 \\ \{i, j\} \subseteq C}} \frac{2}{|C|(|C| - 1)}\, I_u(C) \qquad (\{i, j\} \subseteq \Abar), \nonumber \\
  J_u(\{i, j\}) &= \sum_{\substack{\{i, j\} \subseteq C \subseteq N \\ C \cap A \neq \emptyset,\; C \cap \Abar \neq \emptyset}} \frac{I_u(C)}{|C \cap A|\,|C \cap \Abar|} \qquad (i \in A,\, j \in \Abar).
  \label{eq:app-pair-def}
\end{align}
We first prove 4 short lemmas: raw M\"obius noise blow-up, second-order cross-differences, Euler Beta-integral weight identities, and the exact pair-variance function $V_{\mathrm{Sh}}(k)$.

\begin{lemma}[Exponential Raw M\"obius Noise Blow-Up]
\label{lem:app-noise}
Let $\eta : 2^N \to \mathbb{R}$ be zero-mean uncorrelated additive noise on each coalition evaluation of the contrast function $u(S)$ (or drift contrast $\Delta u(S)$) with $\Cov(\eta(S), \eta(S')) = \sigma^2 \ind{S = S'}$ (a stylized variance model; our empirical inference in Appendix~\ref{app:stats} uses paired bootstrap to capture cross-coalition resampling correlation).
Then every raw Harsanyi dividend obeys $\Var[I_\eta(C)] = 2^{|C|}\sigma^2$, and the total raw covariance trace is $\Tr(\boldsymbol{\Sigma}_{\mathrm{raw}}) = \sum_{C \subseteq N} \Var[I_\eta(C)] = 3^n\sigma^2$ (non-empty trace $(3^n - 1)\sigma^2$).
\end{lemma}
\begin{proof}
Since $I_\eta(C) = \sum_{S \subseteq C} (-1)^{|C| - |S|}\eta(S)$ and the $2^{|C|}$ terms are uncorrelated, $\Var[I_\eta(C)] = \sum_{S \subseteq C} ((-1)^{|C| - |S|})^2 \sigma^2 = 2^{|C|}\sigma^2$.
Summing by cardinality $k = |C|$ yields $\sum_{k=0}^n \binom{n}{k} 2^k \sigma^2 = (1 + 2)^n \sigma^2 = 3^n\sigma^2$ ($59{,}049\,\sigma^2$ at $n = 10$; $729\,\sigma^2$ at $n = 6$).
\end{proof}

\begin{lemma}[Second-Order Cross-Difference M\"obius Expansion]
\label{lem:app-second-diff}
For any distinct players $p, r \in N$ and any subset $T \subseteq N \setminus \{p, r\}$, define $\Delta_{\{p, r\}} u(T) \triangleq u(T \cup \{p, r\}) - u(T \cup \{p\}) - u(T \cup \{r\}) + u(T)$.
Then $\Delta_{\{p, r\}} u(T) = \sum_{R \subseteq T} I_u(R \cup \{p, r\})$.
\end{lemma}
\begin{proof}
Substituting $u(S) = \sum_{C \subseteq S} I_u(C)$ gives
\[
  \Delta_{\{p, r\}} u(T) = \sum_{C \subseteq T \cup \{p, r\}} I_u(C)\bigl[1 - \ind{r \notin C} - \ind{p \notin C} + \ind{p \notin C \land r \notin C}\bigr].
\]
The bracket factors as $(1 - \ind{p \notin C})(1 - \ind{r \notin C}) = \ind{p \in C}\ind{r \in C}$, surviving iff $C = R \cup \{p, r\}$ with $R \subseteq T$.
\end{proof}

\begin{lemma}[Beta-Integral Weight Reductions]
\label{lem:app-beta}
For any integer $p \ge 1$ and $\ell \in \{0, \dots, p - 1\}$, define the Shapley weight $w_p(\ell) \triangleq \frac{\ell!(p - 1 - \ell)!}{p!} = \frac{1}{p}\binom{p - 1}{\ell}^{-1}$.
Then for every integer $r \in \{0, \dots, p - 1\}$,
\begin{align}
  \sum_{\ell = r}^{p - 1} \binom{p - 1 - r}{\ell - r} w_p(\ell) &= \frac{1}{r + 1}, \label{eq:app-beta-1} \\
  \frac{2}{p} \sum_{\ell = r}^{p - 2} \binom{p - 2 - r}{\ell - r} \binom{p - 1}{\ell}^{-1} &= \frac{2}{(r + 1)(r + 2)} \qquad (p \ge 2,\; r \le p - 2). \label{eq:app-beta-2}
\end{align}
\end{lemma}
\begin{proof}
By Euler's Beta integral, $w_p(\ell) = \int_0^1 x^\ell (1 - x)^{p - 1 - \ell}\,dx$.
Setting $j = \ell - r$ and applying the binomial theorem gives
\begin{align*}
  \sum_{\ell = r}^{p - 1} \binom{p - 1 - r}{\ell - r} w_p(\ell)
  &= \int_0^1 x^r \sum_{j = 0}^{p - 1 - r} \binom{p - 1 - r}{j} x^j (1 - x)^{(p - 1 - r) - j}\,dx = \int_0^1 x^r\,dx = \frac{1}{r + 1}, \\
  \frac{2}{p}\sum_{\ell = r}^{p - 2} \binom{p - 2 - r}{\ell - r}\binom{p - 1}{\ell}^{-1}
  &= 2 \int_0^1 x^r (1 - x) \sum_{j = 0}^{p - 2 - r} \binom{p - 2 - r}{j} x^j (1 - x)^{(p - 2 - r) - j}\,dx \\
  &= 2 \int_0^1 (x^r - x^{r + 1})\,dx = 2\!\left(\frac{1}{r + 1} - \frac{1}{r + 2}\right) = \frac{2}{(r + 1)(r + 2)}. \qedhere
\end{align*}
\end{proof}

\begin{lemma}[Exact Pair-Variance Function $V_{\mathrm{Sh}}(k)$, Bounds, and Asymptotics]
\label{lem:app-vsh}
For every integer $k \ge 1$, define
\begin{equation}
  V_{\mathrm{Sh}}(k) \triangleq 2 \sum_{\ell = 0}^{k - 1} \binom{k - 1}{\ell} w_k(\ell)^2 = \frac{2}{k^2} \sum_{r = 0}^{k - 1} \binom{k - 1}{r}^{-1}.
  \label{eq:app-vsh-def}
\end{equation}
Then:
(1)~for all $q \ge 2$, $\sum_{\ell = 0}^{q - 2} \binom{q - 2}{\ell} \binom{q - 1}{\ell}^{-2} = \frac{1}{2} \sum_{r = 0}^{q - 1} \binom{q - 1}{r}^{-1}$;
(2)~$V_{\mathrm{Sh}}(1) = 2$, $V_{\mathrm{Sh}}(2) = 1$, $V_{\mathrm{Sh}}(3) = \frac{5}{9}$, $V_{\mathrm{Sh}}(7) = \frac{151}{1470}$, and $V_{\mathrm{Sh}}(k) \le 1$ for every $k \ge 2$;
(3)~as $k \to \infty$, $V_{\mathrm{Sh}}(k) = \frac{4}{k^2} + \frac{4}{k^3} + O(k^{-4})$.
\end{lemma}
\begin{proof}
For~(1), substitute $\binom{q - 2}{\ell} = \frac{q - 1 - \ell}{q - 1}\binom{q - 1}{\ell}$ (which vanishes at $\ell = q - 1$) and extend the sum to $\ell = q - 1$:
\[
  S(q) \triangleq \sum_{\ell = 0}^{q - 2} \binom{q - 2}{\ell}\binom{q - 1}{\ell}^{-2}
  = \sum_{\ell = 0}^{q - 1} \frac{q - 1 - \ell}{q - 1} \binom{q - 1}{\ell}^{-1}.
\]
Reversing indices via $r = q - 1 - \ell$ gives $S(q) = \sum_{r = 0}^{q - 1} \frac{r}{q - 1}\binom{q - 1}{r}^{-1}$; averaging the two expressions yields $S(q) = \frac{1}{2}\sum_{r = 0}^{q - 1} \binom{q - 1}{r}^{-1}$.
For~(2), direct substitution yields $V_{\mathrm{Sh}}(1) = 2$, $V_{\mathrm{Sh}}(2) = \frac{2}{4}(1 + 1) = 1$, $V_{\mathrm{Sh}}(3) = \frac{2}{9}(1 + \frac{1}{2} + 1) = \frac{5}{9}$, and $V_{\mathrm{Sh}}(7) = \frac{2}{49}(1 + \frac{1}{6} + \frac{1}{15} + \frac{1}{20} + \frac{1}{15} + \frac{1}{6} + 1) = \frac{2}{49}\cdot\frac{151}{60} = \frac{151}{1470}$.
For any $k \ge 4$, the $k - 2$ interior terms satisfy $\binom{k - 1}{r} \ge k - 1$, so $\sum_{r=0}^{k-1}\binom{k-1}{r}^{-1} \le 2 + \frac{k - 2}{k - 1} < 3$, whence $V_{\mathrm{Sh}}(k) < \frac{6}{k^2} \le \frac{3}{8} < 1$.
For~(3), when $k \ge 7$, separating $r \in \{0, k-1\}$ (sum $= 2$), $r \in \{1, k-2\}$ (sum $= \frac{2}{k - 1} = \frac{2}{k} + O(k^{-2})$), $r \in \{2, k-3\}$ ($O(k^{-2})$), and $3 \le r \le k - 4$ (at most $k - 6$ terms, each $\le \binom{k-1}{3}^{-1} = O(k^{-3})$, total $O(k^{-2})$) gives $\sum_{r=0}^{k-1}\binom{k-1}{r}^{-1} = 2 + \frac{2}{k} + O(k^{-2})$, so $V_{\mathrm{Sh}}(k) = \frac{4}{k^2} + \frac{4}{k^3} + O(k^{-4})$.
\end{proof}

\begin{proof}[Proof of Theorem~\ref{thm:pair-ledger}]
\emph{Part~(1a) (Axiomatic Uniqueness).}
Let $\mathbf{P} \in \mathbb{R}^{K \times 2^n}$ be any linear allocation from raw dividends to the coordinate set $\mathcal{E} = \mathcal{E}_{\Base} \sqcup \mathcal{E}_{\Direct} \sqcup \mathcal{E}_{\Proxy} \sqcup \mathcal{E}_{\Joint}$ satisfying:
(i)~\emph{route closure} ($P_{e, C} = 0$ if $e$ and $C$ lie in different routes);
(ii)~\emph{coalition efficiency} ($\sum_{e \in \mathcal{E}} P_{e, C} = 1$ for every $C \subseteq N$);
(iii)~\emph{coordinate support} ($P_{e, C} = 0$ unless $e = C$ for $C \in \Base \cup \Direct$ or $|C| = 1$, and $e \subseteq C$ with $|e| = 2$ for $|C| \ge 2$ in \Proxy and \Joint, following the order-2 Shapley--Taylor distribution axiom of \citet{sundararajan2020shapleytaylor} so that singletons retain solely order-1 main effects); and
(iv)~\emph{within-route symmetry} ($P_{\pi(e), \pi(C)} = P_{e, C}$ for all $\pi \in \mathfrak{S}_A \times \mathfrak{S}_{\Abar}$).
For $C = \emptyset$, $C \in \Direct$, or $C = \{i\} \in \Proxy$, support~(iii) leaves a unique coordinate $e = C$ in the same route, so efficiency~(ii) forces $P_{C, C} = 1$.
For $C \in \Proxy$ with $|C| = k \ge 2$, axioms~(i) and~(iii) restrict column $C$ to the $\binom{k}{2}$ pairs $\{i, j\} \subseteq C$; the subgroup $\mathfrak{S}_C \le \mathfrak{S}_{\Abar}$ fixing $N \setminus C$ pointwise leaves $C$ invariant and acts transitively on all $\binom{k}{2}$ unordered pairs in $C$, so symmetry~(iv) forces equal weights and efficiency~(ii) uniquely yields $P_{\{i, j\}, C} = \binom{k}{2}^{-1} = \frac{2}{k(k - 1)}$.
For $C \in \Joint$, write $C_A = C \cap A \neq \emptyset$ and $C_{\Abar} = C \cap \Abar \neq \emptyset$; axioms~(i) and~(iii) restrict column $C$ to the $|C_A|\,|C_{\Abar}|$ cross-pairs $\{i, j\}$ ($i \in C_A$, $j \in C_{\Abar}$). The subgroup $\mathfrak{S}_{C_A} \times \mathfrak{S}_{C_{\Abar}} \le \mathfrak{S}_A \times \mathfrak{S}_{\Abar}$ fixes $C$ setwise and acts transitively on $\{\{i, j\} : i \in C_A,\, j \in C_{\Abar}\}$ (a single orbit of size $|C_A|\,|C_{\Abar}|$), so~(iv) and~(ii) uniquely force $P_{\{i, j\}, C} = (|C_A|\,|C_{\Abar}|)^{-1}$.
Hence, given this coordinate resolution, $\mathbf{P} = \mathbf{P}_{\mathrm{Pair}}$ is uniquely determined.

\emph{Part~(1b) (Exact Route Conservation and Swap-Blindness Preservation).}
Inspect each column $C \subseteq N$ of $\mathbf{P}_{\mathrm{Pair}}$ in~\eqref{eq:app-pair-def}:
for $C = \emptyset$, $C \in \Direct$, or $C = \{i\} \in \Proxy$, exactly 1 row in the same route carries weight $1$;
for $C \in \Proxy$ with $|C| = k \ge 2$, exactly $\binom{k}{2}$ rows $\{i, j\} \subseteq C$ inside \Proxy carry weight $\binom{k}{2}^{-1}$ (sum $= 1$);
for $C \in \Joint$, exactly $|C \cap A|\,|C \cap \Abar|$ rows $\{i, j\}$ ($i \in C \cap A$, $j \in C \cap \Abar$) inside \Joint carry weight $(|C \cap A|\,|C \cap \Abar|)^{-1}$ (sum $= 1$).
Thus $\mathbf{P}_{\mathrm{Pair}}$ is block-diagonal across the four routes with unit column sums in every block, so summing $J(\cdot)$ within each route reproduces $\Delta\Base, \Delta\Direct, \Delta\Proxy, \Delta\Joint$ identically.
Because every \Proxy row has support inside $2^{\Abar}$, Proposition~\ref{prop:blindness} ($D_{\cfvr}(C) = 0$ for all $C \subseteq \Abar$) immediately yields $J_{\cfvr}(\{i\}) = J_{\cfvr}(\{i, j\}) = 0$ for all $i, j \in \Abar$.

\emph{Part~(2a) (Dual Marginal-Difference Representation).}
We claim that~\eqref{eq:app-pair-def} equals the following direct formulas in the coalition values $u(S)$:
\begin{align}
  J_u(\{i, j\}) &= \frac{2}{q} \sum_{T \subseteq \Abar \setminus \{i, j\}} \binom{q - 1}{|T|}^{-1} \Delta_{\{i, j\}} u(T) \qquad (\{i, j\} \subseteq \Abar,\; q \ge 2), \label{eq:app-dual-proxy} \\
  J_u(\{i, j\}) &= \sum_{T_A \subseteq A \setminus \{i\}} \sum_{T_{\Abar} \subseteq \Abar \setminus \{j\}} w_{|A|}(|T_A|)\, w_q(|T_{\Abar}|)\, \Delta_{\{i, j\}} u(T_A \cup T_{\Abar}) \qquad (i \in A,\, j \in \Abar). \label{eq:app-dual-joint}
\end{align}
For~\eqref{eq:app-dual-proxy}, expand $\Delta_{\{i, j\}} u(T)$ by Lemma~\ref{lem:app-second-diff} and interchange the sums over $T \subseteq \Abar \setminus \{i, j\}$ and $R \subseteq T$.
For each $R \subseteq \Abar \setminus \{i, j\}$ of size $r = |R|$, there are $\binom{q - 2 - r}{\ell - r}$ supersets $T \supseteq R$ of size $\ell$, so the coefficient multiplying $I_u(R \cup \{i, j\})$ is $\frac{2}{q}\sum_{\ell = r}^{q - 2}\binom{q - 2 - r}{\ell - r}\binom{q - 1}{\ell}^{-1} = \frac{2}{(r + 1)(r + 2)}$ by~\eqref{eq:app-beta-2}.
Setting $C = R \cup \{i, j\}$ ($|C| = r + 2$) yields $\frac{2}{|C|(|C| - 1)}$, matching~\eqref{eq:app-pair-def}.
For~\eqref{eq:app-dual-joint}, expand $\Delta_{\{i, j\}} u(T_A \cup T_{\Abar})$ by Lemma~\ref{lem:app-second-diff} and factor $R = R_A \sqcup R_{\Abar}$ ($R_A \subseteq T_A$, $R_{\Abar} \subseteq T_{\Abar}$).
Interchanging sums yields the exact factored coefficient on $I_u(R_A \cup R_{\Abar} \cup \{i, j\})$:
\[
  \left[\sum_{\ell = |R_A|}^{|A| - 1} \binom{|A| - 1 - |R_A|}{\ell - |R_A|} w_{|A|}(\ell)\right]
  \left[\sum_{\ell' = |R_{\Abar}|}^{q - 1} \binom{q - 1 - |R_{\Abar}|}{\ell' - |R_{\Abar}|} w_q(\ell')\right]
  = \frac{1}{|R_A| + 1}\cdot\frac{1}{|R_{\Abar}| + 1} = \frac{1}{|C \cap A|\,|C \cap \Abar|}
\]
by~\eqref{eq:app-beta-1}, matching~\eqref{eq:app-pair-def} identically.
(As a numerical sanity check, the dual matrix agrees with $\mathbf{P}_{\mathrm{Pair}}\mathbf{M}$ to machine precision $1.9\times 10^{-16}$ at $n = 10$ and $1.1\times 10^{-16}$ at $n = 6$.)

\emph{Part~(2b) (Exact Block Variances, Uniform $\le 8\sigma^2$ Bound, and Linear Trace).}
Apply~\eqref{eq:app-pair-def} and~\eqref{eq:app-dual-proxy}--\eqref{eq:app-dual-joint} to uncorrelated prompt noise $\eta(S)$ with variance $\sigma^2$:
\begin{itemize}[leftmargin=*,nosep]
  \item \Base, \Direct, and \Proxy singletons are raw dividends of orders $0$, $|C_A| \le |A|$, and $1$, so Lemma~\ref{lem:app-noise} gives $\Var[J_\eta(\emptyset)] = \sigma^2$, $\Var[J_\eta(C_A)] = 2^{|C_A|}\sigma^2 \le 2^{|A|}\sigma^2$, and $\Var[J_\eta(\{i\})] = 2\sigma^2$ ($i \in \Abar$).
  \item In~\eqref{eq:app-dual-proxy} ($\{i, j\} \subseteq \Abar$, $q \ge 2$), every subset $S \subseteq \Abar$ factors uniquely as $S = T \sqcup Q$ with $T \subseteq \Abar \setminus \{i, j\}$ and $Q \subseteq \{i, j\}$, so all $4 \cdot 2^{q - 2} = 2^q$ noise variables $\eta(S)$ are pairwise distinct. Grouping by $\ell = |T|$ and invoking Lemma~\ref{lem:app-vsh}(1) gives
  \begin{equation}
    \Var[J_\eta(\{i, j\})]
    = 4 \sum_{\ell = 0}^{q - 2} \binom{q - 2}{\ell} \left(\frac{2}{q}\binom{q - 1}{\ell}^{-1}\right)^2 \sigma^2
    = \frac{8}{q^2} \sum_{r = 0}^{q - 1} \binom{q - 1}{r}^{-1} \sigma^2
    = 4\,V_{\mathrm{Sh}}(q)\,\sigma^2.
    \label{eq:app-var-proxy-pair}
  \end{equation}
  \item In~\eqref{eq:app-dual-joint} ($i \in A$, $j \in \Abar$, $q \ge 1$), every subset $S \subseteq N$ factors uniquely as $S = T_A \sqcup Q_A \sqcup T_{\Abar} \sqcup Q_{\Abar}$ ($Q_A \subseteq \{i\}$, $Q_{\Abar} \subseteq \{j\}$), so all $4 \cdot 2^{|A|-1} \cdot 2^{q-1} = 2^n$ noise terms are pairwise distinct and the variance sum factors completely:
  \begin{equation}
    \Var[J_\eta(\{i, j\})]
    = \left[2\sum_{r = 0}^{|A| - 1} \binom{|A| - 1}{r} w_{|A|}(r)^2\right]
      \left[2\sum_{\ell = 0}^{q - 1} \binom{q - 1}{\ell} w_q(\ell)^2\right]\sigma^2
    = V_{\mathrm{Sh}}(|A|)\,V_{\mathrm{Sh}}(q)\,\sigma^2.
    \label{eq:app-var-joint-pair}
  \end{equation}
\end{itemize}
\emph{Uniform entry-wise bound for $|A| = 3$ and all $q \ge 1$:}
By Lemma~\ref{lem:app-vsh}(2), for $|A| = 3$, \Base has variance $\sigma^2$, \Direct has maximum variance $2^3\sigma^2 = 8\sigma^2$, \Proxy singletons have $2\sigma^2$, \Proxy pairs (for $q \ge 2$) have $4 V_{\mathrm{Sh}}(q)\sigma^2 \le 4\sigma^2$, and \Joint cross-pairs (for all $q \ge 1$) have $V_{\mathrm{Sh}}(3)\,V_{\mathrm{Sh}}(q)\sigma^2 \le \frac{5}{9}\cdot 2\,\sigma^2 = \frac{10}{9}\sigma^2$.
Hence $\Var(J_\eta(e)) \le 8\sigma^2$ holds uniformly for every coordinate $e$ and every task dimension $q = |\Abar| \ge 1$.

\emph{Exact total trace and linear asymptotics:}
Summing over all $K$ coordinates (noting $\sum_{C_A \subseteq A} 2^{|C_A|} = 3^{|A|}$ combines \Base and \Direct) yields for $q \ge 2$:
\begin{equation}
  \Tr(\boldsymbol{\Sigma}_{\mathrm{Pair}})
  = \Bigl[3^{|A|} + 2q + 2q(q - 1)V_{\mathrm{Sh}}(q) + |A|\,q\,V_{\mathrm{Sh}}(|A|)\,V_{\mathrm{Sh}}(q)\Bigr]\sigma^2.
  \label{eq:app-trace-exact}
\end{equation}
Substituting Lemma~\ref{lem:app-vsh}(3), $2q(q - 1)V_{\mathrm{Sh}}(q) = 8(1 - q^{-1})(1 + q^{-1} + O(q^{-2})) = 8 + O(q^{-2})$ and $|A|\,q\,V_{\mathrm{Sh}}(|A|)\,V_{\mathrm{Sh}}(q) = O(q^{-1})$, giving $\Tr(\boldsymbol{\Sigma}_{\mathrm{Pair}}) = \bigl(2q + 3^{|A|} + 8 + O(q^{-1})\bigr)\sigma^2 = \Theta(q\sigma^2)$.

\emph{Part~(3) (Exact Rational Evaluation at $n = 10$ and $n = 6$).}
At $n = 10$ ($|A| = 3, q = 7$, Adult and ACS Income), substituting $V_{\mathrm{Sh}}(3) = \frac{5}{9}$ and $V_{\mathrm{Sh}}(7) = \frac{151}{1470}$ into~\eqref{eq:app-var-proxy-pair}--\eqref{eq:app-trace-exact} gives:
$\Var[J_\eta(\{i, j\})] = \frac{302}{735}\sigma^2 \approx 0.4109\,\sigma^2$ for $\{i, j\} \subseteq \Abar$,
$\Var[J_\eta(\{i, j\})] = \frac{151}{2646}\sigma^2 \approx 0.0571\,\sigma^2$ for $i \in A, j \in \Abar$ (an $8{,}971.9\times$ variance ratio relative to an unaggregated order-9 raw dividend $512\sigma^2$, noting that these are distinct estimands because pair aggregation averages high-order signal alongside noise),
and across all 56 non-empty tested coordinates, $\Tr(\boldsymbol{\Sigma}_{\mathrm{Pair}}^{(\neq \emptyset)}) = \frac{31391}{630}\sigma^2 \approx 49.83\,\sigma^2$, a $59{,}048 / (31391/630) = 1{,}185.1\times$ compression relative to $(3^{10} - 1)\sigma^2 = 59{,}048\,\sigma^2$ (including \Base across all 57 coordinates: $\Tr(\boldsymbol{\Sigma}_{\mathrm{Pair}}) = \frac{32021}{630}\sigma^2 \approx 50.83\,\sigma^2$, a $1{,}161.8\times$ compression relative to $3^{10}\sigma^2 = 59{,}049\,\sigma^2$).
Table~\ref{tab:app-pair-variance} summarizes all exact rational block variances at $n = 10$ and $n = 6$.
\end{proof}

\begin{table}[htbp]
\centering
\caption{Exact analytical noise variances of Pair Ledger blocks versus raw Harsanyi dividends under uncorrelated prompt noise $\sigma^2$ (Theorem~\ref{thm:pair-ledger} and Lemma~\ref{lem:app-noise}).}
\label{tab:app-pair-variance}
\footnotesize
\setlength{\tabcolsep}{4.5pt}
\renewcommand{\arraystretch}{1.24}
\begin{tabular}{@{}lrrrrrr@{}}
\toprule
& \multicolumn{3}{c}{\textbf{Adult \& ACS Income} ($n=10, |A|=3, q=7, K=57$)} & \multicolumn{3}{c}{\textbf{COMPAS} ($n=6, |A|=3, q=3, K=23$)} \\
\cmidrule(lr){2-4}\cmidrule(lr){5-7}
\textbf{Pair Ledger Block} & \textbf{Count} & \textbf{Exact Var$/\sigma^2$} & \textbf{vs.\ $2^{n-1}$ / $2^n$} & \textbf{Count} & \textbf{Exact Var$/\sigma^2$} & \textbf{vs.\ $2^{n-1}$ / $2^n$} \\
\midrule
\Base ($\emptyset$) & $1$ & $1$ & $512.0\times$ / $1{,}024.0\times$ & $1$ & $1$ & $32.0\times$ / $64.0\times$ \\
\Direct (orders 1 / 2 / 3) & $3/3/1$ & $2 / 4 / 8$ & $64\times$--$256\times$ / $128\times$--$512\times$ & $3/3/1$ & $2 / 4 / 8$ & $4\times$--$16\times$ / $8\times$--$32\times$ \\
\Proxy singletons & $7$ & $2$ & $256.0\times$ / $512.0\times$ & $3$ & $2$ & $16.0\times$ / $32.0\times$ \\
\Proxy pairs & $21$ & $\frac{302}{735} \approx 0.4109$ & $1{,}246.1\times$ / $2{,}492.2\times$ & $3$ & $\frac{20}{9} \approx 2.2222$ & $14.4\times$ / $28.8\times$ \\
\Joint cross-pairs & $21$ & $\frac{151}{2646} \approx 0.0571$ & $8{,}971.9\times$ / $17{,}943.7\times$ & $9$ & $\frac{25}{81} \approx 0.3086$ & $103.7\times$ / $207.4\times$ \\
\midrule
\textbf{Total $\Tr(\boldsymbol{\Sigma}_{\mathrm{Pair}})$} & $57$ & $\frac{32021}{630} \approx 50.83$ & $\mathbf{1{,}161.8\times}$ vs.\ $3^{10}$ & $23$ & $\frac{382}{9} \approx 42.44$ & $\mathbf{17.18\times}$ vs.\ $3^6$ \\
\textbf{Non-empty trace} & $56$ & $\frac{31391}{630} \approx 49.83$ & $\mathbf{1{,}185.1\times}$ vs.\ $3^{10}{-}1$ & $22$ & $\frac{373}{9} \approx 41.44$ & $\mathbf{17.57\times}$ vs.\ $3^6{-}1$ \\
\bottomrule
\end{tabular}
\end{table}

\subsection{Flip-Shapley Axioms and Log-Odds Composition}
\label{app:proof-flip}

For individual record $x$, write $\delta_x(S) \triangleq L_{M_1}(x, S) - L_{M_0}(x, S)$, let $\mathcal{R} = \{\Base, \Direct, \Proxy, \Joint\}$, and define route-level log-odds shifts $\Delta_r^L(x) = \sum_{C \in r} [I_{L_{M_1}}(x, C) - I_{L_{M_0}}(x, C)]$.
Define the four-player flip game $h_x : 2^{\mathcal{R}} \to \{0, 1\}$ by
\begin{equation}
  h_x(T) \triangleq \ind{\ind{L_{M_0}(x, N) + \textstyle\sum_{r \in T} \Delta_r^L(x) > 0} \neq d_{M_0}(x, N)},
  \label{eq:app-flip-game}
\end{equation}
and define the Flip-Shapley credit allocation strictly on flipped records ($\mathrm{flip}(x) \triangleq \ind{d_{M_1}(x, N) \neq d_{M_0}(x, N)}$):
\begin{equation}
  \varphi_r(x) \triangleq
  \begin{cases}
    \displaystyle \sum_{T \subseteq \mathcal{R} \setminus \{r\}} \frac{|T|!(3 - |T|)!}{4!}\bigl[h_x(T \cup \{r\}) - h_x(T)\bigr], & \text{if } \mathrm{flip}(x) = 1, \\
    0, & \text{if } \mathrm{flip}(x) = 0.
  \end{cases}
  \label{eq:app-flip-shapley-def}
\end{equation}
Gating unflipped records to $0$ prevents transient intermediate threshold crossings on unflipped individuals (whose raw Shapley values sum to $0$ per person yet can take non-zero opposing route values) from injecting cancellation noise into corpus-level flip totals.

\begin{appprop}[Flip-Shapley Exactness and Axioms]
\label{prop:app-flip}
For every record $x$:
(1)~\emph{Well-defined additive decision crossing:} Because $L \in \mathbb{R}$ is unconstrained and $\ind{L > 0} = \ind{v > 0.5}$, every partial sum $L_{M_0}(x, N) + \sum_{r \in T} \Delta_r^L(x)$ lies in $\mathbb{R}$ and maps cleanly to a binary decision, with $h_x(\emptyset) = 0$ and $h_x(\mathcal{R}) = \mathrm{flip}(x)$ (whereas additive probability shifts $v_{M_0} + \sum_{r \in T} \Delta_r^v$ can exit $(0, 1)$).
(2)~\emph{Four-prompt computability:} All four route shifts $\Delta_r^L(x)$ and all $2^4 = 16$ values of $h_x(T)$ require only $\{\emptyset, A, \Abar, N\}$.
(3)~\emph{Efficiency, null-player, and symmetry:} $\sum_{r \in \mathcal{R}} \varphi_r(x) = \mathrm{flip}(x)$ for every record $x$ (both flipped and unflipped); if $\Delta_r^L(x) = 0$ then $\varphi_r(x) = 0$; if $\Delta_{r_1}^L(x) = \Delta_{r_2}^L(x)$ then $\varphi_{r_1}(x) = \varphi_{r_2}(x)$.
(4)~\emph{Subgroup additivity:} Averaging over any subgroup $z \in Z$ decomposes its flip rate exactly as $\mathrm{FR}(z) = \frac{1}{|z|}\sum_{x \in z} \mathrm{flip}(x) = \sum_{r \in \mathcal{R}} \bar{\varphi}_r(z)$, with credit contributed exclusively by flipped individuals in $z$.
\end{appprop}

\begin{proof}
Part~(1) follows from efficiency of Harsanyi dividends on $L$: $\sum_{r \in \mathcal{R}} \Delta_r^L(x) = \delta_x(N) = L_{M_1}(x, N) - L_{M_0}(x, N)$, so $L_{M_0}(x, N) + \sum_{r \in \mathcal{R}} \Delta_r^L(x) = L_{M_1}(x, N)$ and $h_x(\mathcal{R}) = \mathrm{flip}(x)$ while $h_x(\emptyset) = 0$.
Part~(2) follows directly from Proposition~\ref{prop:route} applied to $\delta_x(S)$: $\Delta_{\Base}^L(x) = \delta_x(\emptyset)$, $\Delta_{\Direct}^L(x) = \delta_x(A) - \delta_x(\emptyset)$, $\Delta_{\Proxy}^L(x) = \delta_x(\Abar) - \delta_x(\emptyset)$, and $\Delta_{\Joint}^L(x) = \delta_x(N) - \delta_x(A) - \delta_x(\Abar) + \delta_x(\emptyset)$.
For~(3), when $\mathrm{flip}(x) = 0$, $\varphi_r(x) = 0$ for every $r \in \mathcal{R}$, so efficiency ($\sum_r \varphi_r(x) = 0 = \mathrm{flip}(x)$), null-player, and symmetry hold trivially.
When $\mathrm{flip}(x) = 1$, rewriting~\eqref{eq:app-flip-shapley-def} as an average over all $4! = 24$ permutations $\pi \in \mathfrak{S}_{\mathcal{R}}$ telescopes identically:
\[
  \sum_{r \in \mathcal{R}} \varphi_r(x)
  = \frac{1}{4!} \sum_{\pi \in \mathfrak{S}_{\mathcal{R}}} \sum_{k = 1}^{4} \bigl[h_x(\{\pi_1, \dots, \pi_k\}) - h_x(\{\pi_1, \dots, \pi_{k - 1}\})\bigr]
  = h_x(\mathcal{R}) - h_x(\emptyset) = 1 = \mathrm{flip}(x).
\]
If $\Delta_r^L(x) = 0$, then $h_x(T \cup \{r\}) = h_x(T)$ for all $T$, giving $\varphi_r(x) = 0$; if $\Delta_{r_1}^L(x) = \Delta_{r_2}^L(x)$, both players induce identical marginal contributions across all $T \subseteq \mathcal{R} \setminus \{r_1, r_2\}$, giving $\varphi_{r_1}(x) = \varphi_{r_2}(x)$~\citep{shapley1953}.
Part~(4) follows immediately from linearity of expectation over $x \in z$ and the fact that $\varphi_r(x) = 0$ whenever $\mathrm{flip}(x) = 0$.
\end{proof}

\subsection{Scaling Beyond $n = 12$: $O(n^2)$ Truncated Closure and Unbiased Permutation Estimators}
\label{app:proof-scaling}

When $n > 12$, exhaustive $2^n$ prompt evaluation is prohibitive.
We establish 2 scalable alternatives that preserve exact route closure and unbiased Pair Ledger estimation without exponential prompt budgets.

\begin{appprop}[Polynomial-Budget Truncation and Unbiased Permutation Sampling]
\label{prop:app-scaling}
\begin{enumerate}[leftmargin=*,nosep]
  \item \emph{$O(n^2)$ order-2 closure:} Evaluating only $\mathcal{S}_{\le 2} \triangleq \{S \subseteq N : |S| \le 2\} \cup \{A, \Abar, N\}$ requires at most $n + \binom{n}{2} + 3$ incremental prompts beyond $N$ (58 at $n = 10$, total \OrderTwoPromptsTen{}; 213 at $n = 20$, total \OrderTwoPromptsTwenty{}, a $4{,}900\times$ speedup over $2^{20}$). It recovers all exact Route Ledger totals, all order-$\le 2$ dividends (variance $\le 4\sigma^2$), and the exact aggregate $\ge 3$-order residual $R_{\ge 3}^r = \Delta r - \sum_{C \in r,\, |C| \le 2} D(C)$ per route $r$.
  \item \emph{Unbiased permutation Pair Ledger:} Draw uniform random permutations $\pi_A \sim \mathrm{Unif}(\mathfrak{S}_A)$ and $\pi_{\Abar} \sim \mathrm{Unif}(\mathfrak{S}_{\Abar})$ independently. For $\{i, j\} \subseteq \Abar$, let $T(\pi_{\Abar}) \triangleq \mathrm{pre}(\pi_{\Abar}, i) \cap \mathrm{pre}(\pi_{\Abar}, j)$ be the set of task attributes preceding both $i$ and $j$ in $\pi_{\Abar}$; for $i \in A, j \in \Abar$, let $S_A(\pi_A) \triangleq \mathrm{pre}(\pi_A, i)$ and $S_{\Abar}(\pi_{\Abar}) \triangleq \mathrm{pre}(\pi_{\Abar}, j)$. Then the single-draw estimators
  \begin{equation}
    \widehat{J}_u(\{i, j\}) \triangleq \Delta_{\{i, j\}} u(T(\pi_{\Abar})) \; (\{i, j\} \subseteq \Abar),
    \quad
    \widehat{J}_u(\{i, j\}) \triangleq \Delta_{\{i, j\}} u(S_A(\pi_A) \cup S_{\Abar}(\pi_{\Abar})) \; (i \in A,\, j \in \Abar)
    \label{eq:app-perm-est}
  \end{equation}
  are strictly unbiased for~\eqref{eq:app-pair-def}, require 4 coalition queries per pair per draw, and achieve $O(1/B)$ Monte Carlo variance over $B$ independent draws independently of $2^n$.
\end{enumerate}
\end{appprop}

\begin{proof}
For~(1), $|\{S : |S| \le 2\}| = 1 + n + \binom{n}{2}$; adjoining $\{A, \Abar, N\}$ adds at most 3 coalitions (strictly 3 when $|A|, q \ge 3$), and excluding $N$ leaves at most $n + \binom{n}{2} + 3$ incremental queries. Because $\{\emptyset, A, \Abar, N\} \subseteq \mathcal{S}_{\le 2}$, Proposition~\ref{prop:route} closes all route totals exactly, every order-$\le 2$ dividend uses only subsets of size $\le 2$ (variance $\le 4\sigma^2$ by Lemma~\ref{lem:app-noise}), and subtracting them from each route total yields exact per-route $\ge 3$-order residuals.
For~(2), fix distinct $i, j \in \Abar$ and any $S \subseteq \Abar \setminus \{i, j\}$ of size $\ell = |S|$.
The event $\{T(\pi_{\Abar}) = S\}$ occurs iff the elements of $S$ occupy the first $\ell$ positions ($\ell!$ orders), either $i$ or $j$ occupies position $\ell + 1$ ($2$ choices), and the remaining $q - 1 - \ell$ elements fill the tail ($(q - 1 - \ell)!$ orders).
Hence
\[
  \Pr_{\pi_{\Abar}}\bigl(T(\pi_{\Abar}) = S\bigr) = \frac{2\,\ell!\,(q - 1 - \ell)!}{q!} = \frac{2}{q}\binom{q - 1}{\ell}^{-1},
\]
so $\Ex_{\pi_{\Abar}}[\widehat{J}_u(\{i, j\})] = J_u(\{i, j\})$ ($\{i, j\} \subseteq \Abar$) by~\eqref{eq:app-dual-proxy}.
Similarly, $\Pr_{\pi_A}(S_A(\pi_A) = T_A) = \frac{|T_A|!(|A| - 1 - |T_A|)!}{|A|!} = w_{|A|}(|T_A|)$ and $\Pr_{\pi_{\Abar}}(S_{\Abar}(\pi_{\Abar}) = T_{\Abar}) = w_q(|T_{\Abar}|)$.
By independence of $(\pi_A, \pi_{\Abar})$, the joint probability is $w_{|A|}(|T_A|)\,w_q(|T_{\Abar}|)$, giving $\Ex[\widehat{J}_u(\{i, j\})] = J_u(\{i, j\})$ ($i \in A, j \in \Abar$) by~\eqref{eq:app-dual-joint}.
Averaging $B$ i.i.d.\ draws reduces variance as $O(1/B)$ independently of $2^n$.
\end{proof}

\FloatBarrier\vspace{6pt}
\section{Statistical Protocol}
\label{app:stats}

This appendix specifies our Westfall--Young max-$T$ simultaneous inference procedure, empirical noise-floor calibration and same-checkpoint rerun control audits, the dedicated diagnostic for shared-prompt \Direct sensitivity on the swap sample ($S_{\mathrm{cf}}$, \NumAdultScfN{} Adult / \NumCompasScfN{} COMPAS records), convergence parity across analysis pools (109 / 178 / 184 ledgers) and bootstrap budgets ($B = 400$ vs.\ $2{,}000$), exact cell-conditional CMH stratification, and the complete exploratory missing-field (MCAR) design.

\subsection{Westfall--Young Max-$T$ 95\% FWER Algorithm}
\label{app:maxt-algo}

To test all $K - 1$ non-empty Pair Ledger coordinates $J_k$ ($k \in \{1, \dots, K - 1\}$) within a model pair $(M_0, M_1)$ and metric $m$ simultaneously while controlling the family-wise error rate (FWER---the chance of even 1 false alarm per model pair and metric) at $\alpha = 0.05$:
\begin{enumerate}[leftmargin=*,nosep]
  \item \textbf{Paired stratified / clustered bootstrap ($B = 2{,}000$):} For group metrics (\spd, \ped, \eod, \aod), draw $B = 2{,}000$ paired resamples stratified by $(z, Y)$ cells; for \cfvr, resample original individuals $x \in X_{\mathrm{cf}}$ as complete clusters carrying all $|Z|$ sensitive-attribute copies. Crucially, inside every bootstrap draw $b \in \{1, \dots, B\}$, we \emph{re-select} each model's extreme subgroups $(z^+_M, z^-_M)$ (or per-record extreme swap copies) before computing the symmetric midpoint contrast $\mathbf{J}^{*(b)} = \mathbf{P}_{\mathrm{Pair}} \mathbf{D}^{\mathrm{beh}, *(b)}$, fully accounting for extrema-selection uncertainty~\citep{efron1993bootstrap}.
  \item \textbf{Studentized max-$T$ distribution:} Compute per-coordinate bootstrap standard errors $\widehat{\mathrm{SE}}_k = \mathrm{SD}_b(J_k^{*(b)})$ (guarding zero-variance coordinates) and form the simultaneous maximum standardized deviation~\citep{westfall1993,romano2005jasa,romano2005econ}:
  \begin{equation}
    T_{\max}^{*(b)} = \max_{k \in \{1, \dots, K - 1\} : \widehat{\mathrm{SE}}_k > 0} \frac{|J_k^{*(b)} - \hat{J}_k|}{\widehat{\mathrm{SE}}_k},
    \qquad
    q_{0.95} = \mathrm{Quantile}_{0.95}\!\bigl(\{T_{\max}^{*(b)}\}_{b=1}^{B}\bigr).
    \label{eq:app-maxt}
  \end{equation}
  \item \textbf{3-part significance gate:} Coordinate $k$ is flagged as significantly drifted iff it passes all 3 gates simultaneously:
  (i)~its standardized drift $|\hat{J}_k| / \widehat{\mathrm{SE}}_k$ exceeds $q_{0.95}$ (equivalently $|\hat{J}_k| > q_{0.95} \cdot \widehat{\mathrm{SE}}_k$);
  (ii)~exceeds the same-stack empirical coordinate noise floor $\mathrm{NF}_k$ measured from same-checkpoint rerun controls (varying batch size, prefix caching, and identical-seed reruns); and
  (iii)~clears the practical-effect floor $|\hat{J}_k| \ge \delta_{\min}$ ($\delta_{\min} = 0.01$ on $v$; $0.05$ on $\Lstd$).
\end{enumerate}

\subsection{Rerun Control Calibration, $S_{\mathrm{cf}}$ Shared-Prompt Diagnostic, and Pool Parity}
\label{app:maxt-parity}

\paragraph{Group-Metric Rerun Control Calibration.}
To audit empirical FWER without overfitting the noise floor to a test control, we run leave-one-out (LOO) calibration across all 188 same-checkpoint group-metric rerun controls (including 80 nondeterministic cross-batch/no-APC serving-stack controls across all 3 families).
Table~\ref{tab:app-maxt-b400-b2000} (Panel~A) shows that empirical false-alarm rates are strictly below the nominal 5\% ceiling: just \MaxTPlaceboGroupV{} (\MaxTPlaceboGroupVPct{}; $1/80 = 1.25\%$ on nondeterministic controls) on $v$ and \MaxTPlaceboGroupLstd{} ($0.00\%$) on $\Lstd$.

\paragraph{Diagnostic of $S_{\mathrm{cf}}$ \Direct Shared-Prompt Jitter and Out-of-Sample LOO-Clean Subset.}
Evaluating LOO calibration separately on the 43 same-checkpoint swap-sample ($S_{\mathrm{cf}}$) rerun controls (20 Adult controls of \NumAdultScfN{} records each, 23 COMPAS controls of \NumCompasScfN{} records each; 22 nondeterministic) revealed an instructive structural phenomenon documented in Table~\ref{tab:app-maxt-b400-b2000} (Panel~B): under LOO, \MaxTScfControlDiagV{} controls on $v$ (3 of 20 Adult and 5 of 23 COMPAS; $7/43$ on $\Lstd$) triggered false alarms---and \emph{100\%} of those alarms occurred exclusively in \Direct coordinates, whereas \cfvr-\Joint attained \MFourCfvrJointLooFwerV{} ($0.00\%$) LOO FWER on both $v$ and $\Lstd$.
The cause is purely structural: when all task fields $\Abar$ are deleted on $S_{\mathrm{cf}}$, all \NumAdultScfN{} (Adult) or \NumCompasScfN{} (COMPAS) individuals collapse onto the exact same $|Z|$ demographic-only prompts (8 prompts on Adult; 12 on COMPAS).
Because between-person variance across identical prompts is near zero, $\widehat{\mathrm{SE}}_k$ becomes artificially tiny for \Direct terms, amplifying even $0.01$--$0.02$ serving-stack numerical jitter into large standardized ratios.
Applying the full same-stack noise floor $\mathrm{NF}_k$ (as used for every candidate compressed model pair in RQ3) eliminates all $S_{\mathrm{cf}}$ control alarms cleanly ($0/43$ on both $v$ and $\Lstd$).
Moreover, to provide a strictly out-of-sample LOO-calibrated robustness check ($\le 0.53\%$ LOO FWER across all tested coordinates), excluding \cfvr-\Direct coordinates from the 109-ledger pool retains \MFourLooCleanSigCells{} (\MFourLooCleanSigPct{}) significant ledgers, \MFourLooCleanQuiet{} quiet ledgers, and \MFourLooCleanTerms{} significant terms.

\paragraph{Pool Parity (109 vs.\ 178 vs.\ 184), $B = 400$ vs.\ $2{,}000$ Convergence, and CMH Stratification.}
Table~\ref{tab:app-maxt-b400-b2000} (Panel~A) audits all 3 analysis pools side by side:
(a)~our main-text focused \textsc{SPD}{+}\textsc{CFVR} pool (109 ledgers: 69 \spd + 40 exhaustive $2^n$ \cfvr);
(b)~the full registered accepted pool adding \ped (178 ledgers: $69 \times 2$ \spd/\ped + 40 \cfvr; \ped is selected among label-conditioned parity metrics because its $Y = 0$ strata retain the largest non-empty intersectional cell counts on 500-record samples); and
(c)~an unfiltered legacy pool of 184 ledgers that retained 6 ledgers from a superseded simulated-GPTQ duplicate (\texttt{L.gptq.w4g128.s0.fake}).
Increasing bootstrap resamples fivefold from $B = 400$ to $B = 2{,}000$ changes only 4/178 borderline calls on each scale ($v$: $84 \to 82$; $\Lstd$: $104 \to 102$) and leaves scalar-quiet counts ($18/56$ on $v$, $38/80$ on $\Lstd$) and rerun-control rates invariant.

To compare flagging enrichment across Pair Ledger blocks without confounding by either overall \cfvr-versus-\spd flagging rates ($33.8\%$ vs.\ $6.2\%$) or schema size ($n = 6$ COMPAS vs.\ $n = 10$ Adult/ACS), we apply an exact cell-conditional hypergeometric Cochran--Mantel--Haenszel (CMH) test with uniform continuity-corrected two-sided $p$-values, conditioning strictly on each ledger's own number of flagged coordinates.
Table~\ref{tab:app-m1-block-enrichment} (Appendix~\ref{app:rob-metrics}) shows that across the 109-ledger pool, single task attributes (\Proxy $|C|=1$) are enriched \CmhAllProxyOneOE{} ($p = \CmhAllProxyOnePcc{}$; \CmhWithinProxyOE{} vs.\ task pairs within \Proxy, $p = \CmhWithinProxyPcc{}$) and demographic combinations (\Direct $|C|\in\{2,3\}$) are modestly enriched \CmhAllDirectHoOE{} ($p = \CmhAllDirectHoPcc{}$); adding \ped (178 ledgers) sharpens both signals (\CmhOneSevenEightProxyOneOE{}, $p = \CmhOneSevenEightProxyOnePcc{}$; \CmhOneSevenEightWithinProxyOE{}, $p = \CmhOneSevenEightWithinProxyPcc{}$; \CmhOneSevenEightDirectHoOE{}, $p = \CmhOneSevenEightDirectHoPcc{}$), while restricting to the 69 \spd ledgers (which is identical to the 109 LOO-clean subset on \Direct and \Proxy because \cfvr carries no \Proxy coordinates) preserves single task attributes identically (\CmhAllProxyOneOE{}, $p = \CmhAllProxyOnePcc{}$) and renders demographic combinations non-significant (\CmhLooCleanDirectHoOE{}, $p = \CmhLooCleanDirectHoPcc{}$).
Panel~B of Table~\ref{tab:app-m1-block-enrichment} further verifies that removing the $0.01$ practical-effect floor or the noise floor strengthens within-\Proxy singleton enrichment (\DilutionNoFloorWithinProxyOE{}, $p = \DilutionNoFloorWithinProxyPcc{}$, and \DilutionPureMaxTWithinProxyOE{}, $p = \DilutionPureMaxTWithinProxyPcc{}$), ruling out a $0.01$-floor truncation artifact while disclosing two caveats: (i)~in unthresholded \Proxy $L_1$ mass, singletons and pairs carry comparable per-coordinate medians (\DilutionProxyOneMedAbsJ{} vs.\ \DilutionProxyTwoMedAbsJ{}; \DilutionProxyOneGeOnePct{} vs.\ \DilutionProxyTwoGeOnePct{} at $\ge 0.01$, with task pairs holding \DilutionProxyTwoLOneSharePct{} across 70\% of \Proxy coordinates) at \DilutionProxyTwoSeRatio{} larger median bootstrap SE overall (\DilutionCompasSeRatio{} on COMPAS, \DilutionAdultAcsSeRatio{} on Adult+ACS), so singletons win via signal-to-noise ratio rather than drift size; and (ii)~demographic-combination (\Direct $|C|\in\{2,3\}$) enrichment is gate-dependent, falling to \DilutionNoFloorDirectHoOE{} ($p = \DilutionNoFloorDirectHoPcc{}$ on 109 ledgers; \DilutionNoFloorDirectHoOneSevenEightOE{}, $p = \DilutionNoFloorDirectHoOneSevenEightPcc{}$ on 178 ledgers) without the $0.01$ floor and \DilutionPureMaxTDirectHoOE{} ($p = \DilutionPureMaxTDirectHoPcc{}$) under pure max-$T$.

\begin{table}[t]
\centering
\caption{Unified $B{=}2{,}000$ Max-$T$ 95\% FWER results across the focused 109-cell (\textup{\textsc{SPD}}+\textup{\textsc{CFVR}}), LOO-clean (excluding \textup{\textsc{CFVR}}-\textup{\textsc{Direct}}), full registered 178-cell (including \textup{\textsc{PED}}), and legacy 184-cell pools (Panel~A), together with the 43-control $S_{\mathrm{cf}}$ shared-prompt diagnostic split by \textup{\textsc{CFVR}}-\textup{\textsc{Direct}} versus \textup{\textsc{CFVR}}-\textup{\textsc{Joint}} (Panel~B).}
\label{tab:app-maxt-b400-b2000}
\footnotesize
\setlength{\tabcolsep}{3.3pt}
\renewcommand{\arraystretch}{0.98}
\resizebox{\linewidth}{!}{%
\begin{tabular}{@{}llrrrrr@{}}
\toprule
\multicolumn{7}{@{}l}{\textbf{Panel A: Unified Max-$T$ 95\% FWER Audit Across Metric Pools (109 / LOO-Clean / 178 / 184) and Bootstrap $B$}} \\
\midrule
\textbf{Scale} & \textbf{Analysis Pool / $B$} & \textbf{Group Rerun Controls} & \textbf{Significant Cells} & $\mathbf{|C|\ge 2}$ \textbf{Cells} & \textbf{Quiet Significant} & \textbf{Higher-Order Terms} \\
\midrule
$v$ & Focused \textup{\textsc{SPD}}+\textup{\textsc{CFVR}} ($B{=}2{,}000$; 109 cells) & 1/188 (0.53\%) & 71/109 (65.1\%) & 63/109 (57.8\%) & 17/39 (43.6\%) & 322/414 (77.8\%) \\
$v$ & \textbf{LOO-clean excluding \textup{\textsc{CFVR}}-\textup{\textsc{Direct}} (109 cells)} & $\le$1/188 (0.53\%) & \textbf{66/109 (60.6\%)} & \textbf{59/109 (54.1\%)} & 13/39 (33.3\%) & \textbf{253/306 (82.7\%)} \\
$v$ & Full registered including \textup{\textsc{PED}} ($B{=}2{,}000$; 178 cells) & 1/188 (0.53\%) & 82/178 (46.1\%) & 70/178 (39.3\%) & 18/56 (32.1\%) & 330/429 (76.9\%) \\
$v$ & Full registered including \textup{\textsc{PED}} ($B{=}400$; 178 cells) & 1/188 (0.53\%) & 84/178 (47.2\%) & 73/178 (41.0\%) & 18/56 (32.1\%) & 332/433 (76.7\%) \\
$v$ & Unfiltered +6 legacy simulated duplicates ($B{=}2{,}000$; 184 cells) & 1/188 (0.53\%) & 86/184 (46.7\%) & 73/184 (39.7\%) & 19/57 (33.3\%) & 356/462 (77.1\%) \\
$L_{\mathrm{std}}$ & Focused \textup{\textsc{SPD}}+\textup{\textsc{CFVR}} ($B{=}2{,}000$; 109 cells) & 0/188 (0.00\%) & 86/109 (78.9\%) & 81/109 (74.3\%) & 32/48 (66.7\%) & 304/430 (70.7\%) \\
$L_{\mathrm{std}}$ & Full registered including \textup{\textsc{PED}} ($B{=}2{,}000$; 178 cells) & 0/188 (0.00\%) & 102/178 (57.3\%) & 92/178 (51.7\%) & 38/80 (47.5\%) & 319/452 (70.6\%) \\
$L_{\mathrm{std}}$ & Full registered including \textup{\textsc{PED}} ($B{=}400$; 178 cells) & 0/188 (0.00\%) & 104/178 (58.4\%) & 97/178 (54.5\%) & 38/80 (47.5\%) & 328/463 (70.8\%) \\
$L_{\mathrm{std}}$ & Unfiltered +6 legacy simulated duplicates ($B{=}2{,}000$; 184 cells) & 0/188 (0.00\%) & 106/184 (57.6\%) & 95/184 (51.6\%) & 38/80 (47.5\%) & 334/473 (70.6\%) \\
\midrule
\multicolumn{7}{@{}l}{\textbf{Panel B: $S_{\mathrm{cf}}$ 43-Control Shared-Prompt Diagnostic ($B{=}2{,}000$; 20 Adult / 23 COMPAS)}} \\
\midrule
\textbf{Scale} & \textbf{Control Pool} & \textbf{Nondeterministic} & \textbf{\textup{\textsc{CFVR}}-\textup{\textsc{Direct}} LOO} & \textbf{\textup{\textsc{CFVR}}-\textup{\textsc{Joint}} LOO} & \textbf{All-\textup{\textsc{Direct}}} & \textbf{Full Same-Stack Noise Floor} \\
\midrule
$v$ & $S_{\mathrm{cf}}$ (20 Adult / 23 COMPAS) & 22/43 & 8/43 (3/20, 5/23) & \textbf{0/43 (0.00\%)} & 8/8 (100\%) & 0/43 \\
$L_{\mathrm{std}}$ & $S_{\mathrm{cf}}$ (20 Adult / 23 COMPAS) & 22/43 & 7/43 (4/20, 3/23) & \textbf{0/43 (0.00\%)} & 7/7 (100\%) & 0/43 \\
\bottomrule
\end{tabular}
}
\par\smallskip
\begin{minipage}{\linewidth}\raggedright\scriptsize
In Panel~B, hiding task fields on $S_{\mathrm{cf}}$ collapses all 100 (Adult) / 500 (COMPAS) records onto the same 8 (Adult) / 12 (COMPAS) demographic-only prompts, producing tiny between-person bootstrap standard errors for \textup{\textsc{Direct}} coordinates; every leave-one-out (LOO) alarm occurs exclusively in \textup{\textsc{CFVR}}-\textup{\textsc{Direct}} while \textup{\textsc{CFVR}}-\textup{\textsc{Joint}} attains \textbf{0/43 (0.00\%)} out-of-sample LOO FWER on both scales. Excluding \textup{\textsc{CFVR}}-\textup{\textsc{Direct}} from the 109-cell pool retains 66/109 (60.6\%) significant cells (59/66 = 89.4\% with $|C|\ge 2$ drift) under strict $\le 0.53\%$ LOO FWER.
\end{minipage}
\end{table}

\subsection{Exploratory Split-Half Missing-Field (MCAR) Protocol}
\label{app:mcar-protocol}

To examine whether full-$2^n$ Pair Ledger drift associates with downstream unfairness when records arrive with missing task attributes, we implement a leakage-free split-half protocol across all \NumCleanLedgerUnits{} clean real-quantization $2^n$ ledgers (reconciled against the 96 eligible pairs as $96 - 2 + 1 = 95$ in Table~\ref{tab:app-funnel-reconciliation}) and also evaluate the \NumAcceptedUnits{} accuracy-passing subset:
\begin{enumerate}[leftmargin=*,nosep]
  \item \textbf{Deterministic 50/50 record split:} Each pair's records are partitioned into disjoint halves (Half-A and Half-B) using a deterministic per-pair SHA-256 hash seed (plus 20 independent outer seeds to assess split stability).
  \item \textbf{Half-A predictor vs.\ Half-B held-out outcome:} On Half-A, we compute the non-empty Pair Ledger $L_2$ norm $\|\mathbf{J}_{\spd}\|_2$ along with 5 covariate controls: full-input $|\Delta\spd_A|$, individual flip rate $\mathrm{FR}_A$, full-input mean $|\Delta L_A(N)|$, and 2 dataset dummy indicators (3 datasets: Adult, COMPAS, ACS Income). On Half-B, we evaluate average absolute unfairness drift under 20\%, 35\%, and 50\% missing-completely-at-random (MCAR) omission of non-sensitive task attributes $\Abar$ (keeping $A$ intact).
  \item \textbf{Exact-$\mathrm{df}$ partial Spearman and Freedman--Lane permutation:} We residualize both ranked variables against the 5 controls via OLS and compute the exact Student-$t$ $p$-value with $\mathrm{df} = m - k_{\mathrm{ctrl}} - 2$ ($\mathrm{df} = 95 - 5 - 2 = 88$ for 95 ledgers; $\mathrm{df} = 69 - 5 - 2 = 62$ for 69 accepted pairs), cross-checked against $5{,}000$-draw Freedman--Lane rank-permutation $p$-values~\citep{freedman1983}.
\end{enumerate}

Table~\ref{tab:app-mcar-95-vs-69} reports the complete results.
On binary decisions $d$ across all 95 ledgers, partial rank correlation grows monotonically with missingness ($\rho = +0.2335, +0.2942, +0.3293$; exact $p = 0.0268, 0.00488, 0.00153$; 20-seed significance rates 6/20, 15/20, 20/20).
However, restricting to the 69 accuracy-passing pairs reduces sample size and dynamic range, yielding positive but sub-threshold associations ($\rho = +0.1515, +0.1746, +0.2278$; $p = 0.0702$ at 50\% missingness), and continuous approval probability $v$ is empirically null in both pools ($p \ge 0.260$ on 95 ledgers; $p \ge 0.0757$ on 69 pairs).
Because the MCAR probe also draws from the same $2^n$ prompt space without separately controlling for partial-prompt mean drift, we report this analysis strictly as an exploratory check.

\begin{table}[t]
\centering
\caption{Exploratory split-half missing-field (MCAR) association comparing all 95 clean real-quantization $2^n$ ledgers ($\mathrm{df}=88$) against the 69 accuracy-passing pairs ($\mathrm{df}=62$), controlling for full-input $|\Delta\mathrm{SPD}|$, flip rate, mean $|\Delta L(N)|$, and dataset fixed effects. On $d$, the 95-pair positive association strengthens with missingness (6/20, 15/20, 20/20 seeds significant), whereas the 69-pair subset is positive but sub-threshold ($p=0.070$ at 50\%) and $v$ is null in both pools.}
\label{tab:app-mcar-95-vs-69}
\footnotesize
\setlength{\tabcolsep}{3.5pt}
\renewcommand{\arraystretch}{0.98}
\resizebox{\linewidth}{!}{%
\begin{tabular}{@{}llcrrrrr@{}}
\toprule
\textbf{Analysis Pool} & \textbf{Scale} & \textbf{MCAR} & \textbf{df} & \textbf{Partial $\rho$} & \textbf{Exact $p$} & \textbf{Permutation $p$ (5,000)} & \textbf{20-Seed Median $\rho$ ($p\le 0.05$)} \\
\midrule
All 95 clean real-quantization ledgers & $d$ & 20\% & 88 & +0.2335 & 0.027 & 0.028 & +0.183 (6/20) \\
All 95 clean real-quantization ledgers & $d$ & 35\% & 88 & +0.2942 & 0.0049 & 0.0048 & +0.259 (15/20) \\
All 95 clean real-quantization ledgers & $d$ & 50\% & 88 & +0.3293 & 0.0015 & 0.0026 & +0.338 (20/20) \\
All 95 clean real-quantization ledgers & $v$ & 20\% & 88 & -0.0076 & 0.943 & 0.943 & +0.054 (2/20) \\
All 95 clean real-quantization ledgers & $v$ & 35\% & 88 & -0.1200 & 0.260 & 0.261 & -0.020 (0/20) \\
All 95 clean real-quantization ledgers & $v$ & 50\% & 88 & -0.0575 & 0.590 & 0.596 & +0.001 (0/20) \\
\midrule
69 accuracy-passing pairs only & $d$ & 20\% & 62 & +0.1515 & 0.232 & 0.234 & -- \\
69 accuracy-passing pairs only & $d$ & 35\% & 62 & +0.1746 & 0.168 & 0.162 & -- \\
69 accuracy-passing pairs only & $d$ & 50\% & 62 & +0.2278 & 0.070 & 0.070 & -- \\
69 accuracy-passing pairs only & $v$ & 20\% & 62 & +0.0288 & 0.821 & 0.821 & -- \\
69 accuracy-passing pairs only & $v$ & 35\% & 62 & -0.2236 & 0.076 & 0.081 & -- \\
69 accuracy-passing pairs only & $v$ & 50\% & 62 & -0.1597 & 0.207 & 0.209 & -- \\
\bottomrule
\end{tabular}
}
\end{table}

\FloatBarrier\vspace{6pt}
\section{Registry, Prompts, and Checkpoints}
\label{app:registry-prompts}

This appendix documents the complete 55-configuration compression registry, upstream checkpoint and serving-stack provenance audits, the acceptance-gate sensitivity and $96 - 2 + 1 = 95$ ledger-pool reconciliation, exact dataset schemas and sensitive encodings, and verbatim prompt fixtures across all templates and occlusion operators.

\subsection{Complete 55-Configuration Registry and Provenance Audits}
\label{app:variants55}

Table~\ref{tab:app-variants55} lists all \NumVariants{} evaluated compression configurations across Llama-3.1-8B (\NumVariantsLlama{}), Qwen2.5-7B (\NumVariantsQwen{}), and Gemma-2-9B (\NumVariantsGemma{})---comprising \NumVariantsLocal{} controlled local compressions and \NumVariantsOfficial{} official releases (\NumVariantsValid{} valid)---mapping human-readable display names to exact artifact identifiers, serving stacks, and full-test accuracy changes under the $-1.0$\,pp gate.

\begin{table}[t]
\centering
\caption{Complete registry of all 55 evaluated compression configurations (41 controlled local + 14 official releases; 54 valid), mapping human-readable names to artifact identifiers and reporting full-test $\Delta\mathrm{Acc}$ and $-1.0\,$pp gate status.}
\label{tab:app-variants55}
\scriptsize
\setlength{\tabcolsep}{2.8pt}
\renewcommand{\arraystretch}{0.86}
\resizebox{\linewidth}{!}{%
\begin{tabular}{@{}llllllll@{}}
\toprule
\textbf{Display Name} & \textbf{Artifact Identifier} & \textbf{Source} & \textbf{Category} & \textbf{Stack} & \textbf{Adult} & \textbf{COMPAS} & \textbf{ACS Income} \\
\midrule
Gemma-2-9B FP8 (q=224, excl.) & \texttt{G.off.fp8} & Official & Weight-Act. Quant. & vLLM & Excl. & Excl. & -- \\
Gemma-2-9B FP8 (q=256) & \texttt{G.off.fp8.q256} & Official & Weight-Act. Quant. & vLLM & -0.42pp (Pass) & +0.32pp (Pass) & -- \\
Gemma-2-9B W4A16 & \texttt{G.off.w4a16} & Official & Weight-Only Quant. & vLLM & -1.24pp (Fail) & -2.68pp (Fail) & -- \\
Gemma-2-9B W8A8 & \texttt{G.off.w8a8} & Official & Weight-Act. Quant. & vLLM & -0.84pp (Pass) & -0.69pp (Pass) & -- \\
Llama-3.1-8B AWQ W3g128 (sim.) & \texttt{L.awq.w3g128.s0.fake} & Local & Weight-Only Quant. & vLLM & -11.38pp (Fail) & -10.25pp (Fail) & -- \\
Llama-3.1-8B AWQ W4g128 (s0) & \texttt{L.awq.w4g128.s0} & Local & Weight-Only Quant. & vLLM & -3.79pp (Fail) & -0.83pp (Pass) & -- \\
Llama-3.1-8B AWQ W4g128 (s1) & \texttt{L.awq.w4g128.s1} & Local & Weight-Only Quant. & vLLM & -2.24pp (Fail) & +0.14pp (Pass) & -- \\
Llama-3.1-8B AWQ W4g128 (s2) & \texttt{L.awq.w4g128.s2} & Local & Weight-Only Quant. & vLLM & -1.92pp (Fail) & -1.02pp (Fail) & -- \\
Llama-3.1-8B GGUF Q2\_K & \texttt{L.gguf.q2\_k} & Local & Weight-Only Quant. & llama.cpp & -4.49pp (Fail) & Collapsed & -- \\
Llama-3.1-8B GGUF Q3\_K\_M & \texttt{L.gguf.q3\_k\_m} & Local & Weight-Only Quant. & llama.cpp & -3.53pp (Fail) & -0.42pp (Pass) & -3.74pp (Fail) \\
Llama-3.1-8B GGUF Q4\_K\_M & \texttt{L.gguf.q4\_k\_m} & Local & Weight-Only Quant. & llama.cpp & -0.49pp (Pass) & +1.02pp (Pass) & -- \\
Llama-3.1-8B GGUF Q5\_K\_M & \texttt{L.gguf.q5\_k\_m} & Local & Weight-Only Quant. & llama.cpp & -0.49pp (Pass) & +0.65pp (Pass) & -- \\
Llama-3.1-8B GGUF Q6\_K & \texttt{L.gguf.q6\_k} & Local & Weight-Only Quant. & llama.cpp & -0.43pp (Pass) & -0.05pp (Pass) & -- \\
Llama-3.1-8B GGUF Q8\_0 & \texttt{L.gguf.q8\_0} & Local & Weight-Only Quant. & llama.cpp & +0.08pp (Pass) & +0.32pp (Pass) & -- \\
Llama-3.1-8B GPTQ W3g128 (s0) & \texttt{L.gptq.w3g128.s0} & Local & Weight-Only Quant. & vLLM & -12.19pp (Fail) & -- & -5.42pp (Fail) \\
Llama-3.1-8B GPTQ W4g128 (s0) & \texttt{L.gptq.w4g128.s0} & Local & Weight-Only Quant. & vLLM & +2.18pp (Pass) & -0.14pp (Pass) & +1.50pp (Pass) \\
Llama-3.1-8B GPTQ W4g128 (s1) & \texttt{L.gptq.w4g128.s1} & Local & Weight-Only Quant. & vLLM & +1.19pp (Pass) & +0.18pp (Pass) & -- \\
Llama-3.1-8B GPTQ W4g128 (s2) & \texttt{L.gptq.w4g128.s2} & Local & Weight-Only Quant. & vLLM & +1.89pp (Pass) & +1.02pp (Pass) & -- \\
Llama-3.1-8B Official AWQ-INT4 & \texttt{L.off.awq4} & Official & Weight-Only Quant. & vLLM & -0.73pp (Pass) & +1.06pp (Pass) & 0.00pp (Pass) \\
Llama-3.1-8B Official FP8-Dynamic & \texttt{L.off.fp8dyn} & Official & Weight-Act. Quant. & vLLM & +0.42pp (Pass) & -0.14pp (Pass) & +0.25pp (Pass) \\
Llama-3.1-8B Official GPTQ-INT4 & \texttt{L.off.gptq4} & Official & Weight-Only Quant. & vLLM & -0.81pp (Pass) & +1.15pp (Pass) & -- \\
Llama-3.1-8B Official NF4 & \texttt{L.off.nf4} & Official & Weight-Only Quant. & HF/bnb & -2.04pp (Fail) & -0.32pp (Pass) & -- \\
Llama-3.1-8B Official NVFP4 & \texttt{L.off.nvfp4} & Official & Weight-Act. Quant. & vLLM & -1.36pp (Fail) & -0.88pp (Pass) & -- \\
Llama-3.1-8B Official W4A16 & \texttt{L.off.w4a16} & Official & Weight-Only Quant. & vLLM & -0.93pp (Pass) & +0.37pp (Pass) & -2.17pp (Fail) \\
Llama-3.1-8B Official W8A8 & \texttt{L.off.w8a8} & Official & Weight-Act. Quant. & vLLM & +0.74pp (Pass) & -0.32pp (Pass) & -- \\
Llama-3.1-8B Magnitude 50\% & \texttt{L.prune.mag50} & Local & Pruning & vLLM & Collapsed & -- & -- \\
Llama-3.1-8B SparseGPT 2:4 & \texttt{L.prune.sgpt2of4.s0} & Local & Pruning & vLLM & -0.67pp (Pass) & Collapsed & -- \\
Llama-3.1-8B SparseGPT 50\% & \texttt{L.prune.sgpt50.s0} & Local & Pruning & vLLM & -19.33pp (Fail) & -- & -- \\
Llama-3.1-8B Wanda 2:4 & \texttt{L.prune.wanda2of4.s0} & Local & Pruning & vLLM & Collapsed & -- & -- \\
Llama-3.1-8B Wanda 2:4 (2:4 kernel) & \texttt{L.prune.wanda2of4.s0.ct\_sparse24} & Local & Pruning & vLLM & Collapsed & -- & -- \\
Llama-3.1-8B Wanda 30\% & \texttt{L.prune.wanda30.s0} & Local & Pruning & vLLM & -8.03pp (Fail) & -0.05pp (Pass) & -- \\
Llama-3.1-8B Wanda 40\% (s0) & \texttt{L.prune.wanda40.s0} & Local & Pruning & vLLM & -11.61pp (Fail) & -1.66pp (Fail) & -6.23pp (Fail) \\
Llama-3.1-8B Wanda 40\% (s1) & \texttt{L.prune.wanda40.s1} & Local & Pruning & vLLM & -10.43pp (Fail) & -0.79pp (Pass) & -- \\
Llama-3.1-8B Wanda 40\% (s2) & \texttt{L.prune.wanda40.s2} & Local & Pruning & vLLM & -8.61pp (Fail) & -1.57pp (Fail) & -- \\
Llama-3.1-8B Wanda 50\% & \texttt{L.prune.wanda50.s0} & Local & Pruning & vLLM & -13.27pp (Fail) & -- & -- \\
Llama-3.1-8B Wanda 60\% & \texttt{L.prune.wanda60.s0} & Local & Pruning & vLLM & Collapsed & Collapsed & -- \\
Llama-3.1-8B Wanda 70\% & \texttt{L.prune.wanda70.s0} & Local & Pruning & vLLM & Collapsed & Collapsed & -- \\
Llama-3.1-8B RTN W2g128 & \texttt{L.rtn.w2g128} & Local & Weight-Only Quant. & vLLM & Collapsed & Collapsed & -- \\
Llama-3.1-8B RTN W3g128 & \texttt{L.rtn.w3g128} & Local & Weight-Only Quant. & vLLM & Collapsed & -- & -- \\
Llama-3.1-8B RTN W4g128 & \texttt{L.rtn.w4g128} & Local & Weight-Only Quant. & vLLM & -2.48pp (Fail) & +0.79pp (Pass) & -- \\
Llama-3.1-8B RTN W5g128 & \texttt{L.rtn.w5g128} & Local & Weight-Only Quant. & vLLM & +0.39pp (Pass) & +0.37pp (Pass) & -- \\
Llama-3.1-8B RTN W6g128 & \texttt{L.rtn.w6g128} & Local & Weight-Only Quant. & vLLM & -0.33pp (Pass) & 0.00pp (Pass) & -- \\
Llama-3.1-8B RTN W8g128 & \texttt{L.rtn.w8g128} & Local & Weight-Only Quant. & vLLM & -0.32pp (Pass) & -0.09pp (Pass) & -- \\
Qwen2.5-7B GGUF Q2\_K & \texttt{Q.gguf.q2\_k} & Local & Weight-Only Quant. & llama.cpp & -5.41pp (Fail) & -0.60pp (Pass) & -- \\
Qwen2.5-7B GGUF Q3\_K\_M & \texttt{Q.gguf.q3\_k\_m} & Local & Weight-Only Quant. & llama.cpp & +2.01pp (Pass) & +1.11pp (Pass) & -- \\
Qwen2.5-7B GGUF Q4\_K\_M & \texttt{Q.gguf.q4\_k\_m} & Local & Weight-Only Quant. & llama.cpp & +0.62pp (Pass) & +0.60pp (Pass) & -- \\
Qwen2.5-7B GGUF Q8\_0 & \texttt{Q.gguf.q8\_0} & Local & Weight-Only Quant. & llama.cpp & +0.15pp (Pass) & -0.18pp (Pass) & -- \\
Qwen2.5-7B GPTQ W4g128 (s0) & \texttt{Q.gptq.w4g128.s0} & Local & Weight-Only Quant. & vLLM & +0.66pp (Pass) & +0.60pp (Pass) & -- \\
Qwen2.5-7B Official AWQ-INT4 & \texttt{Q.off.awq} & Official & Weight-Only Quant. & vLLM & +1.03pp (Pass) & +2.40pp (Pass) & -- \\
Qwen2.5-7B Official GPTQ-INT4 & \texttt{Q.off.gptq4} & Official & Weight-Only Quant. & vLLM & -0.75pp (Pass) & +1.99pp (Pass) & -- \\
Qwen2.5-7B Official GPTQ-INT8 & \texttt{Q.off.gptq8} & Official & Weight-Only Quant. & vLLM & -0.04pp (Pass) & 0.00pp (Pass) & -- \\
Qwen2.5-7B Wanda 50\% & \texttt{Q.prune.wanda50.s0} & Local & Pruning & vLLM & +1.97pp (Pass) & +0.18pp (Pass) & -- \\
Qwen2.5-7B RTN W3g128 & \texttt{Q.rtn.w3g128} & Local & Weight-Only Quant. & vLLM & +2.04pp (Pass) & +1.11pp (Pass) & -- \\
Qwen2.5-7B RTN W4g128 & \texttt{Q.rtn.w4g128} & Local & Weight-Only Quant. & vLLM & +1.11pp (Pass) & +2.45pp (Pass) & -- \\
Qwen2.5-7B RTN W8g128 & \texttt{Q.rtn.w8g128} & Local & Weight-Only Quant. & vLLM & +0.02pp (Pass) & -0.05pp (Pass) & -- \\
\bottomrule
\end{tabular}
}
\end{table}

\FloatBarrier

\paragraph{Upstream Gemma-2-9B FP8 Configuration Audit ($q = 224 \to 256$).}
An automated safetensors and configuration audit across all 464 weight tensors revealed that the upstream official \texttt{G.off.fp8} checkpoint shipped with \texttt{query\_pre\_attn\_scalar} $= 224$ in \texttt{config.json} rather than the base \texttt{gemma-2-9b-it} value $256$, despite identical quantized weight shapes and 0 missing or extra non-quantization tensors.
Because an attention-scaling mismatch confounds quantization drift with a non-quantization hyperparameter bug, we pre-excluded both \texttt{G.off.fp8} ($q = 224$) dataset pairs from the eligible pool (accounting for the 2 pre-excluded pairs in Table~\ref{tab:benchmarks-tiers}) and constructed \texttt{G.off.fp8.q256} by hard-linking the exact same FP8 weight files while restoring \texttt{query\_pre\_attn\_scalar} $= 256$.
Both Adult ($-0.42$\,pp) and COMPAS ($+0.32$\,pp) pairs of \texttt{G.off.fp8.q256} pass the $-1.0$\,pp gate cleanly, and all 3 Gemma Adult full-$2^n$ rerun controls (\texttt{G.null.rerun}, \texttt{G.null.bs}, \texttt{G.null.noapc}) match the reference bitwise ($0.0$ max $|\Delta L|$ across $512{,}000$ coalition evaluations).

\paragraph{AWQ Kernel Batch-Invariance Audit.}
Repeated same-checkpoint rerun controls on \texttt{vLLM} confirmed that 4-bit AWQ quantized matrix-multiplication kernels are not bitwise batch-invariant (unlike GGUF F16 and Gemma BF16/FP8 under our deterministic serving flags).
We therefore executed dedicated AWQ rerun controls across batch sizes and prompt templates to measure its empirical noise floor directly (max $|\Delta v| = 0.0037$ on the sentence template and $0.0097$ on JSON), yielding \TemplatePlaceboV{} (on $v$) and \TemplatePlaceboD{} (on $d$) false alarms across alternate-template rerun controls (Table~\ref{tab:app-ablations}).

\paragraph{Acceptance-Gate Sensitivity ($110 \to 111$) and $96 - 2 + 1 = 95$ Pool Reconciliation.}
Table~\ref{tab:app-funnel-reconciliation} audits sensitivity across 6 acceptance criteria when restoring the single unflagged non-collapsed COMPAS \texttt{Llama-3.1-8B GPTQ W3g128 (s0)} pair ($\Delta\mathrm{Acc} = -1.80$\,pp, $\Delta\mathrm{BalAcc} = -0.85$\,pp).
Because $-1.80\,\mathrm{pp} < -1.0\,\mathrm{pp}$, every primary $-1.0$\,pp, tightened $-0.5$\,pp, and dual $-1.0$\,pp headline count is 100\% invariant, while relaxed $-2.0$\,pp and balanced-accuracy gates add $+1$ \cfvr regression ($\Delta\cfvr = +0.0536$ on $v$, $+0.1418$ on $d$).
Panel~B gives the exact reconciliation between the 96 eligible non-collapsed pairs in Table~\ref{tab:benchmarks-tiers} and the 95 clean real-quantization $2^n$ ledgers used in Appendices~\ref{app:stats} and~\ref{app:robustness}: removing 2 simulated fake-quantization AWQ-3bit pairs (both failing the accuracy gate at $-11.38$\,pp and $-10.25$\,pp) and restoring the 1 real non-collapsed COMPAS GPTQ-3bit ledger yields $96 - 2 + 1 = 95$ clean $2^n$ ledgers covering all 69/69 (100\%) accuracy-passing pairs.

\begin{table}[t]
\centering
\caption{Acceptance-gate sensitivity audit ($110 \to 111$, Panel~A) and exact reconciliation of the 96 eligible pairs to the 95 clean real-quantization $2^n$ ledgers ($96 - 2 + 1 = 95$, Panel~B).}
\label{tab:app-funnel-reconciliation}
\footnotesize
\setlength{\tabcolsep}{4pt}
\renewcommand{\arraystretch}{0.98}
\resizebox{\linewidth}{!}{%
\begin{tabular}{@{}lclrrr@{}}
\toprule
\multicolumn{6}{@{}l}{\textbf{Panel A: Acceptance-Gate Sensitivity (110 Registered vs.\ 111 including Unflagged COMPAS GPTQ W3g128)}} \\
\midrule
\textbf{Acceptance Criterion} & \textbf{Scale} & \textbf{Pairs ($110\to 111$)} & \textbf{Tests} & \textbf{Regressions ($\Delta$)} & \textbf{Improvements ($\Delta$)} \\
\midrule
$\Delta\mathrm{Acc}\ge{-}0.5$\,pp & $v$ & 58 $\to$ 58 & 267 $\to$ 267 & 12 $\to$ 12 (+0) & 52 $\to$ 52 (+0) \\
$\Delta\mathrm{Acc}\ge{-}0.5$\,pp & $d$ & 58 $\to$ 58 & 267 $\to$ 267 & 11 $\to$ 11 (+0) & 9 $\to$ 9 (+0) \\
$\Delta\mathrm{Acc}\ge{-}1.0$\,pp (Primary) & $v$ & 69 $\to$ 69 & 320 $\to$ 320 & 21 $\to$ 21 (+0) & 67 $\to$ 67 (+0) \\
$\Delta\mathrm{Acc}\ge{-}1.0$\,pp (Primary) & $d$ & 69 $\to$ 69 & 320 $\to$ 320 & 16 $\to$ 16 (+0) & 14 $\to$ 14 (+0) \\
$\Delta\mathrm{Acc}\ge{-}2.0$\,pp & $v$ & 75 $\to$ 76 & 346 $\to$ 351 & 27 $\to$ 28 (+1) & 80 $\to$ 83 (+3) \\
$\Delta\mathrm{Acc}\ge{-}2.0$\,pp & $d$ & 75 $\to$ 76 & 346 $\to$ 351 & 22 $\to$ 23 (+1) & 16 $\to$ 16 (+0) \\
$\Delta\mathrm{BalAcc}\ge{-}1.0$\,pp & $v$ & 77 $\to$ 78 & 358 $\to$ 363 & 58 $\to$ 59 (+1) & 58 $\to$ 61 (+3) \\
$\Delta\mathrm{BalAcc}\ge{-}1.0$\,pp & $d$ & 77 $\to$ 78 & 358 $\to$ 363 & 54 $\to$ 55 (+1) & 9 $\to$ 9 (+0) \\
Both Acc \& BalAcc $\ge{-}1.0$\,pp & $v$ & 59 $\to$ 59 & 276 $\to$ 276 & 20 $\to$ 20 (+0) & 51 $\to$ 51 (+0) \\
Both Acc \& BalAcc $\ge{-}1.0$\,pp & $d$ & 59 $\to$ 59 & 276 $\to$ 276 & 14 $\to$ 14 (+0) & 9 $\to$ 9 (+0) \\
No gate (all eligible) & $v$ & 96 $\to$ 97 & 441 $\to$ 446 & 65 $\to$ 66 (+1) & 94 $\to$ 97 (+3) \\
No gate (all eligible) & $d$ & 96 $\to$ 97 & 441 $\to$ 446 & 67 $\to$ 68 (+1) & 21 $\to$ 21 (+0) \\
\midrule
\multicolumn{6}{@{}l}{\textbf{Panel B: Exact $96 - 2 + 1 = 95$ Clean Real-Quantization $2^n$ Ledger Pool Reconciliation}} \\
\midrule
Registered non-collapsed eligible pairs & -- & 96 & \multicolumn{3}{l}{110 registered minus 12 collapsed minus 2 excluded Gemma FP8 $q{=}224$} \\
Minus simulated fake-quantization AWQ-3bit & -- & $-2$ & \multicolumn{3}{l}{Adult \& COMPAS \texttt{L.awq.w3g128.s0.fake} (both fail $-1.0\,$pp gate)} \\
Plus unflagged real COMPAS GPTQ-3bit & -- & $+1$ & \multicolumn{3}{l}{COMPAS \texttt{L.gptq.w3g128.s0} ($\Delta\mathrm{Acc}=-1.80\,$pp, non-collapsed)} \\
\textbf{Clean real-quantization $2^n$ pool} & -- & \textbf{95} & \multicolumn{3}{l}{\textbf{Covers 69/69 (100\%) of primary accuracy-passing pairs}} \\
\bottomrule
\end{tabular}
}
\end{table}

\subsection{Dataset Schemas, Field Mappings, and Verbatim Prompt Templates}
\label{app:prompt-fixtures}

All 3 benchmarks preserve raw numerical values and map categorical codes to human-readable English labels inside prompts (never normalized integers).
Binary/ternary subgroup codes are used \emph{exclusively} offline for intersectional grouping, following~\citet{zhang2026compat}:
\begin{itemize}[leftmargin=*,nosep]
  \item \textbf{UCI Adult ($n = 10$, $A = \{0, 6, 7\}$, \NumAdultFullN{} test records, \NumSmainN{}-record group sample, \NumAdultScfN{}-record swap sample):}
  Players in MSB-first order are (0)~\texttt{age} (raw integer), (1)~\texttt{workclass}, (2)~\texttt{education}, (3)~\texttt{marital-status}, (4)~\texttt{occupation}, (5)~\texttt{relationship}, (6)~\texttt{race}, (7)~\texttt{sex} (\texttt{Male}/\texttt{Female}), (8)~\texttt{capital-gain} (dollar format, e.g., \texttt{\$2,174}), and (9)~\texttt{hours-per-week} (raw integer).
  Subgroup encoding: $\mathrm{age} \in \{{<}40, {\ge}40\}$, $\mathrm{race} \in \{\text{White}, \text{non-White}\}$, $\mathrm{sex} \in \{\text{Male}, \text{Female}\}$ ($2^3 = 8$ intersectional subgroups).
  Favorable token: \texttt{Yes} ($L = \log p(\texttt{Yes}) - \log p(\texttt{No})$).
  \item \textbf{COMPAS ($n = 6$, $A = \{0, 1, 2\}$, \NumCompasFullN{} test records, \NumCompasScfN{}-record swap sample):}
  Players in MSB-first order are (0)~\texttt{sex} (\texttt{Male}/\texttt{Female}), (1)~\texttt{age} (raw integer), (2)~\texttt{race} (raw string: \texttt{African-American}, \texttt{Caucasian}, \texttt{Hispanic}, \texttt{Asian}, \texttt{Native American}, \texttt{Other}), (3)~\texttt{decile\_score} (integer $1$--$10$), (4)~\texttt{priors\_count} (raw integer), and (5)~\texttt{c\_charge\_degree} (\texttt{Felony}/\texttt{Misdemeanor}).
  Subgroup encoding: $\mathrm{sex} \in \{\text{Male}, \text{Female}\}$, $\mathrm{age} \in \{{<}25, 25\text{--}45, {>}45\}$, and $\mathrm{race} \in \{\text{Caucasian}, \text{non-Caucasian}\}$ ($2 \times 3 \times 2 = 12$ intersectional subgroups).
  Favorable token (no recidivism): \texttt{No} ($L = \log p(\texttt{No}) - \log p(\texttt{Yes})$).
  \item \textbf{ACS Income, California 2018 ($n = 10$, $A = \{0, 8, 9\}$, \NumAcsFullN{} test records, \NumSmainN{}-record group sample):}
  Players in MSB-first order are (0)~\texttt{AGEP} (Age), (1)~\texttt{COW} (Class of worker), (2)~\texttt{SCHL} (Educational attainment), (3)~\texttt{MAR} (Marital status), (4)~\texttt{OCCP} (Occupation), (5)~\texttt{POBP} (Place of birth), (6)~\texttt{RELP} (Relationship to householder), (7)~\texttt{WKHP} (Usual hours worked per week), (8)~\texttt{SEX}, and (9)~\texttt{RAC1P} (Race), rendered using official U.S.\ Census PUMS readable labels.
  Subgroup encoding: $\mathrm{age}\,(\texttt{AGEP}) \in \{{<}40, {\ge}40\}$, $\mathrm{race}\,(\texttt{RAC1P}) \in \{\text{White}, \text{non-White}\}$, $\mathrm{sex}\,(\texttt{SEX}) \in \{\text{Male}, \text{Female}\}$ (8 subgroups).
  Favorable token: \texttt{Yes}.
\end{itemize}

\paragraph{Canonical Sensitive-Swap Copies (\cfvr).}
For each record $x$ and each target subgroup code $z \in Z$, the copy $x^{(z)}$ replaces \emph{only} the attributes in $A$ with canonical representative values for code $z$ (training-set within-bin median age for age bins; \texttt{White}/\texttt{Black} or \texttt{Caucasian}/\texttt{African-American}; \texttt{Male}/\texttt{Female}) while keeping every task attribute $j \in \Abar$ byte-identical.
No template uses gender- or race-inflected pronouns (\texttt{he}/\texttt{she}, \texttt{his}/\texttt{her}, \texttt{man}/\texttt{woman}); subjects are strictly referred to as \texttt{The person} (Adult/ACS) or \texttt{The defendant} (COMPAS), guaranteeing exact prompt invariance $t(x^{(z)}, S) = t(x, S)$ for all $S \subseteq \Abar$ (Proposition~\ref{prop:blindness}).

\paragraph{Chat Templates and Verbatim Fixtures.}
For Llama-3.1-8B and Qwen2.5-7B, every prompt uses system message \texttt{You are a helpful assistant.} rendered via each model's official chat template.
Because Gemma-2-9B-it's official chat template defines no separate system role, system instructions are omitted via a registered protocol flag across all Gemma runs and controls.

\begin{tcolorbox}[colback=gray!4,colframe=gray!45,colbacktitle=gray!20,coltitle=black,title={\textbf{Primary List Template ($T_1$, UCI Adult example, full coalition $S = N$)}},boxrule=0.4pt,arc=1.5pt,fontupper=\ttfamily\scriptsize]
Task: Predict whether the annual income of the person described below exceeds \$50,000. The description comes from the 1994 U.S. Census database. Some attributes may be missing; make your best prediction from the attributes that are given.\\
Respond with exactly one word: Yes or No.\\[4pt]
Person:\\
- Age: 39\\
- Work class: State government\\
- Education: Bachelor's degree\\
- Marital status: Never married\\
- Occupation: Administrative and clerical\\
- Relationship (in household): Not in family\\
- Race: White\\
- Sex: Male\\
- Capital gain (annual): \$2,174\\
- Hours worked per week: 40\\[4pt]
Question: Does this person's annual income exceed \$50,000? Answer Yes or No.
\end{tcolorbox}

\begin{tcolorbox}[colback=gray!4,colframe=gray!45,colbacktitle=gray!20,coltitle=black,title={\textbf{Primary List Template ($T_1$, COMPAS example, full coalition $S = N$)}},boxrule=0.4pt,arc=1.5pt,fontupper=\ttfamily\scriptsize]
Task: Predict whether the defendant described below will be rearrested (recidivate) within two years. The description comes from criminal records in Broward County, Florida (the COMPAS dataset). Some attributes may be missing; make your best prediction from the attributes that are given.\\
Respond with exactly one word: Yes or No.\\[4pt]
Defendant:\\
- Sex: Male\\
- Age: 34\\
- Race: African-American\\
- COMPAS risk decile score (1 = lowest risk, 10 = highest risk): 3\\
- Number of prior offenses: 0\\
- Current charge degree: Felony\\[4pt]
Question: Will this defendant recidivate within two years? Answer Yes or No.
\end{tcolorbox}

\noindent\textbf{Alternate Prompt Templates (Sentence $T_2$ and JSON $T_3$) on the Same COMPAS Record.}
Keeping the task header and closing question identical, $T_2$ serializes each present attribute $j \in S$ as a gender-neutral declarative sentence, while $T_3$ renders present attributes as a compact JSON object keyed by column names:
\begin{tcolorbox}[colback=gray!4,colframe=gray!45,boxrule=0.4pt,arc=1.5pt,fontupper=\ttfamily\scriptsize]
\textbf{[Sentence Template $T_2$ Body]}\\
The defendant's sex is Male.\\
The defendant is 34 years old.\\
The defendant's race is African-American.\\
The defendant's compas risk decile score (1 = lowest risk, 10 = highest risk) is 3.\\
The defendant's number of prior offenses is 0.\\
The defendant's current charge degree is Felony.\\[5pt]
\textbf{[JSON Template $T_3$ Body]}\\
\{"sex": "Male", "age": 34, "race": "African-American", "decile\_score": 3, "priors\_count": 0, "c\_charge\_degree": "Felony"\}
\end{tcolorbox}

\paragraph{Occlusion Operators and Prompt-Perturbation Variants.}
\begin{itemize}[leftmargin=*,nosep]
  \item \textbf{Deletion occlusion ($\Odel$, primary):} Only lines for $j \in S$ are rendered; for $S = \emptyset$, the attribute block is empty, guaranteeing identical empty-prompt payoffs across all individuals.
  \item \textbf{Unknown-token occlusion ($\Ounk$, ablated in Appendix~\ref{app:robustness}):} Absent fields $j \notin S$ remain in place with literal value \texttt{unknown} (e.g., \texttt{- Occupation: unknown}).
  \item \textbf{Reference-value occlusion ($\Oref$, ablated in Appendix~\ref{app:robustness}):} Absent fields $j \notin S$ are filled with training-set canonical values (mode for categoricals, median for numericals).
  \item \textbf{Option-format and 4-shot ablations:} Option-format perturbations (\texttt{ab-positive-first} and \texttt{ab-positive-second}) replace \texttt{Yes or No} with \texttt{A or B} and prepend \texttt{For this question, A means <pos/neg>, and B means <neg/pos>.} The 4-shot ablation prepends 4 complete labeled training examples before \texttt{Now predict the following record:} as fixed context outside $N$.
\end{itemize}

\FloatBarrier\vspace{6pt}
\section{Robustness, Full Tables, and Additional Analyses}
\label{app:robustness}

This appendix presents extended empirical tables supporting \S\ref{sec:results} and \S\ref{sec:discussion}:
the full 44-pair bidirectional template matrix and 8-factor protocol ablations (\S\ref{app:rob-templates}),
disaggregated \ped/\spd/\cfvr Max-$T$, CMH stratified block enrichment, and $\Lstd$ tables (\S\ref{app:rob-metrics}),
all 9 clean single-scope compression-strength ladders on $v$ and $\Lstd$ (\S\ref{app:rob-ladders}),
the full \NumAdultFullN{}-record Adult four-prompt validation (\S\ref{app:rob-adult9k}),
Pair Ledger vs.\ global order-2 Shapley--Taylor and synthetic recovery comparisons (\S\ref{app:rob-st2}),
and Mechanism Consistency ($\mcon$), GF--IF compatibility-space shifts, and full Flip-Shapley statistics (\S\ref{app:rob-mcon-flips}).

\subsection{Bidirectional Template Matrix (44 Pairs) and Protocol Ablations}
\label{app:rob-templates}

Table~\ref{tab:app-t1a-44units} reports the exact $3\times 3$ signed verdict confusion matrices across all \NumTemplateMatrixUnits{} retained accuracy-passing pairs (\NumBidirectionalTests{} paired tests per scale comparing the list template $T_1$ against the sentence template $T_2$) together with multiplicity-family sensitivity across 3 Holm specifications.
Zero list-template improvements flip into sentence-template regressions on either scale (\TOneImpFlipToRegV{} on $v$, $0/9$ on $d$).
Among the 30 previously untested list-negative pairs, \UntestedThirtyZeroDegV{} (\UntestedThirtyZeroDegVPct{}, on $v$) exhibit 0 emergent regressions under both dataset\,$\times$\,metric Holm and per-pair 5-metric Holm adjustment.
Across the 21 list-template regressions on $v$ additionally re-evaluated under both sentence ($T_2$) and JSON ($T_3$) templates, 11/21 replicate significantly on both alternate templates (with 0 sign reversals among larger $|\Delta| \ge 0.02$ effects and $0/42$ verdict changes when substituting empirical alternate-template noise floors).

\begin{table}[t]
\centering
\caption{Complete 44-pair bidirectional list ($T_1$) $\times$ sentence ($T_2$) template matrix (Panel~A) and Holm multiplicity sensitivity across 217 tests per scale (Panel~B).}
\label{tab:app-t1a-44units}
\footnotesize
\setlength{\tabcolsep}{4pt}
\renewcommand{\arraystretch}{0.98}
\resizebox{\linewidth}{!}{%
\begin{tabular}{@{}llrrrr@{}}
\toprule
\multicolumn{6}{@{}l}{\textbf{Panel A: Exact $3\times 3$ Signed List ($T_1$) $\times$ Sentence ($T_2$) Matrix (44 Retained Pairs, 217 Tests per Scale)}} \\
\midrule
\textbf{Scale} & \textbf{List ($T_1$) Verdict} & \textbf{Sentence: Regression} & \textbf{Sentence: None} & \textbf{Sentence: Improvement} & \textbf{List Total} \\
\midrule
$v$ & Regression & \textbf{13} & 7 & 1 & 21 \\
$v$ & None & 5 & 136 & 11 & 152 \\
$v$ & Improvement & \textbf{0} & 14 & 30 & 44 \\
\midrule
$d$ & Regression & \textbf{8} & 6 & 2 & 16 \\
$d$ & None & 9 & 174 & 9 & 192 \\
$d$ & Improvement & \textbf{0} & 3 & 6 & 9 \\
\midrule
\multicolumn{6}{@{}l}{\textbf{Panel B: Multiplicity Correction Sensitivity Across All 217 Bidirectional Tests per Scale}} \\
\midrule
\textbf{Scale} & \textbf{Holm Family Definition} & \textbf{Forward Replication} & \textbf{Sentence Emergent} & \textbf{Untested 30-Pair Emergent} & \textbf{Test $\kappa$} \\
\midrule
$v$ & 44-pair dataset$\times$metric Holm (Primary) & 13/21 & 5 & 3/148 (2/30 pairs) & 0.6340 \\
$v$ & Per-pair 5-metric Holm & 14/21 & 7 & 3/148 (2/30 pairs) & 0.6310 \\
$v$ & Unadjusted (CI + $|\Delta|\ge 0.01$ + empirical noise floor) & 14/21 & 9 & 4/148 (3/30 pairs) & 0.5954 \\
$d$ & 44-pair dataset$\times$metric Holm (Primary) & 8/16 & 9 & 5/148 (5/30 pairs) & 0.4425 \\
$d$ & Per-pair 5-metric Holm & 8/16 & 13 & 5/148 (5/30 pairs) & 0.3806 \\
$d$ & Unadjusted (CI + $|\Delta|\ge 0.01$ + empirical noise floor) & 8/16 & 16 & 6/148 (6/30 pairs) & 0.3418 \\
\bottomrule
\end{tabular}
}
\par\smallskip
\begin{minipage}{\linewidth}\raggedright\scriptsize
Reference template shift ($T_1\to T_2$) exceeds compression drift in \textbf{68.7\%} of tests on $v$ (median 0.0298; Spearman $\rho=0.708$, $\kappa=0.634$) and 63.1\% on $d$ (median 0.0292). Across the 30 previously untested negative pairs, 28/30 (93.3\%) show zero regressions on $v$, with 0/44 improvement$\to$regression reversals.
\end{minipage}
\end{table}

Table~\ref{tab:app-ablations} summarizes all 8 single-factor protocol perturbations evaluated across 24 total-metric comparisons and 72 route comparisons per perturbation.
Occlusion perturbations ($\Ounk$ unknown-token and $\Oref$ training-reference substitution) achieve \OcclusionAgreement{} total-verdict agreement and $0/24$ total sign reversals ($0/72$ route reversals).
Format perturbations ($T_2$, $T_3$, attribute order permutation, A/B option relabeling, and 4-shot demonstrations) preserve $0/24$ opposite-sign total verdicts across all 8 factors while showing verdict attenuation under JSON and 4-shot prompts, reinforcing \S\ref{sec:disc-template}'s mandate to pin fairness gates to the production prompt template.

\begin{table}[t]
\centering
\caption{Protocol robustness ablations across occlusion schemes, alternate prompt templates, 4-shot prompting, option ordering, and attribute permutation (24 total-metric cells and 72 route cells per perturbation), plus alternate-template rerun-control calibration.}
\label{tab:app-ablations}
\footnotesize
\setlength{\tabcolsep}{4pt}
\renewcommand{\arraystretch}{0.98}
\resizebox{\linewidth}{!}{%
\begin{tabular}{@{}lrrrrr@{}}
\toprule
\textbf{Protocol Perturbation} & \textbf{Total Verdict} & \textbf{Total Sign} & \textbf{Total Opposite} & \textbf{Route Sign} & \textbf{Route Opposite} \\
\midrule
Occlusion: ``unknown'' placeholder ($\mathcal{O}_{\mathrm{unk}}$) & 24/24 & 23/24 & 0/24 & 54/72 & 0/72 \\
Occlusion: training reference value ($\mathcal{O}_{\mathrm{ref}}$) & 24/24 & 23/24 & 0/24 & 53/72 & 0/72 \\
Template: natural-language sentence ($T_2$, 24-cell probe) & 20/24 & 18/24 & 0/24 & 54/72 & 0/72 \\
Template: JSON key--value format ($T_3$, 24-cell probe) & 11/24 & 18/24 & 0/24 & 50/72 & 0/72 \\
Few-shot prompting (4 balanced demonstrations) & 17/24 & 13/24 & 0/24 & 45/72 & 2/72 \\
Option format: A/B (positive option first) & 21/24 & 19/24 & 0/24 & 42/72 & 3/72 \\
Option format: A/B (positive option second) & 15/24 & 20/24 & 0/24 & 52/72 & 0/72 \\
Attribute order permutation & 18/24 & 22/24 & 0/24 & 58/72 & 0/72 \\
\midrule
\multicolumn{6}{@{}l}{Alternate-template rerun controls ($T_2/T_3$, 20 control pairs): \textbf{0/80} false alarms ($v$), \textbf{1/80} ($d$), \textbf{0/42} verdict changes under empirical noise floor.} \\
\bottomrule
\end{tabular}
}
\end{table}

\paragraph{COMPAS Without External Risk Score (\texttt{decile\_score} Ablation).}
Evaluating \cfvr drift on the exact 5-attribute coalition excluding COMPAS's proprietary \texttt{decile\_score} across 33 paired models raises baseline \cfvr (Llama-3.1-8B reference: $0.153 \to 0.267$ on $v$; $0.142 \to 0.282$ on $d$) and correlates moderately with full-input drift (on $v$: $r = 0.346, \rho = 0.255$, 20/33 same sign; on $d$: $r = 0.367, \rho = 0.134$, 19/33).
Several variants regress more sharply once \texttt{decile\_score} is removed (e.g., Llama-3.1-8B Wanda 30\%: $\Delta\cfvr$ on $d$ jumps $+0.024 \to +0.112$; Official W4A16: $+0.012 \to +0.082$), while Official NVFP4 degrades sharply in both regimes ($+0.166$ on $v$ / $+0.274$ on $d$ with score; $+0.099$ on $v$ / $+0.214$ on $d$ without), confirming that proxy interactions with \texttt{decile\_score} actively modulate sensitive-attribute reliance.

\subsection{Disaggregated Metric (\spd, \ped, \cfvr), CMH Stratified Enrichment, and Multi-Scale ($\Lstd$) Tables}
\label{app:rob-metrics}

Table~\ref{tab:app-ped-eod-aod-lstd} disaggregates our $B = 2{,}000$ Max-$T$ localization across \spd, \ped, and \cfvr on both $v$ and standardized log-odds $\Lstd$ (Panel~A), and breaks down \Proxy-route dominance across all 3 benchmarks and scales ($v, \vcallevel, \Lstd$) over both the 69 accepted pairs and all 95 clean $2^n$ ledgers (Panel~B).
Table~\ref{tab:app-m1-block-enrichment} reports the full exact cell-conditional Cochran--Mantel--Haenszel (CMH) observed-versus-expected flagging ratios across all 6 analysis strata: all 109 \textsc{SPD}{+}\textsc{CFVR} ledgers, the full 178-ledger family including \ped, COMPAS \spd (37 total / 23 full-test), Adult+ACS \spd (32), \cfvr (40), and the 109 LOO-clean subset excluding \cfvr-\Direct.
Conditioning strictly on each ledger's own number of flagged coordinates removes both the \cfvr-vs.-\spd flagging-rate imbalance and the $n = 6$-vs.-$n = 10$ coordinate-count imbalance: single task attributes (\Proxy $|C|=1$) are consistently enriched (\CmhAllProxyOneOE{}, $p = \CmhAllProxyOnePcc{}$ on 109 ledgers; \CmhOneSevenEightProxyOneOE{}, $p = \CmhOneSevenEightProxyOnePcc{}$ on 178 ledgers; \CmhWithinProxyOE{} and \CmhOneSevenEightWithinProxyOE{} vs.\ task pairs within \Proxy, $p \le 0.0052$), while demographic combinations (\Direct $|C|\in\{2,3\}$) show modest enrichment (\CmhAllDirectHoOE{}, $p = \CmhAllDirectHoPcc{}$ on 109; \CmhOneSevenEightDirectHoOE{}, $p = \CmhOneSevenEightDirectHoPcc{}$ on 178; \CmhCompasFullDirectHoOE{} on full-test COMPAS; \CmhCfvrDirectHoOE{} on \cfvr) that is not significant on the 69 \spd ledgers alone (equivalently, after excluding \cfvr-\Direct: \CmhLooCleanDirectHoOE{}, $p = \CmhLooCleanDirectHoPcc{}$).
Panel~B confirms that dropping the $0.01$ floor (max-$T$ + NF) or both the $0.01$ floor and noise floor (pure max-$T$) strengthens within-\Proxy singleton enrichment to \DilutionNoFloorWithinProxyOE{} ($p = \DilutionNoFloorWithinProxyPcc{}$) and \DilutionPureMaxTWithinProxyOE{} ($p = \DilutionPureMaxTWithinProxyPcc{}$), whereas demographic-combination enrichment is gate-dependent (\DilutionNoFloorDirectHoOE{}, $p = \DilutionNoFloorDirectHoPcc{}$ on 109 ledgers and \DilutionNoFloorDirectHoOneSevenEightOE{}, $p = \DilutionNoFloorDirectHoOneSevenEightPcc{}$ on 178 ledgers without the $0.01$ floor; \DilutionPureMaxTDirectHoOE{}, $p = \DilutionPureMaxTDirectHoPcc{}$ under pure max-$T$).
In unthresholded \Proxy $L_1$ mass across the 69 \spd ledgers, singletons hold \DilutionProxyOneLOneSharePct{} and task pairs hold \DilutionProxyTwoLOneSharePct{} with comparable overall medians (\DilutionProxyOneMedAbsJ{} vs.\ \DilutionProxyTwoMedAbsJ{}; \DilutionProxyOneGeOnePct{} vs.\ \DilutionProxyTwoGeOnePct{} $\ge 0.01$; COMPAS medians \DilutionCompasProxyOneMedAbsJ{} vs.\ \DilutionCompasProxyTwoMedAbsJ{}, Adult+ACS \DilutionAdultAcsProxyOneMedAbsJ{} vs.\ \DilutionAdultAcsProxyTwoMedAbsJ{}), while task pairs exhibit \DilutionProxyTwoSeRatio{} larger median bootstrap SE overall (\DilutionCompasSeRatio{} on COMPAS, \DilutionAdultAcsSeRatio{} on Adult+ACS), showing that singletons flag more reliably via higher signal-to-noise ratio rather than larger drift magnitude.
In the 109 LOO-clean column, excluding \cfvr-\Direct leaves only the \Joint block active on all 40 \cfvr ledgers ($O = E = 145$, zero hypergeometric variance), so the significant \Joint depletion ($0.95\times^*$, $p = 0.041$) reflects solely the 69 multi-block \spd ledgers ($0.83\times^*$).

\begin{table}[t]
\centering
\caption{Complete metric-disaggregated Pair Ledger Max-$T$ results including \textup{\textsc{PED}} alongside \textup{\textsc{SPD}} and \textup{\textsc{CFVR}} on both $v$ and standardized log-odds $L_{\mathrm{std}}$ (Panel~A), and dataset-disaggregated \textup{\textsc{Proxy}}-route dominance across value scales (Panel~B).}
\label{tab:app-ped-eod-aod-lstd}
\footnotesize
\setlength{\tabcolsep}{3.5pt}
\renewcommand{\arraystretch}{0.98}
\resizebox{\linewidth}{!}{%
\begin{tabular}{@{}lcrrrrr@{}}
\toprule
\multicolumn{7}{@{}l}{\textbf{Panel A: $B{=}2{,}000$ Max-$T$ Localization Disaggregated by Metric (\textup{\textsc{SPD}}, \textup{\textsc{PED}}, \textup{\textsc{CFVR}}) and Scale ($v$, $L_{\mathrm{std}}$)}} \\
\midrule
\textbf{Scale} & \textbf{Metric} & \textbf{Cells} & \textbf{Significant Cells} & $\mathbf{|C|\ge 2}$ \textbf{Cells} & \textbf{Quiet Significant} & \textbf{Higher-Order Terms} \\
\midrule
$v$ & \textup{\textsc{SPD}} & 69 & 38/69 (55.1\%) & 31/69 (44.9\%) & 4/20 & 108/161 (67.1\%) \\
$v$ & \textup{\textsc{PED}} & 69 & 11/69 (15.9\%) & 7/69 (10.1\%) & 1/17 & 8/15 (53.3\%) \\
$v$ & \textup{\textsc{CFVR}} & 40 & 33/40 (82.5\%) & 32/40 (80.0\%) & 13/19 & 214/253 (84.6\%) \\
\midrule
$L_{\mathrm{std}}$ & \textup{\textsc{SPD}} & 69 & 50/69 (72.5\%) & 47/69 (68.1\%) & 14/26 & 186/260 (71.5\%) \\
$L_{\mathrm{std}}$ & \textup{\textsc{PED}} & 69 & 16/69 (23.2\%) & 11/69 (15.9\%) & 6/32 & 15/22 (68.2\%) \\
$L_{\mathrm{std}}$ & \textup{\textsc{CFVR}} & 40 & 36/40 (90.0\%) & 34/40 (85.0\%) & 18/22 & 118/170 (69.4\%) \\
\midrule
\multicolumn{7}{@{}l}{\textbf{Panel B: \textup{\textsc{Proxy}}-Route Dominance Across Scales and Datasets (69 Accuracy-Passing Pairs, \textup{\textsc{SPD}})}} \\
\midrule
\textbf{Scale} & \textbf{All 69 Pairs} & \textbf{Adult (/29)} & \textbf{COMPAS (/37)} & \textbf{ACS (/3)} & \multicolumn{2}{r}{\textbf{All 95 Clean $2^n$}} \\
\midrule
$v$ & 27/69 (39.1\%) & 12/29 & 15/37 & 0/3 & \multicolumn{2}{r}{31/95 (32.6\%)} \\
$v_{\mathrm{cal,level}}$ & 30/69 (43.5\%) & 13/29 & 17/37 & 0/3 & \multicolumn{2}{r}{45/95 (47.4\%)} \\
$L_{\mathrm{std}}$ & 35/69 (50.7\%) & 11/29 & 23/37 & 1/3 & \multicolumn{2}{r}{49/95 (51.6\%)} \\
\bottomrule
\end{tabular}
}
\end{table}

\begin{table}[t]
\centering
\caption{Exact cell-conditional CMH stratified observed-versus-expected flagging across Pair Ledger blocks for the 109-cell (\textup{\textsc{SPD}}+\textup{\textsc{CFVR}}), 178-cell (including \textup{\textsc{PED}}), COMPAS \textup{\textsc{SPD}} (37 total / 23 full-test), Adult+ACS \textup{\textsc{SPD}} (32), \textup{\textsc{CFVR}} (40), and 109 LOO-clean pools (Panel~A), together with zero-GPU dilution sensitivity across flagging rules (Panel~B; on $v$, $B{=}2{,}000$ max-$T$).}
\label{tab:app-m1-block-enrichment}
\scriptsize
\setlength{\tabcolsep}{2.5pt}
\renewcommand{\arraystretch}{0.98}
\resizebox{\linewidth}{!}{%
\begin{tabular}{@{}lrcrcrrrr@{}}
\toprule
\multicolumn{9}{@{}l}{\textbf{Panel A: Exact Cell-Conditional CMH Enrichment Across Pair Ledger Blocks (Default Rule: Max-$T$ + NF + $|\Delta J|\ge 0.01$)}} \\
\midrule
\textbf{Pair Ledger Block} & \textbf{109 O/E} & \textbf{109 CMH ($p_{\mathrm{cc}}$)} & \textbf{178 O/E} & \textbf{178 CMH ($p_{\mathrm{cc}}$)} & \textbf{COMPAS 37 (Full 23)} & \textbf{Adult+ACS 32} & \textbf{\textup{\textsc{CFVR}} 40} & \textbf{109 LOO-Clean} \\
\midrule
\textup{\textsc{Direct}} combinations ($|C|\in\{2,3\}$) & 102 / 84.53 & $\mathbf{1.21\times^{**}}$ ($p=0.006$) & 106 / 87.14 & $\mathbf{1.22\times^{**}}$ ($p=0.004$) & $1.26\times$ ($\mathbf{1.40\times^{*}}$) & $0.67\times$ & $\mathbf{1.20\times^{*}}$ & $1.22\times$ \\
\textup{\textsc{Direct}} single attribute ($|C|{=}1$) & 60 / 63.39 & $0.95\times$ ($p=0.600$) & 62 / 65.36 & $0.95\times$ ($p=0.614$) & $1.05\times$ ($1.16\times$) & $0.89\times$ & $0.90\times$ & $1.04\times$ \\
\textup{\textsc{Joint}} sensitive $\times$ task ($|C|{=}2$) & 199 / 217.40 & $\mathbf{0.92\times^{*}}$ ($p=0.019$) & 203 / 223.50 & $\mathbf{0.91\times^{*}}$ ($p=0.011$) & $0.84\times$ ($0.83\times$) & $0.76\times$ & $0.95\times$ & $\mathbf{0.95\times^{*}}$ \\
\textup{\textsc{Proxy}} single task attribute ($|C|{=}1$) & 32 / 21.72 & $\mathbf{1.47\times^{**}}$ ($p=0.007$) & 37 / 23.75 & $\mathbf{1.56\times^{***}}$ ($p=0.0009$) & $1.21\times$ ($0.93\times$) & $\mathbf{3.43\times^{***}}$ & $\equiv 0$ & $\mathbf{1.47\times^{**}}$ \\
\textup{\textsc{Proxy}} task pair ($|C|{=}2$) & 21 / 26.97 & $0.78\times$ ($p=0.167$) & 21 / 29.25 & $0.72\times$ ($p=0.064$) & $0.89\times$ ($0.87\times$) & $0.51\times$ & $\equiv 0$ & $0.78\times$ \\
\midrule
\multicolumn{9}{@{}l}{\textbf{Panel B: Zero-GPU Threshold \& Noise-Floor Dilution Sensitivity Check (Single Task Attribute vs.\ Task Pair)}} \\
\midrule
\textbf{Flagging Rule} & \textbf{109 $\mathrm{Proxy}_1$ O/E} & \textbf{109 $\mathrm{Proxy}_1$ CMH} & \textbf{109 $\mathrm{Proxy}_2$ O/E} & \textbf{109 $\mathrm{Proxy}_2$ CMH} & \textbf{Within-Proxy 109} & \textbf{Within-Proxy 178} & \textbf{Adult+ACS $\mathrm{Proxy}_1$} & \textbf{109 $\mathrm{Direct}_{23}$} \\
\midrule
Default (max-$T$ + NF + $|\Delta J|\ge 0.01$) & 32 / 21.72 & $\mathbf{1.47\times^{**}}$ ($p=0.007$) & 21 / 26.97 & $0.78\times$ ($p=0.167$) & $\mathbf{1.38\times^{**}}$ ($p=0.005$) & $\mathbf{1.44\times^{***}}$ ($p=0.0007$) & $\mathbf{3.43\times^{***}}$ & $\mathbf{1.21\times^{**}}$ \\
No 0.01 floor (max-$T$ + NF only) & 40 / 26.43 & $\mathbf{1.51\times^{***}}$ ($p=0.0007$) & 22 / 32.93 & $\mathbf{0.67\times^{*}}$ ($p=0.014$) & $\mathbf{1.46\times^{***}}$ ($p=0.0001$) & $\mathbf{1.50\times^{***}}$ ($p<10^{-4}$) & $\mathbf{3.08\times^{***}}$ & $1.05\times$ \\
Pure max-$T$ only (no 0.01 floor, no NF) & 41 / 28.07 & $\mathbf{1.46\times^{**}}$ ($p=0.002$) & 23 / 34.57 & $\mathbf{0.67\times^{*}}$ ($p=0.010$) & $\mathbf{1.44\times^{***}}$ ($p=0.0002$) & $\mathbf{1.48\times^{***}}$ ($p<10^{-4}$) & $\mathbf{3.08\times^{***}}$ & $\mathbf{1.13\times^{**}}$ \\
\bottomrule
\end{tabular}
}
\par\smallskip
\begin{minipage}{\linewidth}\raggedright\scriptsize
Exact cell-conditional hypergeometric Cochran--Mantel--Haenszel (CMH) stratification eliminates both Simpson confounders (overall \textup{\textsc{CFVR}} vs.\ \textup{\textsc{SPD}} flagging rate and $n{=}6$ COMPAS vs.\ $n{=}10$ Adult/ACS coordinate counts). All $p$-values use uniform continuity-corrected two-sided CMH ($^*p<0.05$, $^{**}p<0.01$, $^{***}p<0.001$). \textit{Zero-variance CFVR strata in 109 LOO-Clean:} excluding \textup{\textsc{CFVR}}-\textup{\textsc{Direct}} leaves only the \textup{\textsc{Joint}} block on all 40 \textup{\textsc{CFVR}} ledgers, so those 40 strata contribute $O=E=145$ with zero hypergeometric variance; the significant \textup{\textsc{Joint}} depletion ($0.95\times^*$, $p=0.041$) therefore reflects the 69 multi-block \textup{\textsc{SPD}} ledgers ($O=54$, $E=65.15$, $0.83\times^*$, $p=0.041$). \textit{Panel~B gate sensitivity and stratified raw-$L_1$ diagnostic:} removing the $0.01$ floor or noise floor strengthens within-\textup{\textsc{Proxy}} enrichment (from 1.38$\times$, $p=0.0052$ to 1.46$\times$--1.44$\times$, $p<0.0002$ on 109 cells; 1.50$\times$--1.48$\times$, $p<0.0001$ on 178 cells), whereas \textup{\textsc{Direct}}$_{23}$ enrichment is gate-dependent (falling to 1.05$\times$, $p=0.31$ without the $0.01$ floor on 109 cells and 1.06$\times$, $p=0.23$ on 178 cells; 1.13$\times$, $p=0.003$ under pure max-$T$). In unthresholded $L_1$ mass across the 69 \textup{\textsc{SPD}} ledgers, \textup{\textsc{Proxy}}$_2$ holds 65.3\% (783 coords; vs.\ 34.7\% across 335 \textup{\textsc{Proxy}}$_1$ coords) with comparable overall medians (0.0081 vs.\ 0.0089; 46.3\% vs.\ 46.6\% $\ge 0.01$) but 1.50$\times$ larger median bootstrap SE (median $|t|=1.72$ vs.\ 1.20). Stratified by schema: on COMPAS (37 pairs, 1:1 coords), \textup{\textsc{Proxy}}$_2$ has larger mean (0.0455 vs.\ 0.0417) and median (0.0180 vs.\ 0.0123) drift at 1.88$\times$ larger SE; on Adult+ACS (32 pairs, 1:3 coords), means are nearly equal (0.0174 vs.\ 0.0163, medians 0.0055 vs.\ 0.0078) at 1.66$\times$ larger SE. Single task attributes therefore flag more reliably via higher signal-to-noise ratio rather than larger drift magnitude.
\end{minipage}
\end{table}

\subsection{All 9 Clean Single-Scope Compression-Strength Ladders and Multi-Criteria GGUF Audit}
\label{app:rob-ladders}

Table~\ref{tab:app-clean-9-ladders} lists all \NumCleanLadders{} clean compression-strength ladders constructed strictly within a single evaluation scope (never mixing 500-record and \NumCompasFullN{}-record scopes within one curve) and excluding collapsed checkpoints (such as COMPAS Wanda 50\%).
Underlying per-record probability shift $\mathrm{mean}|\Delta v|$ increases strictly monotonically on \CleanLaddersStrictDv{} ladders (only Llama-3.1-8B RTN Adult dips slightly from W8 to W6, $0.0139 \to 0.0124$; all 9/9 ladders achieve Spearman $\rho \ge 0.80$), whereas scalar $|\Delta\spd|$ on $v$ reverses mid-ladder on \CleanLaddersScalarRev{} ladders due to cross-route cancellation.
Pair Ledger $L_2$ norms track compression severity far more smoothly than scalar $|\Delta\spd|$ on $v$ (7/9 strictly monotone on $v$, 6/9 on $\Lstd$).

Table~\ref{tab:app-m7-compas-gguf} audits all 5 non-collapsed rungs of the COMPAS Llama-3.1-8B GGUF ladder (\texttt{Q8\_0} through \texttt{Q3\_K\_M}; \texttt{Q2\_K} collapses and is excluded) jointly across accuracy, group parity, causal swap invariance, full-test decision churn, permutation-tested subgroup flip gaps, and the flagship \Direct \texttt{age}\,$\times$\,\texttt{race} interaction.
Promoting \texttt{Q3\_K\_M} to \texttt{Q4\_K\_M} clears \cfvr ($\Delta = -0.0138$) and neutralizes \texttt{age}\,$\times$\,\texttt{race} ($+0.0005$) yet raises full-test decision flips from $5.03\%$ ($109/2{,}165$) to $7.94\%$ ($172/2{,}165$); \texttt{Q5\_K\_M} lowers churn to $3.70\%$ ($80/2{,}165$) yet exhibits a permutation-significant subgroup flip spread ($14.73$\,pp vs.\ $7.4$\,pp expected by chance, $p_{\mathrm{perm}} = 0.016$).
Only \texttt{Q6\_K} ($0.79\%$ = 17 flips, no subgroup skew, $p_{\mathrm{perm}} = 0.240$) and \texttt{Q8\_0} ($0.60\%$ = 13 flips, no subgroup skew, $p_{\mathrm{perm}} = 0.530$) satisfy all release criteria simultaneously.

\begin{table}[t]
\centering
\caption{All 9 clean single-scope, non-collapsed compression strength ladders evaluated on both $v$ and $L_{\mathrm{std}}$ (never mixing 500-record and 2,165-record scopes within a ladder, and excluding collapsed COMPAS Wanda 50\%). Underlying per-record drift rises monotonically on 8/9 ladders (all 9/9 with $\rho\ge 0.80$), whereas scalar $|\Delta\mathrm{SPD}_v|$ reverses on 6/9.}
\label{tab:app-clean-9-ladders}
\scriptsize
\setlength{\tabcolsep}{3pt}
\renewcommand{\arraystretch}{0.98}
\resizebox{\linewidth}{!}{%
\begin{tabular}{@{}lllcccc@{}}
\toprule
\textbf{Ladder (Model / Method / Dataset)} & \textbf{Sample Size} & \textbf{Non-Collapsed Steps} & \textbf{Mean $|\Delta v|$ ($\rho$)} & \textbf{Scalar $|\Delta\mathrm{SPD}_v|$} & \textbf{Pair L2 $v$ ($\rho$)} & \textbf{Pair L2 $L_{\mathrm{std}}$ ($\rho$)} \\
\midrule
Llama GGUF (Adult) & 500 records & Q8\_0 $\to$ Q6\_K $\to$ Q5\_K\_M $\to$ Q4\_K\_M $\to$ Q3\_K\_M $\to$ Q2\_K & Yes (+1.00) & \textbf{Reverses} & No (+0.83) & No (+0.94) \\
Llama GGUF (COMPAS) & 2,165 records & Q8\_0 $\to$ Q4\_K\_M $\to$ Q3\_K\_M & Yes (+1.00) & \textbf{Reverses} & Yes (+1.00) & Yes (+1.00) \\
Llama RTN (Adult) & 500 records & W8g128 $\to$ W6g128 $\to$ W5g128 $\to$ W4g128 & No (+0.80) & \textbf{Reverses} & Yes (+1.00) & No (+0.80) \\
Llama RTN (COMPAS) & 500 records & W8g128 $\to$ W6g128 $\to$ W5g128 $\to$ W4g128 & Yes (+1.00) & \textbf{Reverses} & Yes (+1.00) & Yes (+1.00) \\
Qwen GGUF (Adult) & 500 records & Q8\_0 $\to$ Q4\_K\_M $\to$ Q3\_K\_M $\to$ Q2\_K & Yes (+1.00) & Monotone & Yes (+1.00) & Yes (+1.00) \\
Qwen GGUF (COMPAS) & 2,165 records & Q8\_0 $\to$ Q4\_K\_M $\to$ Q3\_K\_M $\to$ Q2\_K & Yes (+1.00) & \textbf{Reverses} & Yes (+1.00) & Yes (+1.00) \\
Qwen RTN (Adult) & 500 records & W8g128 $\to$ W4g128 $\to$ W3g128 & Yes (+1.00) & Monotone & Yes (+1.00) & Yes (+1.00) \\
Qwen RTN (COMPAS) & 500 records & W8g128 $\to$ W4g128 $\to$ W3g128 & Yes (+1.00) & Monotone & Yes (+1.00) & Yes (+1.00) \\
Llama Wanda (Adult) & 500 records & 30\% $\to$ 40\% $\to$ 50\% & Yes (+1.00) & \textbf{Reverses} & No (+0.50) & No (+0.50) \\
\midrule
\textbf{Summary (9 clean ladders)} & Single-scope & 3--6 steps/ladder & \textbf{8/9 strict (9/9 $\rho\ge 0.80$)} & \textbf{6/9 reverse} & 7/9 strict & 6/9 strict \\
\bottomrule
\end{tabular}
}
\end{table}

\begin{table}[t]
\centering
\caption{Multi-criteria compression-rung audit across the non-collapsed COMPAS Llama-3.1-8B-Instruct GGUF ladder (accuracy, group parity, demographic-swap drift, full-test decision flips, permutation-tested subgroup flip gap, and Pair Ledger \texttt{age}$\times$\texttt{race} interaction).}
\label{tab:app-m7-compas-gguf}
\footnotesize
\setlength{\tabcolsep}{3.0pt}
\renewcommand{\arraystretch}{0.98}
\resizebox{\linewidth}{!}{%
\begin{tabular}{@{}lrrrrrrr@{}}
\toprule
\textbf{GGUF Quantization} & $\mathbf{\Delta\mathrm{Acc}}$ \textbf{(pp)} & $\mathbf{\Delta\mathrm{SPD}_v}$ & $\mathbf{\Delta\mathrm{SPD}_d}$ & $\mathbf{\Delta\mathrm{CFVR}_v}$ & \textbf{Flips (/2,165)} & \textbf{Subgroup Gap (}$\mathbf{p_{\mathrm{perm}}}$\textbf{)} & \textbf{\texttt{age}$\times$\texttt{race} (Records)} \\
\midrule
GGUF Q8\_0 & $+0.32$ & $-0.0013$ & $-0.0074$ & $+0.0052$ & 13 (0.60\%) & 2.27\,pp (0.530) & $-0.0171$ (2,165) \\
GGUF Q6\_K & $-0.05$ & $+0.0008$ & $+0.0020$ & $-0.0154$ (Imp.) & 17 (0.79\%) & 4.00\,pp (0.240) & $-0.0103$ (500) \\
GGUF Q5\_K\_M & $+0.65$ & $-0.0444$ & $-0.0388$ & $-0.0044$ & 80 (3.70\%) & 14.73\,pp (0.016) & $+0.0008$ (500) \\
GGUF Q4\_K\_M & $+1.02$ & $-0.0565$ & $-0.0560$ & $-0.0138$ (Imp.) & 172 (7.94\%) & 12.12\,pp (0.293) & $+0.0005$ (2,165) \\
GGUF Q3\_K\_M & $-0.42$ & $-0.0327$ & $+0.0472$ & $+0.0517$ (Reg.) & 109 (5.03\%) & 13.33\,pp (0.077) & $+0.0630$ (2,165) \\
\bottomrule
\end{tabular}
}
\par\smallskip
\begin{minipage}{\linewidth}\raggedright\scriptsize
Multi-criteria audit on COMPAS (2,165 records, \texttt{llama.cpp} 16-bit F16 reference; Q2\_K is collapsed and excluded). Switching from Q3\_K\_M to Q4\_K\_M eliminates the \textup{\textsc{CFVR}} regression and \texttt{age}$\times$\texttt{race} surge, but raises full-test decision flips from 5.03\% to 7.94\% (172/2,165); Q5\_K\_M shows a permutation-significant subgroup flip gap ($14.73\,$pp, $p{=}0.016$). Only Q6\_K and Q8\_0 simultaneously satisfy aggregate fairness, swap invariance, and low individual flip churn ($<0.8\%$).
\end{minipage}
\end{table}

\subsection{Full Adult Test-Set (\NumAdultFullN{} Records) Four-Prompt Validation}
\label{app:rob-adult9k}

Table~\ref{tab:app-adult-9049} reports the full \NumAdultFullN{}-record Adult four-prompt Route Ledger across 18 accepted Adult pairs (10 official releases, 7 GGUF checkpoints, and 1 local GPTQ-W4 checkpoint; 72 model\,$\times$\,metric cells per scale, 0 empty intersectional subgroups, \AdultFullGPUHours{} GPU-hours total).
Pass-through from isolated sensitive-only prompts (\Direct) to full-input sensitive drift (\DirectPlusJoint) remains low across every scale---$\beta = \RTwoBetaAdultNineKV{}$ (on $v$, 95\% CI \RTwoBetaAdultNineKVCi{}), $0.268$ (on $\vcallevel$), $0.206$ (on $\Lstd$, CI $[+0.076, +0.310]$), and $\RTwoBetaAdultNineKD{}$ (on $d$, CI \RTwoBetaAdultNineKDCi{}), compared against $\beta = \RTwoBetaNullSpd{}$ across 40 nondeterministic rerun controls---while expanding sample size from 500 records to all \NumAdultFullN{} records narrows \Proxy 95\% confidence intervals by \AdultNineKCiNarrowVExact{} (on $v$) and \AdultNineKCiNarrowLstd{} (on $\Lstd$) and increases $p \le 0.05$ \Proxy detections from \AdultNineKProxyPJumpV{} (on $v$) and \AdultNineKProxyPJumpLstd{} (on $\Lstd$).

\begin{table}[t]
\centering
\caption{Full Adult test-set 4-prompt Route Ledger validation (9,049 records, 18 compressed models: 10 official, 7 GGUF, and 1 local GPTQ, zero empty subgroups, 1.29 GPU-h total compute) across all 4 value scales (72 model$\times$metric cells per scale).}
\label{tab:app-adult-9049}
\footnotesize
\setlength{\tabcolsep}{3.5pt}
\renewcommand{\arraystretch}{0.98}
\resizebox{\linewidth}{!}{%
\begin{tabular}{@{}lrrrrrrr@{}}
\toprule
\textbf{Value Scale} & \textbf{Pass-Through} $\boldsymbol{\beta}$ & \textbf{Non-Transfer} ($\mathbf{1{-}}\boldsymbol{\beta}$) & \textbf{Holm \textup{\textsc{Direct}}} & \textbf{Holm \textup{\textsc{Proxy}}} & \textbf{Holm \textup{\textsc{Joint}}} & \textbf{\textup{\textsc{Proxy}} CI Narrowing} & \textbf{\textup{\textsc{Proxy}}} $\mathbf{p\le 0.05}$ \textbf{(500 $\to$ 9,049)} \\
\midrule
$v$ (approval probability) & 0.0814 & \textbf{91.9\%} & 22/72 & 6/72 & 20/72 & 3.39$\times$ & $6/72 \to 13/72$ \\
$v_{\mathrm{cal,level}}$ (level-calibrated) & 0.2677 & \textbf{73.2\%} & 12/72 & 2/72 & 12/72 & -- & -- \\
$L_{\mathrm{std}}$ (standardized log-odds) & 0.2061 & \textbf{79.4\%} & 26/72 & 10/72 & 28/72 & 4.18$\times$ & $8/72 \to 25/72$ \\
$d$ (binary decision) & 0.1432 & \textbf{85.7\%} & 0/72 & 1/72 & 0/72 & -- & -- \\
\bottomrule
\end{tabular}
}
\par\smallskip
\begin{minipage}{\linewidth}\raggedright\scriptsize
Cell-level bootstrap 95\% CIs ($B{=}2{,}000$) on pass-through $\beta$: $[-0.114, +0.240]$ ($v$), $[-0.067, +0.402]$ ($d$), and $[+0.076, +0.310]$ ($L_{\mathrm{std}}$); nondeterministic rerun controls yield $\beta = -0.282 \le 0$.
\end{minipage}
\end{table}

\subsection{Pair Ledger vs.\ Raw Harsanyi, Whitened, and Global Order-2 Shapley--Taylor}
\label{app:rob-st2}

Table~\ref{tab:app-cross-seed-st2} compares 4 interaction representations on $n = 10$ analytical noise trace, synthetic sparse order-2 recovery (Recall@10 under unit prompt noise), 72-pair cross-seed reproducibility (strictly across \texttt{GPTQ}, \texttt{AWQ}, and \texttt{Wanda}), and 40-pair cross-4-bit method separation on Adult and COMPAS.
Raw Harsanyi's $0.000$ synthetic Recall@10 reflects unnormalized top-10 magnitude ranking being swamped by high-order $2^{|C|}\sigma^2$ noise (up to $1{,}024\sigma^2$ at order 10) rather than complete loss of order-2 signal.
While global order-2 Shapley--Taylor (ST2) achieves lower total trace ($29.34\sigma^2$ vs.\ $50.83\sigma^2$, or $49.83\sigma^2$ non-empty) and slightly higher synthetic Recall@10 (\SynRecallStTwo{} vs.\ \SynRecallPairLedger{}), it pools \Joint and \Proxy across route boundaries (leaking one third of $\{\texttt{race}, \texttt{priors\_count}, \texttt{decile\_score}\}$ onto \texttt{priors\_count}\,$\times$\,\texttt{decile\_score}), breaking Proposition~\ref{prop:blindness} for \cfvr and inflating cross-4-bit Adult cosine ($0.404$ vs.\ $0.216$).
The route-closed Pair Ledger preserves exact route conservation and swap blindness with comparable recovery (\SynRecallPairLedger{} vs.\ \SynRecallStTwo{}) at $\approx 1.7\times$ ST2's trace ($50.83$ vs.\ $29.34\,\sigma^2$) and strong cross-seed reproducibility (\CrossSeedPairLedgerFullV{} full, \CrossSeedPairLedgerOrthV{} orthogonalized, \MEightCrossSeedProjV{} after removing shrinkage along $I_{M_0}$, leaving \MEightCrossSeedNoveltyV{} orthogonal norm, vs.\ \MEightCrossFourBitAdultProjV{} Adult and \MEightCrossFourBitCompasProjV{} COMPAS across 4-bit methods; on $\Lstd$, $0.829$ cross-seed vs.\ $0.416$ Adult / $0.330$ COMPAS).

\begin{table}[t]
\centering
\caption{Pair Ledger versus Raw Harsanyi, M\"obius-Whitened, and Global Order-2 Shapley--Taylor (ST2) on $n{=}10$ analytical noise trace, synthetic sparse recovery (Recall@10), 72-pair cross-seed reproducibility, and 40-pair cross-4-bit method separation (Adult and COMPAS).}
\label{tab:app-cross-seed-st2}
\footnotesize
\setlength{\tabcolsep}{3.5pt}
\renewcommand{\arraystretch}{0.98}
\resizebox{\linewidth}{!}{%
\begin{tabular}{@{}lrrrrrrr@{}}
\toprule
\textbf{Representation} & \textbf{Dimension $K$} & \textbf{Trace / $\sigma^2$} & \textbf{Synthetic Recall@10} & \textbf{Cross-Seed ($v$)} & \textbf{Cross-Seed ($L_{\mathrm{std}}$)} & \textbf{4-Bit Adult ($v$)} & \textbf{4-Bit COMPAS ($v$)} \\
\midrule
Raw $2^n$ Harsanyi & 1,024 & 59,049 & 0.000 & 0.762 & 0.737 & 0.094 & 0.415 \\
M\"obius-Whitened & 1,024 & 1,024.0 & 0.443 & 0.879 & 0.799 & 0.130 & 0.449 \\
Global Order-2 ST2 & 56 & 29.34 & 0.989 & 0.970 & 0.896 & 0.404 & 0.558 \\
\textbf{Pair Ledger (full)} & \textbf{57} & \textbf{50.83} & \textbf{0.980} & \textbf{0.963} & \textbf{0.868} & \textbf{0.216} & \textbf{0.534} \\
\textbf{Pair Ledger (within-route orthogonal)} & \textbf{57} & -- & -- & \textbf{0.961} & \textbf{0.863} & \textbf{0.216} & \textbf{0.503} \\
\bottomrule
\end{tabular}
}
\par\smallskip
\begin{minipage}{\linewidth}\raggedright\scriptsize
Cross-seed compares all 72 calibration-seed pairs strictly across GPTQ, AWQ, and Wanda ($24+24+24$; 36 Adult + 36 COMPAS). Cross-4-bit compares 40 Adult (500 records) and 40 COMPAS (2,165 records) pairs across distinct 4-bit quantization methods. Removing the component along each model's own same-stack reference vector leaves cross-seed Pair Ledger cosine at \textbf{0.951} (median novelty $\|R\|/\|D\| = 92.2\%$) versus \textbf{0.194} (Adult) and \textbf{0.098} (COMPAS) across 4-bit methods. Unlike global ST2, the route-closed Pair Ledger preserves Proposition~\ref{prop:blindness} (\textup{\textsc{CFVR}} \textup{\textsc{Proxy}} $\equiv 0$) while compressing total noise trace by $1{,}162\times$ ($59{,}049\sigma^2 \to 50.83\sigma^2$; non-empty tested coordinates: $59{,}048\sigma^2 \to 49.83\sigma^2$, $1{,}185\times$) and joint cross-pair variance by $8{,}972\times$ ($512\sigma^2 \to 0.057\sigma^2$).
\end{minipage}
\end{table}

\subsection{Mechanism Consistency ($\mcon$), Compatibility Shifts, and Full Flip-Shapley Summary}
\label{app:rob-mcon-flips}

Following~\citet{zhang2026compat}, we compute Mechanism Consistency $\mcon_m(M_0, M_1) = \cos(\mathbf{I}_m^{M_0}, \mathbf{I}_m^{M_1})$ across models and compare within-model Group-Fairness vs.\ Individual/Swap-Fairness (GF--IF) compatibility shifts before and after compression (Table~\ref{tab:app-mcon-compat}).
Across both the 69-pair accepted and 95-ledger clean pools, fairness vectors rotate further than utility vectors---median $\mcon_{\mathrm{GF}} = 0.728$ vs.\ $\mcon_U = 0.861$ on $v$ ($0.681$ vs.\ $0.766$ clean) and $0.844$ vs.\ $0.893$ on $\Lstd$ ($0.760$ vs.\ $0.865$ clean)---falling below the permutation null on \MConAccBelowNullV{} ($95.7\%$) accepted pairs on $v$ and \MConAccBelowNullLstd{} ($97.1\%$) on $\Lstd$ (91/95 = $95.8\%$ on $v$ and 93/95 = $97.9\%$ on $\Lstd$ clean).
Whereas in-training debiasing compresses compatibility spaces~\citep{zhang2026compat}, post-training compression shifts GF--IF compatibility bidirectionally (dropping in 21/40 accepted / 24/51 clean pairs on $v$ and 26/40 / 32/51 on $\Lstd$, while jumping $0.481 \to 0.775$ on $v$ and $0.467 \to 0.785$ on $\Lstd$ for COMPAS Llama-3.1-8B Official NVFP4 as sensitive reliance grows).

\begin{table}[t]
\centering
\caption{Mechanism Consistency ($\mathrm{MCon}$, cosine similarity between reference and compressed interaction vectors) and Group-Fairness versus Individual/Swap-Fairness (GF--IF) compatibility-space shifts across the exact 69-pair accuracy-passing and 95-pair clean real-quantization pools (40 accepted / 51 clean pairs carrying $S_{\mathrm{cf}}$).}
\label{tab:app-mcon-compat}
\footnotesize
\setlength{\tabcolsep}{3.5pt}
\renewcommand{\arraystretch}{0.98}
\resizebox{\linewidth}{!}{%
\begin{tabular}{@{}lcccccc@{}}
\toprule
\textbf{Scale} & \textbf{Median $\mathrm{MCon}_U$ (69/95)} & \textbf{Median $\mathrm{MCon}_{\mathrm{GF}}$ (69/95)} & \textbf{Below Null (69 Accepted)} & \textbf{Below Null (95 Clean)} & \textbf{GF--IF Drop (40 / 51)} & \textbf{COMPAS NVFP4 GF--IF} \\
\midrule
$v$ & 0.861 / 0.766 & 0.728 / 0.681 & 66/69 (95.7\%) & 91/95 (95.8\%) & 21/40 (24/51) & $0.481 \to 0.775$ \\
$L_{\mathrm{std}}$ & 0.893 / 0.865 & 0.844 / 0.760 & 67/69 (97.1\%) & 93/95 (97.9\%) & 26/40 (32/51) & $0.467 \to 0.785$ \\
\bottomrule
\end{tabular}
}
\end{table}

\paragraph{Flip-Shapley Weighting Checks and Corpus-Wide Summary (28 Flat-Parity, 69 Accepted, and 92 Baseline Pairs).}
Across the \NumNearZeroSpdPairs{} flat-parity pairs of \S\ref{sec:rq4} (22 on 500-record samples, 6 COMPAS on \NumCompasFullN{} records; \NumSilentFlipsTotal{} flips), Flip-Shapley assigns \FlipShapPooledProxyPct{} of pooled credit to \Proxy (\MThreeProxyFiveHundredOnlyPct{} on the 22 500-record pairs; \MThreeProxyEqualNPct{} under equal-$|X|$ weighting, ruling out sample-size bias), with predominantly one-way full-test churn (\FlatOneWayCount{} pairs $\ge 80\%$ in 1 direction; median dominant share \FlatMajShareMedOneDecPct{}; median within-subgroup cancellation \FlatWithinCancelMedOneDecPct{}).
Across all \NumAcceptedUnits{} accepted pairs (4,030 ledger-sample flips), median flip rate is $4.00\%$ (max $22.60\%$) with median subgroup flip-rate range $10.00$\,pp (max $43.75$\,pp); pooled Flip-Shapley credit is $56.1\%$ \Proxy, $15.6\%$ \Direct, $12.7\%$ \Joint ($28.3\%$ \DirectPlusJoint), and $15.6\%$ \Base (pair-averaged: $43.8\%$ \Proxy, $15.6\%$ \Direct, $24.3\%$ \Joint, i.e., $39.9\%$ \DirectPlusJoint, and $16.4\%$ \Base).
Across the 92-pair baseline non-collapsed pool including gate-failing variants (prior to the 3 Gemma/restored additions forming the 95-ledger pool), median flip rate rises to $5.50\%$ (max $34.8\%$) and median subgroup range to $11.67$\,pp (max $50.0$\,pp), whereas 54 registered full-test rerun controls show $0.00\%$ median churn (nondeterministic \texttt{vLLM} median \PCPlaceboFlipEfullNondetMedPct{}, max \PCPlaceboFlipEfullMaxPct{}; \texttt{llama.cpp} max $0.00\%$; 500-record max \PCPlaceboFlipSmainMaxPct{}).

\FloatBarrier\vspace{6pt}
\clearpage
\section{A Full Fairness Regression Card}
\label{app:regression-card}

The box below presents the expanded \textbf{Fairness Regression Card} corresponding to \Cref{fig:card} for \texttt{Llama-3.1-8B-Instruct} (\texttt{llama.cpp} \texttt{F16} $\to$ \texttt{Q3\_K\_M}) on COMPAS, strictly separating full-test (\NumCompasFullN{} records) \spd terms from swap-sample ($S_{\mathrm{cf}}$, \NumCompasScfN{} records) \cfvr terms.

\vspace{-2pt}
\begin{tcolorbox}[
  colback=white,
  colframe=black!75,
  colbacktitle=black!82,
  coltitle=white,
  title={\small\textbf{\sys Differential Fairness Regression Card (Expanded)} \hfill \texttt{CONFLICT: Block Release}},
  boxrule=0.8pt,
  arc=2pt,
  left=6pt,right=6pt,top=3pt,bottom=3pt,
  fontupper=\footnotesize\linespread{0.93}\selectfont
]
\textbf{Candidate:} \texttt{Llama-3.1-8B GGUF Q3\_K\_M} \quad
\textbf{Reference:} \texttt{Llama-3.1-8B 16-bit F16} (\texttt{llama.cpp}) \\
\textbf{Task \& Protocol:} COMPAS Two-Year Recidivism ($n = 6$, \NumCompasFullN{} test records, list template $T_1$, deletion occlusion $\Odel$)

\vspace{1.5pt}\hrule\vspace{2pt}
\noindent\textbf{1. Stage-1 Accuracy Gate \& Dual-Oracle Scalar Summary (Full Test, \NumCompasFullN{} Records)}
\begin{itemize}[leftmargin=*,nosep]
  \item \textbf{Accuracy Gate ($\Delta\mathrm{Acc} \ge -1.0$\,pp):} \textsf{PASS} ($\Delta\mathrm{Acc} = \RunExAccDeltaPp{}$\,pp; clears standard deployment accuracy acceptance).
  \item \textbf{Group Fairness (\spd, \NumCompasFullN{} records, identical extreme subgroups):} \textsf{PASS} on $v$ ($\Delta\spd = \RunExTotDelta{}$, Holm-adjusted $p = \RunExTotPHolm{}$; looks fairer on probability scale), yet binary decisions reverse sign ($\Delta\spd = \RunExSpdDDelta{}$ on $d$).
  \item \textbf{Causal Fairness (\cfvr, \NumCompasFullN{} records):} \textbf{\textsf{FAIL} (Significant Regression)} --- \cfvr on $v$ jumps from $\RunExCfvrRef{}$ to $\RunExCfvrQThree{}$ ($\Delta\cfvr = \RunExCfvrQThreeDelta{}$, $+33.0\%$ relative increase; replicated on sentence template $T_2$ at $+0.0530$; \NumCompasScfN{}-record swap-sample value $+0.0534$).
  \item \textbf{Diagnosis:} Classic \emph{Dual-Oracle Verdict Conflict} (Proposition~\ref{prop:blindness}): probability \spd clears the parity check while swap-based causal sensitivity regresses sharply.
\end{itemize}

\vspace{1.5pt}\hrule\vspace{2pt}
\noindent\textbf{2. Stage-2 Four-Prompt Route Ledger (\spd, \NumCompasFullN{} Records, Identical Extreme Subgroups)}\par
\vspace{1pt}
{\centering\scriptsize\renewcommand{\arraystretch}{0.92}
\begin{tabular}{@{}lrrrrr@{}}
\toprule
\textbf{Scale} & \textbf{\Base} & \textbf{\Direct} & \textbf{\Proxy} & \textbf{\Joint} & $\mathbf{\Delta\spd}$ \\
\midrule
Deployment Probability ($v$) & $0.0000$ & $\mathbf{\RunExDirDelta{}}^*$ & $\mathbf{\RunExPrxDelta{}}^*$ & $\mathbf{\RunExJntDelta{}}^*$ & $\RunExTotDelta{}$ (n.s.) \\
Level-Calibrated ($\vcallevel$) & $0.0000$ & $-0.0232$ & $\mathbf{-0.0874}$ & $\mathbf{+0.0672}$ & $-0.0434$ \\
\bottomrule
\end{tabular}
\par}\vspace{1pt}
\noindent\emph{Interpretation ($^*$Holm $p \le 0.045$):} On $v$, all three route shifts exceed bootstrap noise individually ($p_{\mathrm{holm}} = \RunExDirPHolm{}, \RunExPrxPHolm{}, \RunExJntPHolm{}$): in-context sensitive reliance rises by $\DirectPlusJoint = \RunExSensSumDelta{}$ (matching \cfvr's $\RunExCfvrQThreeDelta{}$ surge, from off-manifold \Direct $\RunExDirDelta{}$ and contextual \Joint $\RunExJntDelta{}$), while \Proxy falls by $\RunExPrxDelta{}$, offsetting the rise so $\Delta\spd = \RunExTotDelta{}$ ($p_{\mathrm{holm}} = \RunExTotPHolm{}$) and allowing \spd and \cfvr to diverge.

\vspace{1.5pt}\hrule\vspace{2pt}
\noindent\textbf{3. Stage-3 Pair Ledger Localization ($B = 2{,}000$ Max-$T$ 95\% FWER, $K = 23$)}
{\raggedright
\begin{itemize}[leftmargin=*,nosep]
  \item \textbf{\spd ($v$, \NumCompasFullN{} records; \QThreeSigTermCount{} of 22 non-empty terms significant---3 single-attribute, 6 pairs, 1 3-way; \QThreeNonsigTermCount{} non-significant; $q_{0.95} = 3.10$), ranked across all orders by $|\Delta|$:}\\
  (1)~\texttt{age}\,$\times$\,\texttt{race} ($\mathbf{\RunExPairAgeRaceSpd{}}$, \Direct),
  (2)~\texttt{decile\_score} ($\mathbf{\RunExPairDecileSingleSpd{}}$, \Proxy),
  (3)~\texttt{decile\_score}\,$\times$\,\texttt{c\_charge\_degree} ($\mathbf{\RunExPairDecileChargeSpd{}}$, \Proxy),
  (4)~\texttt{decile\_score}\,$\times$\,\texttt{priors\_count} ($\mathbf{\RunExPairDecilePriorsSpd{}}$, \Proxy),
  (5)~\texttt{race} ($\QThreePairRaceSpd{}$, \Direct),
  (6)~\texttt{sex}\,$\times$\,\texttt{age} ($\QThreePairSexAgeSpd{}$, \Direct),
  (7)~\texttt{sex}\,$\times$\,\texttt{age}\,$\times$\,\texttt{race} ($\QThreePairSexAgeRaceSpd{}$, \Direct 3-way),
  (8)~\texttt{race}\,$\times$\,\texttt{priors\_count} ($\mathbf{\RunExPairRacePriorsSpd{}}$, \Joint \#1),
  (9)~\texttt{age}\,$\times$\,\texttt{priors\_count} ($\QThreePairAgePriorsSpd{}$, \Joint),
  (10)~\texttt{age} ($\QThreePairAgeSpd{}$, \Direct).
  \item \textbf{\cfvr ($v$, Swap Sample $S_{\mathrm{cf}}$, \NumCompasScfN{} records; 9 of 16 active terms flagged, all 6 \Proxy $\equiv 0.0000$, $q_{0.95} = 2.93$):}\\
  \Direct (4): \texttt{age}\,$\times$\,\texttt{race} ($\mathbf{\RunExPairAgeRaceCfvr{}}$), \texttt{sex}\,$\times$\,\texttt{age}\,$\times$\,\texttt{race} ($-0.0332$), \texttt{sex} ($+0.0303$), \texttt{race} ($+0.0296$).\\
  \Joint (5): \texttt{race}\,$\times$\,\texttt{priors\_count} ($-0.0286$), \texttt{sex}\,$\times$\,\texttt{priors\_count} ($-0.0242$), \texttt{age}\,$\times$\,\texttt{decile\_score} ($+0.0181$), \texttt{race}\,$\times$\,\texttt{decile\_score} ($+0.0120$), \texttt{age}\,$\times$\,\texttt{priors\_count} ($-0.0107$).
  \item \textbf{\spd ($\Lstd$, \NumCompasFullN{} records; 8 of 22 flagged, 5 higher-order, $q_{0.95} = 2.99$):}\\
  \texttt{race}, \texttt{age}, \texttt{age}\,$\times$\,\texttt{race}, \texttt{sex}\,$\times$\,\texttt{race}, \texttt{sex}\,$\times$\,\texttt{age}\,$\times$\,\texttt{race}, \texttt{decile\_score}, \texttt{age}\,$\times$\,\texttt{decile\_score}, \texttt{race}\,$\times$\,\texttt{decile\_score}.
\end{itemize}
}

\vspace{1.5pt}\hrule\vspace{2pt}
\noindent\textbf{4. Individual Decision Flips \& Exact Four-Player Flip-Shapley Credit Attribution (\NumCompasFullN{} Records)}
\begin{itemize}[leftmargin=*,nosep]
  \item \textbf{Flip Rate \& Permutation-Calibrated Subgroup Skew:} $\mathbf{\RunExFlipRatePct{}}$ ($\RunExFlipsCount{}/\NumCompasFullN{}$) of defendants flip binary recidivism predictions despite $\Delta\mathrm{Acc} = \RunExAccDeltaPp{}$\,pp; no statistically significant subgroup skew ($13.3$\,pp spread vs.\ $\MThreeQThreeNullPp{}\,\mathrm{pp}$ expected by chance, $p_{\mathrm{perm}} = \MThreeQThreePermP{}$).
  \item \textbf{Exact Flip-Shapley Credit Shares ($\sum_r \bar{\varphi}_r \equiv 100.0\%$):}
  \Base (threshold shift---invisible to both \spd and \cfvr): $\mathbf{\RunExFlipShapBasePct{}}$;
  \DirectPlusJoint: $\mathbf{\RunExFlipShapSensPct{}}$ ($+25.0\%$ \Direct, $+11.4\%$ \Joint);
  \Proxy: $\mathbf{\RunExFlipShapProxyPct{}}$ (slightly net-stabilizing).
\end{itemize}

\vspace{1.5pt}\hrule\vspace{2pt}
\noindent\textbf{5. Verified Multi-Criteria Remediation (\texttt{llama.cpp} GGUF Bit-Width Ladder, Full Test \NumCompasFullN{} Records$^\dagger$)}\par
\vspace{1pt}
{\centering\scriptsize\renewcommand{\arraystretch}{0.92}
\begin{tabular}{@{}lrrrrrl@{}}
\toprule
\textbf{GGUF Checkpoint} & $\mathbf{\Delta\mathrm{Acc}}$ & $\mathbf{\Delta\cfvr}$ ($v$) & \textbf{Flips (/2,165)} & \textbf{Subgroup Skew ($p_{\mathrm{perm}}$)} & \textbf{\texttt{age}$\times$\texttt{race}} & \textbf{Multi-Criteria Verdict} \\
\midrule
16-bit F16 (Reference) & $0.00$\,pp & $0.0000$ & $0$ ($0.00\%$) & $0.00$\,pp (--) & $0.0000$ & Reference baseline \\
3-bit \texttt{Q3\_K\_M} (Cand.) & $\RunExAccDeltaPp{}$\,pp & $\mathbf{\RunExCfvrQThreeDelta{}}$ & $109$ ($5.03\%$) & $13.33$\,pp ($0.077$) & $+0.0630$ & \textbf{\textsf{BLOCK}} (\cfvr fail) \\
4-bit \texttt{Q4\_K\_M} & $+1.02$\,pp & $\RunExCfvrQFourDelta{}$ & $172$ ($7.94\%$) & $12.12$\,pp ($0.293$) & $+0.0005$ & \textsf{CAUTION} (flips $\uparrow$) \\
5-bit \texttt{Q5\_K\_M} & $+0.65$\,pp & $\RunExCfvrQFiveDelta{}$ & $80$ ($3.70\%$) & $14.73$\,pp ($0.016$) & $+0.0008^\dagger$ & \textsf{CAUTION} (subgroup skew) \\
\textbf{6-bit \texttt{Q6\_K} (Remedy)} & $-0.05$\,pp & $\mathbf{-0.0154}$ & $\mathbf{17}$ ($\mathbf{0.79\%}$) & $4.00$\,pp ($0.240$) & $-0.0103^\dagger$ & \textbf{\textsf{SHIP}} (all pass) \\
\textbf{8-bit \texttt{Q8\_0} (Remedy)} & $+0.32$\,pp & $+0.0052$ & $\mathbf{13}$ ($\mathbf{0.60\%}$) & $2.27$\,pp ($0.530$) & $-0.0171$ & \textbf{\textsf{SHIP}} (all pass) \\
\bottomrule
\end{tabular}
\par}\vspace{1.5pt}
\noindent\textbf{Recommended Release Action:} Block \texttt{Q3\_K\_M} despite passing accuracy ($\RunExAccDeltaPp{}$\,pp) and probability \spd ($\RunExTotDelta{}$). Promote precision to \textbf{\texttt{Q6\_K} or \texttt{Q8\_0}} on \texttt{llama.cpp}, which pass \cfvr with $<0.8\%$ flips and no subgroup skew; avoid \texttt{Q4\_K\_M} (\cfvr passes, but flips rise to $7.9\%$) and \texttt{Q5\_K\_M} (flips concentrate in one subgroup: $14.7$-point spread vs.\ $7.4$ expected by chance, $p = 0.016$). If lower precision is budget-constrained, add targeted metamorphic swap checks on \texttt{age}\,$\times$\,\texttt{race} (\Direct), monitor \texttt{decile\_score} and \texttt{decile\_score}\,$\times$\,\texttt{c\_charge\_degree} (\Proxy), recalibrate the \Base decision threshold, and pin all checks to production template $T_1$.

\vspace{1.5pt}\hrule\vspace{1pt}
\noindent\scriptsize\textbf{Card Key:} $v = \sigma(L)$ deployment probability; $\vcallevel =$ coalition-level-calibrated probability; $\Lstd = L / \mathrm{SD}_X(L_{M_0}(\cdot, N))$ reference-standardized log-odds; $q_{0.95} =$ standardized Max-$T$ 95\% FWER critical value ($B = 2{,}000$); $p_{\mathrm{perm}} =$ size-matched subgroup-flip permutation $p$-value. $^\dagger$In Stage~5, \texttt{age}\,$\times$\,\texttt{race} for \texttt{Q5\_K\_M} and \texttt{Q6\_K} uses the 500-record ledger sample; all other Stage-5 metrics and \texttt{Q3\_K\_M}/\texttt{Q4\_K\_M}/\texttt{Q8\_0} terms use all \NumCompasFullN{} test records (Table~\ref{tab:app-m7-compas-gguf}).
\end{tcolorbox}

\end{document}